\documentclass[11pt]{article}
\usepackage[margin=1in]{geometry}
\usepackage[T1]{fontenc}
\usepackage[table]{xcolor}
\usepackage{times,amsmath,amssymb,amsthm,graphicx,booktabs,array,microtype,adjustbox}
\usepackage{tikz}
\usetikzlibrary{arrows.meta,positioning,fit,backgrounds,calc}
\usepackage[numbers,sort&compress]{natbib}
\usepackage[breaklinks,colorlinks,allcolors=blue!50!black]{hyperref}

\newcommand{\pend}{\textcolor{gray}{--}}
\newcommand{\figtenpt}{\renewcommand\tiny{\fontsize{5}{6}\selectfont}\renewcommand\scriptsize{\fontsize{7}{8}\selectfont}\renewcommand\footnotesize{\fontsize{8}{9.5}\selectfont}\renewcommand\small{\fontsize{9}{11}\selectfont}\renewcommand\normalsize{\fontsize{10}{12}\selectfont}\normalsize}
\newcommand{\method}{\textnormal{\textsc{ForensicWorld}}}
\newcommand{\R}{\mathbb{R}}
\newcommand{\U}{\mathcal{U}}
\newcommand{\sg}{\operatorname{sg}}
\newcommand{\ie}{i.e.}
\newcommand{\supp}{the appendix}
\newcommand{\mref}[2]{\ref{#1}}
\newtheorem{proposition}{Proposition}
\newtheorem{hypothesis}{Hypothesis}

\title{ForensicWorld: A Residual World Model of Authentic Imaging\\for Generalizable Image Manipulation Localization}
\author{%
  Abhineet Kumar Pandey\\
  University at Albany, SUNY\\
  \texttt{apandey@albany.edu}
}
\date{}

\begin{document}
\maketitle

\begin{abstract}
Image manipulation localizers generalize poorly beyond the editors, generators and post-processing seen in training. We argue that what they lack is an explicit model of \emph{authentic} imaging: an edited region is one whose low-level traces cannot be explained by the rest of the image. \method{} makes this model concrete. A masked-state predictor regenerates the forensic trace state of any region from its visible context; its targets are exclusively authentic trace states, including those of the true pre-edit image whenever one can be recovered, and it includes a learned prior over authentic camera traces. The predictor is attached as a \emph{residual} to a frozen foundation-scale localizer, which it reproduces exactly at initialization, so every change in output comes from the trained world-model branch. The localizer fuses a LoRA-adapted DINOv2 ViT-g with eight forensic streams and is trained on recovered originals, generated inpainting pairs and real manual edits under format-balanced sampling. On eight corpora that none of the compared methods trains on, \method{}'s localizer reaches {57.4}\% pixel $F_1$, 13.9 points above the strongest of TruFor, Mesorch and IML-ViT run on identical records, and {78.2}\% on COVERAGE, Columbia, NIST16 and AutoSplice (+19.5). The residual world model improves the localization $F_1$ of its frozen ViT-g base on every seed, more on unseen corpora than on in-distribution ones. With an authentic-image objective it lowers the false-alarm rate of the strongest localizer by {38}\% on average ({62.0}\% to {38.4}\%, below every seed of that localizer) at a cost of 1.6 test-standard $F_1$ points, and removes more false alarms than fine-tuning the localizer itself in a matched single-seed control. Finally, we show that a widely used generated-image benchmark confounds file format with label, and give a format-balanced training scheme and a within-format evaluation that avoid the shortcut.
\end{abstract}

\section{Introduction}
\label{sec:intro}
Generative editing has made local image manipulation cheap, photorealistic and diverse. Localizers that combine semantic content with residual noise, compression artifacts and camera fingerprints~\cite{wu2019mantranet,kwon2021catnet,chen2021mvss,guillaro2023trufor,ma2023imlvit,zhu2025mesorch} perform well on the corpora they are trained on, yet transfer poorly to new editors, generators and post-processing chains. All of them learn a direct map from pixels to a mask. Camera-fingerprint components such as Noiseprint++ model authentic traces, but not whether a region is consistent with the rest of its image, and whatever these localizers know about authentic image formation remains entangled with the particular edits seen in training.

An edit, however, admits a definition that does not depend on the editor: it is a region whose low-level traces could not have been produced, given the rest of the image, by the pipeline that produced the rest. This suggests modelling the pipeline rather than the edits. A model that predicts what the traces of a region \emph{should} be from its context, and reports where the observation disagrees, is a small \emph{world model} of image formation. Its regression targets can be exclusively authentic states, including those of the true pre-edit image whenever a corpus allows it to be recovered, so it is never asked to predict what a particular editor produces. A fully generated image is the limiting case: a frame without authentic context, scored against a learned prior over camera traces.

Two conditions must hold for this idea to pay off. The first is a localizer strong enough that complementary evidence matters at the margin; we build one, the direct localizer DL-g, on a LoRA-adapted DINOv2 ViT-g~\cite{oquab2024dinov2,hu2022lora} with eight forensic streams. The second is an integration that starts exactly from the localizer and cannot alter it. Under matched capacity, data and schedule, we find that world-model objectives trained jointly with the localizer compete with it for the shared representation, and that training shrinks a gated contribution towards zero (Sec.~\ref{sec:integration}). We therefore attach the world model as a residual to the \emph{frozen} localizer through zero-initialized paths: the combined model equals the localizer at the first step, and every subsequent change in output comes from the world-model branch.

Under a protocol that controls for training exposure, the resulting system, \method{}, outperforms recent state-of-the-art localizers. On eight test corpora that neither our models nor TruFor~\cite{guillaro2023trufor}, Mesorch~\cite{zhu2025mesorch} or IML-ViT~\cite{ma2023imlvit} train on, its localizer reaches {57.4}\% mean pixel $F_1$ against {43.5}\% for the strongest baseline, and {78.2}\% against {58.7}\% on four external benchmarks (means over three seeds). The residual world model (RWM) is used in two configurations. On DL-g it improves localization $F_1$ on every seed, more on unseen corpora than on test-standard, at a higher false-alarm rate. On DL-g$^{+}$, our strongest localizer (Sec.~\ref{sec:protocol}), RWM trained with an authentic-image objective (RWM$_{\rm FA}$) acts as a verifier: it reduces the false-alarm rate from {62.0}\% to {38.4}\% (means over three seeds; 27--58\% relative per seed), lower on every seed than any seed of that localizer, at {\mbox{-1.6}}{} test-standard $F_1$ points. In a matched single-seed control it removes more false alarms than fine-tuning the localizer itself under the same objective, at a smaller cost in test-robust and external $F_1$.

\smallskip
\noindent
{\bf Contributions.}
\begin{enumerate}\setlength\itemsep{1pt}
\item \textbf{A masked-state world model of authentic imaging.} A single cross-attention predictor that regresses only authentic targets yields per-cell inconsistency evidence, a distance from a learned prior over authentic traces, and, given a candidate support, a regenerated pre-edit trace state (Sec.~\ref{sec:wm}).
\item \textbf{Residual integration with an exactness guarantee.} The world model is attached to a frozen localizer so that the combined model equals the localizer at initialization (Prop.~\ref{prop:exact}); every change in output comes from the world-model branch by construction, and an authentic-image objective turns it into a false-alarm verifier that removes more false alarms than training the localizer itself under that objective (single-seed control) (Secs.~\ref{sec:residual} and~\ref{sec:rwm}).
\item \textbf{A foundation-scale forensic localizer and training recipe} that outperforms three recent methods by {+13.9}{} and {+19.5}{} $F_1$ points on corpora unseen by all of them; even without the added data it leads by {+1.2}{} and {+8.5}{} (Sec.~\ref{sec:sota}).
\item \textbf{An exposure-controlled evaluation protocol}: matched direct controls, test-free model selection, corpora grouped by training exposure, all baselines re-run on the same records, and evidence that So-Fake-OOD~\cite{huang2025sofake} confounds file format with label, together with a format-balanced remedy (Secs.~\ref{sec:protocol} and~\ref{sec:fullsynth}).
\end{enumerate}
\section{Related Work}
\label{sec:related}

\smallskip
\noindent
{\bf Manipulation localization.} Rich-model filters and constrained convolutions expose residual noise~\cite{fridrich2012richmodels,bayar2018constrained}; ManTra-Net, CAT-Net and MVSS-Net learn anomaly, JPEG-domain and multi-view features~\cite{wu2019mantranet,kwon2021catnet,kwon2022catnet,chen2021mvss}; Noiseprint learns camera fingerprints and TruFor fuses them with semantics and a reliability map~\cite{cozzolino2020noiseprint,guillaro2023trufor}. IML-ViT, Mesorch and SparseViT are recent transformer localizers~\cite{ma2023imlvit,zhu2025mesorch,su2025sparsevit}, NCL avoids pre-training through contrastive learning~\cite{zhou2023ncl}, and FakeShield adds language explanations~\cite{xu2025fakeshield}; IMDL-BenCo standardizes evaluation~\cite{ma2024imdlbenco}. Tampered text has dedicated datasets: DocTamper for documents~\cite{qu2023doctamper}, TextSleuth for scene text, with a detection baseline~\cite{pandey2024textsleuth}, RTM for real-world manipulations~\cite{luo2024rtm} and OSTF for generative edits~\cite{qu2025ostf}; TextShield-R1 adds reasoning~\cite{qu2026textshield}. Self-consistency~\cite{huh2018selfconsistency} compares patches of one image and is the closest precedent for context-based authenticity; we learn the comparison as prediction of a dense trace state and supervise it with recovered originals.

\smallskip
\noindent
{\bf Generated images.} Detectors of fully generated images rely on universal features~\cite{ojha2023univfd,corvi2023detection} or diffusion reconstruction~\cite{wang2023dire,ricker2024aeroblade}; So-Fake~\cite{huang2025sofake} unifies detection and localization, and training-free localization contrasts diffusion reconstructions~\cite{zhang2025trainingfree}. Our camera-prior pass treats a generated image as an edit of the whole frame, so detection and localization share one model.

\smallskip
\noindent
{\bf Masked prediction and world models.} Blind-spot networks predict a pixel from its surroundings~\cite{krull2019noise2void,laine2019blindspot}; MAE and I-JEPA predict hidden content or embeddings~\cite{he2022mae,assran2023ijepa} with EMA targets against collapse~\cite{grill2020byol}; registers carry global state~\cite{darcet2024registers}. Latent world models predict future states rather than pixels~\cite{hafner2025dreamerv3,assran2025vjepa2}. We transfer this principle from time to space: the ``future'' is a hidden region, and the state is a content-free forensic trace.
\section{Method}
\label{sec:method}
\subsection{Problem setting and hypotheses}
\label{sec:setting}
A training example is $(I,M,I^-)$: an image $I:\Omega\to\R^3$, a manipulation mask $M\in\{0,1\}^{\Omega}$ and, when available, the pixel-aligned original $I^-$. Authentic images have $M\equiv0$; fully generated images have $M\equiv1$ and no original. At test time only $I$ is observed, and the model outputs a mask probability $\hat M$ and an image-level score.

The design rests on three hypotheses, each tested in Sec.~\ref{sec:results}.
\begin{hypothesis}[context predictability]\label{hyp:context}
Within one acquisition and processing pipeline, the low-level trace state of an authentic region is predictable from distant context; manipulation breaks this predictability, so prediction error is larger inside edits than outside.
\end{hypothesis}
\begin{hypothesis}[authentic-only supervision transfers]\label{hyp:transfer}
A predictor trained only on authentic targets models the pipeline rather than specific edit operators, so its evidence is most valuable on editors and corpora unseen in training.
\end{hypothesis}
\begin{hypothesis}[non-interference]\label{hyp:noninterf}
World-model evidence complements a direct localizer more reliably when its training cannot alter the localizer's representation.
\end{hypothesis}
We make three assumptions. (A1) Paired originals are pixel-aligned with their edits, as in the recovered corpora and in generated inpainting pairs. (A2) The trace state is content-free: it is built only from streams with a local receptive field, so the predictor is unlikely to solve its task by recognizing objects. (A3) The authentic part of an image shares one pipeline; multi-source composites without a dominant source violate it, and there the world model's evidence is uninformative.

\begin{figure*}[!t]
\centering
\resizebox{\textwidth}{!}{\csname figtenpt\endcsname\definecolor{fwF}{HTML}{3E5C8A}%
\definecolor{fwW}{HTML}{2E8B57}%
\definecolor{fwI}{HTML}{E07B00}%
\definecolor{fwT}{HTML}{7B4FA0}%
\definecolor{fwV}{HTML}{6C3FB5}%
\definecolor{fwE}{HTML}{C0392B}%
\sffamily
\begin{tikzpicture}[font=\sffamily\small, >={Stealth[length=2mm]}, line cap=round,
 lab/.style={font=\sffamily\footnotesize, text=black!75},
 ptitle/.style={font=\sffamily\bfseries\normalsize, anchor=west},
 num/.style={circle, fill=black!80, text=white, font=\sffamily\bfseries\footnotesize, inner sep=0.6pt, minimum size=4.4mm},
 card/.style={rounded corners=4pt, line width=0.7pt, fill=white},
 chain/.style={rounded corners=3pt, line width=0.6pt, align=center, minimum height=8mm, minimum width=12mm, font=\sffamily\footnotesize, inner sep=1pt},
 chip/.style={rounded corners=2pt, minimum width=1.46cm, minimum height=0.44cm, inner sep=0pt, font=\sffamily\scriptsize, line width=0.6pt},
 sum/.style={circle, draw=fwI, line width=0.9pt, fill=white, minimum size=0.55cm, inner sep=0pt, font=\sffamily\bfseries\normalsize, text=fwI},
 zero/.style={circle, fill=fwI, text=white, font=\sffamily\bfseries\scriptsize, inner sep=0.5pt, minimum size=0.36cm},
 flow/.style={->, line width=1pt, fwF!85!black},
 wflow/.style={->, line width=1pt, fwW!85!black},
 iflow/.style={->, line width=1.3pt, fwI},
 tflow/.style={->, line width=0.9pt, fwT, dash pattern=on 3pt off 2pt}]

\def\fwhide#1#2#3#4{%
  \fill[white] (#1*0.3,#2*0.3) rectangle ++(#3*0.3,#4*0.3);
  \begin{scope}\clip (#1*0.3,#2*0.3) rectangle ++(#3*0.3,#4*0.3);
    \foreach \d in {-1.8,-1.65,...,1.8} {\draw[gray!55, line width=0.3pt] (\d,0) -- ++(1.4,1.4);}
  \end{scope}}
\def\fwgridlines{\draw[gray!45, line width=0.3pt, step=0.3] (0,0) grid (1.8,1.2);
  \draw[fwW!80!black, line width=0.6pt] (0,0) rectangle (1.8,1.2);}
\def\fwquery#1#2{\fill[fwI] (#1*0.3,#2*0.3) rectangle ++(0.3,0.3);
  \node[text=white, font=\sffamily\bfseries\scriptsize, inner sep=0] at (#1*0.3+0.15,#2*0.3+0.15) {?};}
\def\fwh#1#2#3{\fill[#3] (#1*0.3,#2*0.15) rectangle ++(0.3,0.15);}
\def\fwhgrid{\draw[white, line width=0.25pt, xstep=0.3, ystep=0.15] (0,0) grid (1.8,0.6);
  \draw[gray!60, line width=0.5pt] (0,0) rectangle (1.8,0.6);}

\node[ptitle] at (-0.1,11.55) {(a) The modelled world: image formation};
\foreach \x/\t/\n in {0.5/scene/st1, 1.75/{optics\\[-2pt]+ CFA}/st2, 3.2/{sensor}/st3, 4.65/{ISP}/st4, 5.95/{JPEG}/st5}
  \node[chain, fill=fwF!10, draw=fwF!60, minimum width=11mm] (\n) at (\x,10.75) {\t};
\foreach \a/\b in {st1/st2, st2/st3, st3/st4, st4/st5} {\draw[->, line width=0.8pt, fwF!70!black] (\a) -- (\b);}
\node[lab, font=\sffamily\scriptsize\itshape, text=black!50, anchor=west] at (-0.1,9.8) {leaves};
\foreach \s/\t/\n/\w in {st2/Bayar/tr2/1.1, st3/Noiseprint++/tr3/1.5, st4/SRM/tr4/1.1, st5/JPEG-DCT/tr5/1.25} {
  \node[chip, fill=fwW!18, draw=fwW!80, line width=0.8pt, minimum width=\w cm] (\n) at (\s |- 0,9.8) {\t};
  \draw[densely dotted, line width=0.7pt, fwW!70!black] (\s.south) -- (\n.north);}
\node[rounded corners=3pt, fill=fwW!14, draw=fwW!80!black, line width=0.9pt, text width=5.0cm, align=center, inner sep=2.5pt, font=\sffamily\footnotesize] (sbox) at (3.45,8.95)
  {\textbf{trace state $s$}: what the pipeline wrote,\\ not what the scene shows};
\foreach \n in {tr2,tr3,tr4,tr5} {\draw[->, line width=0.7pt, fwW!80!black] (\n.south) -- (\n.south |- sbox.north);}
\node[num] at ($(sbox.west)+(-0.25,0)$) {1};
\node[inner sep=0, anchor=south west] (aimg) at (6.9,8.1) {\includegraphics[width=1.45cm,height=1.45cm]{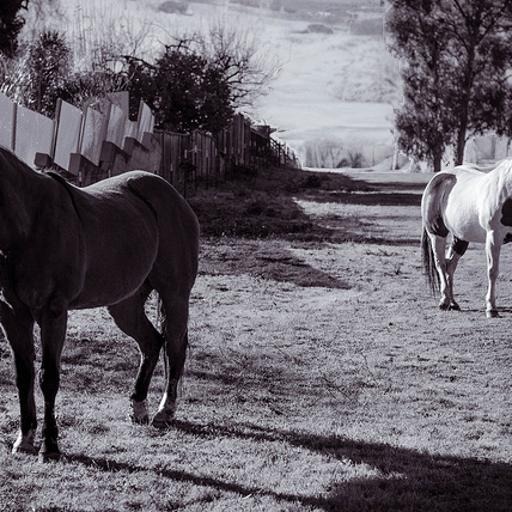}};
\begin{scope}[shift={(6.9,8.1)}]
  \foreach \r/\c in {0/2,0/3,0/4,0/5,1/4,1/5,2/5} {\fill[fwE, opacity=0.5] (\c*0.18125,1.45-\r*0.18125-0.18125) rectangle ++(0.18125,0.18125);}
  \draw[white, line width=0.25pt, opacity=0.8, step=0.18125] (0,0) grid (1.45,1.45);
  \draw[black!60, line width=0.6pt] (0,0) rectangle (1.45,1.45);
\end{scope}
\draw[->, line width=0.8pt, fwF!70!black] (st5.east) -| (7.625,9.55);
\node[lab, anchor=north, font=\sffamily\scriptsize] at (7.625,8.07) {observed image $I$};
\node[rounded corners=3pt, fill=fwE!8, draw=fwE, line width=0.9pt, text width=5.0cm, align=center, inner sep=2.5pt, font=\sffamily\footnotesize] (ibox) at (3.45,7.75)
  {\textbf{\textcolor{fwE}{intervention}}: an editor or generator\\ rewrites a region of the finished image};
\draw[->, fwE, line width=1.1pt] (ibox.east) .. controls (6.6,7.75) and (6.5,9.3) .. (6.88,9.35);
\node[lab, align=left, anchor=north west, text width=8.3cm, font=\sffamily\footnotesize] at (-0.1,7.2)
  {An edit acts \emph{after} the pipeline, so its traces were not produced by the process that produced the rest of the image. A model of authentic formation can flag it without a model of the editor.};

\node[ptitle] at (8.55,11.55) {(b) A world model in space instead of time};
\node[lab, font=\sffamily\bfseries\footnotesize, anchor=west, text=black!65] at (8.6,11.05) {world model in time};
\foreach \k/\l in {0/{t{-}2},1/{t{-}1},2/t} {
  \fill[fwF!\the\numexpr12+\k*8\relax, draw=fwF!70] (8.75+\k*0.72,9.95) rectangle ++(0.6,0.6);
  \node[lab, font=\sffamily\scriptsize, anchor=north] at (9.05+\k*0.72,9.93) {$s_{\l}$};}
\draw[->, line width=0.8pt, black!60] (10.95,10.25) -- (11.35,10.25);
\draw[draw=fwF!70, dashed, line width=0.8pt, fill=white] (11.4,9.95) rectangle ++(0.6,0.6);
\node[font=\sffamily\scriptsize] at (11.7,10.25) {?};
\node[lab, font=\sffamily\scriptsize, anchor=north] at (11.7,9.93) {$\hat s_{t+1}$};
\node[lab, font=\sffamily\scriptsize, text=black!55, anchor=north, align=center] at (10.3,9.55) {predict the next state\\[-2pt]from the past};
\draw[black!20] (12.2,9.4) -- (12.2,11.15);
\node[lab, font=\sffamily\bfseries\footnotesize, anchor=west, text=fwW!75!black] at (12.35,11.05) {ours: in space};
\begin{scope}[shift={(12.45,9.95)}]
  \fill[fwW!26] (0,0) rectangle (1.5,0.75);
  \foreach \x/\y in {3/1,4/1} {\fill[fwE!35] (\x*0.25,\y*0.25) rectangle ++(0.25,0.25);}
  \fill[fwI] (0.75,0.25) rectangle ++(0.25,0.25);
  \node[text=white, font=\sffamily\bfseries\scriptsize, inner sep=0] at (0.875,0.375) {?};
  \draw[gray!45, line width=0.3pt, step=0.25] (0,0) grid (1.5,0.75);
  \draw[fwW!80!black, line width=0.6pt] (0,0) rectangle (1.5,0.75);
\end{scope}
\draw[->, line width=0.8pt, black!60] (14.05,10.32) -- (14.45,10.32);
\draw[draw=fwW!80, dashed, line width=0.8pt, fill=white] (14.5,10.07) rectangle ++(0.5,0.5);
\node[font=\sffamily\scriptsize] at (14.75,10.32) {?};
\node[lab, font=\sffamily\scriptsize, anchor=north] at (14.75,10.05) {$\hat s(u)$};
\node[lab, font=\sffamily\scriptsize, text=black!55, anchor=north, align=center] at (13.75,9.55) {predict a hidden cell\\[-2pt]from its context};
\node[lab, font=\sffamily\bfseries\footnotesize, anchor=west, text=black!65] at (8.6,8.85) {three queries of one predictor $P_\psi$};
\foreach \cx/\n/\t/\m in {9.55/2/{(A) blind spot}/A, 12.15/3/{(B) regenerate $S$}/B, 14.75/4/{(N) prior}/N} {
  \begin{scope}[shift={(\cx-0.6,7.75)}, scale=0.6667]
    \ifx\m N\else\fill[fwW!26] (0,0) rectangle (1.8,1.2);\fi
    \if\m A \fwhide{2}{0}{3}{3} \fwquery{3}{1}\fi
    \if\m B \fwhide{3}{1}{2}{2} \fwquery{3}{1} \draw[fwE, line width=0.7pt, dash pattern=on 2pt off 1pt] (0.9,0.3) rectangle (1.5,0.9);\fi
    \if\m N \fwhide{0}{0}{6}{4} \fwquery{2}{2}\fi
    \fwgridlines
  \end{scope}
  \node[num] at (\cx-0.85,8.5) {\n};
  \node[lab, font=\sffamily\footnotesize, anchor=north] at (\cx,7.7) {\t};}
\node[lab, align=center, anchor=north, text width=7.1cm, font=\sffamily\footnotesize] at (12.15,7.2)
  {\textbf{surprise} $d=\|\hat s-s\|^2$ is the evidence: low where the traces are authentic, high on the edit};

\node[ptitle] at (16.0,11.55) {(c) World-model concepts in ForensicWorld};
\begin{scope}[shift={(16.25,10.9)}]
\foreach \n/\a/\b/\y in {
  1/{Latent state}/{content-free trace state $s$ (four local streams)}/0,
  2/{Prediction from context}/{pass A: inconsistency $d_A$ and support $S$}/-0.84,
  3/{Counterfactual: what was there?}/{pass B: pre-edit traces $\hat t_0$ and $d_B$}/-1.68,
  4/{Prior: predict from nothing}/{pass N: camera prior, $d_N$ for generated images}/-2.52,
  5/{Learn from real experience only}/{authentic-only EMA targets}/-3.36,
  6/{Plug in without breaking the agent}/{zero-init residual on the frozen localizer}/-4.2} {
  \node[num] at (0,\y) {\n};
  \node[font=\sffamily\small, anchor=west, text=black] at (0.3,\y+0.17) {\a};
  \node[font=\sffamily\footnotesize, anchor=west, text=black!60] at (0.3,\y-0.2) {$\to$ \b};}
\end{scope}

\draw[black!25, line width=0.5pt] (-0.1,5.95) -- (24.0,5.95);

\node[ptitle] at (-0.1,5.6) {(d) Network};
\fill[rounded corners=6pt, fill=fwF!7, draw=fwF!55, line width=0.7pt] (2.3,3.42) rectangle (20.6,5.35);
\fill[rounded corners=6pt, fill=fwW!6, draw=fwW!55, line width=0.7pt] (2.3,0.05) rectangle (20.6,2.98);
\node[font=\sffamily\bfseries\footnotesize, text=fwF, fill=white, inner sep=1.5pt, anchor=east] at (20.4,5.35) {FROZEN FORENSIC LOCALIZER (DL-g / DL-g$^{+}$)};
\node[font=\sffamily\bfseries\footnotesize, text=fwW!80!black, fill=white, inner sep=1.5pt, anchor=east] at (20.4,0.05) {TRAINABLE WORLD MODEL ($\approx$3M PARAMETERS)};
\node[inner sep=0, draw=white, line width=1pt] (img) at (1.05,4.38) {\includegraphics[width=1.65cm,height=1.65cm]{figures/pipeline/input.jpg}};
\node[lab, anchor=north] at (img.south) {image $I$};
\node[card, draw=fwF!70, minimum width=6.15cm, minimum height=1.8cm] (enc) at (5.8,4.38) {};
\node[font=\sffamily\bfseries\footnotesize, text=fwF!90!black, anchor=north] at ($(enc.north)+(0,-0.02)$) {multi-stream encoder $E_\theta$};
\foreach \n/\t [count=\i from 0] in {srm/SRM, bay/Bayar, np/Noiseprint++, dct/JPEG-DCT}
  \node[chip, fill=fwW!18, draw=fwW!80, line width=0.9pt] (c\n) at (3.53+\i*1.515,4.42) {\t};
\node[chip, fill=fwV!14, draw=fwV!70] at (3.53,3.86) {DINOv2 ViT-g};
\foreach \t [count=\i from 1] in {self-corr., text map, traces/noise}
  \node[chip, fill=fwF!10, draw=fwF!45] at (3.53+\i*1.515,3.86) {\t};
\draw[flow] (img.east) -- (enc.west);
\foreach \k in {2,1,0} {
  \pgfmathtruncatemacro\cz{18+\k*14}
  \draw[fill=fwF!\cz, draw=fwF!80, line width=0.5pt] ($(9.42,3.85)+(\k*0.09,\k*0.09)$) rectangle ++(0.42,1.0);}
\node[lab, anchor=west] at (9.98,3.85) {$z$};
\draw[flow] (enc.east) -- (9.4,4.38);
\node[sum] (p1) at (10.9,4.38) {+};
\draw[flow] (10.08,4.38) -- (p1.west);
\draw[fill=fwF!16, draw=fwF!80, line width=0.7pt, rounded corners=1.5pt] (11.55,4.08) -- (13.45,3.68) -- (13.45,5.08) -- (11.55,4.68) -- cycle;
\node[font=\sffamily\footnotesize, align=center] at (12.55,4.38) {decoder $D$};
\draw[flow] (p1.east) -- (11.55,4.38);
\node[sum] (p2) at (14.3,4.38) {+};
\draw[flow] (13.45,4.38) -- node[font=\sffamily\scriptsize, above=-1pt]{$\ell_{\rm base}$} (p2.west);
\node[inner sep=0, draw=white, line width=1pt] (out) at (16.05,4.38) {\includegraphics[width=1.6cm,height=1.6cm]{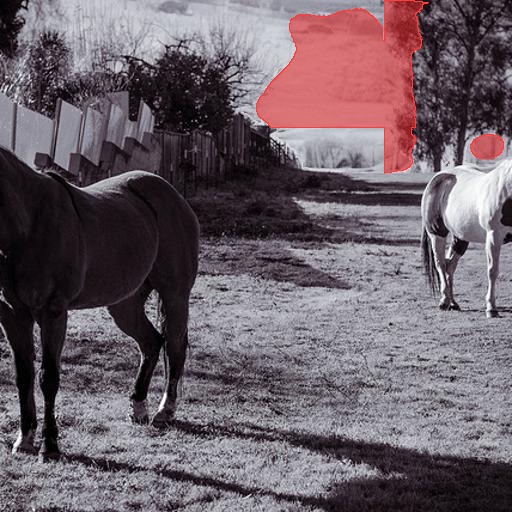}};
\draw[flow] (p2.east) -- node[font=\sffamily\scriptsize, above=-1pt]{$\ell$} (out.west);
\node[lab, align=left, anchor=west] at (17.0,4.38) {mask $\hat M$\\[-1pt]+ image score};

\begin{scope}[shift={(3.0,0.95)}]
  \foreach \x in {0,...,5} \foreach \y in {0,...,3} {
    \pgfmathtruncatemacro\c{16+mod(3*\x+5*\y+\x*\y,5)*9}
    \fill[fwW!\c] (\x*0.3,\y*0.3) rectangle ++(0.3,0.3);}
  \foreach \x/\y/\c in {3/2/35, 4/2/45, 4/3/30} {\fill[fwE!\c] (\x*0.3,\y*0.3) rectangle ++(0.3,0.3);}
  \draw[white, line width=0.35pt, step=0.3] (0,0) grid (1.8,1.2);
  \draw[fwW!80!black, line width=0.7pt] (0,0) rectangle (1.8,1.2);
\end{scope}
\node[lab, anchor=north] at (3.9,0.92) {trace state $s$};
\node[num] at (2.72,2.45) {1};
\draw[wflow] (csrm.south |- enc.south) -- (3.53,2.6) -- node[font=\sffamily\scriptsize, right=1pt]{$z_w$} (3.53,2.17);
\node[card, draw=fwW!80, fill=fwW!14, minimum width=5.6cm, minimum height=1.62cm] (pred) at (8.2,1.95) {};
\node[font=\sffamily\bfseries\footnotesize, anchor=north] at ($(pred.north)+(0,-0.02)$) {one shared cross-attention predictor $P_\psi$};
\foreach \t/\n [count=\i from 0] in {{(A) blind spot}/2, {(B) regenerate}/3, {(N) prior}/4} {
  \node[chip, fill=white, draw=fwW!80, minimum width=1.68cm] (pp\i) at (6.35+\i*1.85,1.62) {\t};
  \node[num, scale=0.8] at ($(pp\i.north west)+(0.02,0.0)$) {\n};}
\draw[wflow] (4.8,1.55) -- (pred.west |- 0,1.55);
\node[card, draw=fwT, dash pattern=on 3pt off 2pt, fill=fwT!5, minimum width=5.6cm, minimum height=0.55cm, font=\sffamily\footnotesize] (ema) at (8.2,0.5)
  {\textbf{\textcolor{fwT}{EMA encoder $E_\xi$}}: authentic targets only};
\node[num] at ($(ema.west)+(-0.25,0)$) {5};
\draw[tflow] (ema.north) -- (pred.south);
\foreach \l/\yy [count=\i from 0] in {$d_A$/2.42, $d_B$/1.9, $d_N$/1.38, $S$/0.86} {
  \begin{scope}[shift={(12.1,\yy-0.17)}]
    \fill[yellow!14] (0,0) rectangle (1.2,0.36);
    \ifnum\i<3 \fill[fwE!75] (0.6,0.18) rectangle (0.9,0.36); \fill[orange!35] (0.3,0.18) rectangle (0.6,0.36);\fi
    \ifnum\i=3 \fill[fwE!25] (0,0) rectangle (1.2,0.36); \draw[fwE, dash pattern=on 2pt off 1pt] (0.6,0.18) rectangle (0.9,0.36);\fi
    \draw[gray!60, line width=0.5pt] (0,0) rectangle (1.2,0.36);
  \end{scope}
  \node[lab, anchor=east, font=\sffamily\scriptsize] at (12.07,\yy) {\l};}
\draw[wflow] (pred.east) -- (11.6,1.95);
\node[card, draw=fwI, fill=fwI!12, line width=1pt, minimum width=2.3cm, minimum height=1.05cm, align=center] (phi) at (15.15,1.65)
  {\footnotesize\bfseries\textcolor{fwI!85!black}{evidence net $\phi$}};
\draw[wflow] (13.4,1.65) -- (phi.west);
\draw[iflow] (14.6,2.18) -- (14.6,3.12) -- (10.9,3.12) -- (p1.south);
\draw[iflow] (15.7,2.18) -- (15.7,3.28) -- (14.3,3.28) -- (p2.south);
\node[zero] at (10.9,3.62) {0}; \node[zero] at (14.3,3.62) {0};
\node[num] at (16.15,2.72) {6};
\node[font=\sffamily\scriptsize, text=fwI!90!black, fill=fwF!7, inner sep=1pt] at (12.55,3.24) {$W_{\rm inj}\phi$ into the decoder input};
\node[font=\sffamily\scriptsize, text=fwI!90!black, anchor=west] at (15.78,3.2) {$\gamma\,w^{\!\top}\!\phi$ on logits};
\node[lab, align=left, anchor=west, text width=3.3cm, font=\sffamily\footnotesize] at (16.75,1.6)
  {only the world model trains; both paths start at \textbf{\textcolor{fwI}{0}}, so the model is exactly the localizer at step 0 (Prop.\,1)};

\node[card, draw=black!25, text width=3.05cm, align=left, inner sep=5pt, anchor=north west, font=\sffamily\footnotesize] at (20.85,5.35) {%
  \textbf{Legend}\\[3pt]
  \tikz[baseline=-0.6ex,sharp corners,line cap=butt]\fill[fwF!25,draw=fwF] (0,-0.12) rectangle (0.36,0.14); frozen, no gradients\\[2pt]
  \tikz[baseline=-0.6ex,sharp corners,line cap=butt]\fill[fwW!25,draw=fwW] (0,-0.12) rectangle (0.36,0.14); trainable\\[2pt]
  \tikz[baseline=-0.6ex,sharp corners,line cap=butt]\draw[->,fwI,line width=1.3pt] (0,0) -- (0.4,0); zero-init path\\[2pt]
  \tikz[baseline=-0.6ex,sharp corners,line cap=butt]\draw[->,fwT,line width=0.9pt,dash pattern=on 2pt off 1.5pt] (0,0) -- (0.4,0); training only\\[2pt]
  \tikz[baseline=-0.6ex,sharp corners,line cap=butt]\fill[fwW!18,draw=fwW!80,line width=0.9pt] (0,-0.12) rectangle (0.36,0.14); feeds the world model\\[2pt]
  \tikz[baseline=-0.6ex,sharp corners,line cap=butt]{\fill[yellow!14] (0,-0.12) rectangle (0.18,0.14); \fill[fwE!80] (0.18,-0.12) rectangle (0.36,0.14);} error low / high\\[2pt]
  \tikz[baseline=-0.6ex]\node[circle, fill=black!80, text=white, font=\sffamily\bfseries\tiny, inner sep=0.4pt, minimum size=3.2mm] {1}; ideas of (a)--(c)};
\end{tikzpicture}}
\caption{\textbf{\method{}: a world model of authentic image formation.} \textbf{(a)}~The modelled world. Each stage of image formation leaves low-level traces that a forensic stream can read (approximately); together they form a content-free trace state $s$. An edit is an intervention on the finished image (red: ground-truth edit of this SD-inpainting image, coarsened for display), so its traces were not produced by the process that produced the rest. \textbf{(b)}~Where a temporal world model predicts the next state from the past, \method{} predicts a hidden part of $s$ from the rest. One predictor $P_\psi$ answers three queries that differ only in what it may see (orange: predicted cell; hatched: hidden): (A) everything outside a blind spot; (B) everything outside the support $S$, which regenerates the pre-edit traces $\hat t_0$; (N) nothing, a learned camera prior. At inference the support covers (almost) the whole crop, so (B) coincides with (N); region-specific regeneration acts in training and in the pre-edit analysis (Sec.~\ref{sec:rwm}). The prediction error $d=\|\hat s-s\|^2$ is the evidence. \textbf{(c)}~World-model concepts and the components that realize them; the numbers mark where each enters the network. \textbf{(d)}~The forensic localizer (DL-g or DL-g$^{+}$) is frozen. The world model reads only the four local-trace streams; its evidence $\phi$ enters the decoder input and the logits through zero-initialized paths, so the model equals the frozen localizer at the first step (Prop.~\ref{prop:exact}). Error maps are schematic; the output is the DL-g + RWM mask for this image.}
\label{fig:pipeline}
\end{figure*}

\subsection{Forensic localizer}
\label{sec:localizer}
The encoder $E_\theta$ fuses DINOv2 tokens~\cite{oquab2024dinov2} adapted with LoRA ($r{=}16$ on every block~\cite{hu2022lora}) with eight forensic streams, each with its own small encoder and local mean/std normalization: SRM~\cite{fridrich2012richmodels} and Bayar~\cite{bayar2018constrained} residuals, Noiseprint++~\cite{guillaro2023trufor}, a JPEG-DCT stream that measures each $8{\times}8$ block's distance to the quantization lattice of the file's own table, DINOv2 self-correlation, a scene-text heatmap~\cite{liao2020dbnet}, fixed trace maps (recompression error, coefficient-lattice periodicity, resampling, median-filter and illumination residuals) and a multi-scale noise-level map. Streams are concatenated with modality dropout and fused into $z\in\R^{256\times H\times W}$. A U-Net~\cite{ronneberger2015unet} decoder $D$ with two transformer layers at $1/16$ resolution maps $z$ to mask logits $\ell_{\rm base}$, and a global head scores full synthesis. The localizer is trained with BCE+Dice on $M$, BCE on the image label and, for DL-B and DL-g, the authentic-image term of Eq.~\eqref{eq:fa} (weight 0.5) and a trace-consistency term (see \supp); the fine-tuning runs of Sec.~\ref{sec:ladder} omit these two. We call this direct localizer (DL) DL-B or DL-g after its ViT-B or ViT-g backbone.

\subsection{Masked-state world model}
\label{sec:wm}

\smallskip
\noindent
{\bf Trace state.} The world model reads only the four streams with a local receptive field (SRM, Bayar, Noiseprint++, JPEG-DCT) through its own projection $z_w\in\R^{64\times H\times W}$, and operates on $s=\mathrm{AvgPool}_8(z_w)/\mathrm{rms}(z_w)\in\R^{64\times h\times w}$ over grid cells $u\in\U$, $|\U|=hw$. Semantics, text and global features never enter $s$ (A2).

\smallskip
\noindent
{\bf Context predictor.} $P_\psi(u\mid\mathcal K)$ predicts $s(u)$ from a set of visible cells $\mathcal K\subseteq\U$. It is a four-block cross-attention network~\cite{vaswani2017attention,jaegle2021perceiver} whose queries are a learned NULL token plus the 2-D position of $u$, and whose keys are the visible tokens $\{s(v)\}_{v\in\mathcal K}$ plus four registers~\cite{darcet2024registers}. A query never contains its own state, so no cell can leak into its own prediction.

\smallskip
\noindent
{\bf Three passes.} With the blind spot $\mathcal N_r(u)=\{v:\|v-u\|_\infty\le r\}$, $r{=}3$ cells (24\,px),
\begin{align}
\hat s_A(u)&=P_\psi\big(u\mid\U\setminus\mathcal N_r(u)\big),\label{eq:passA}\\
\hat s_B(u)&=P_\psi\big(u\mid\U\setminus S\big),\qquad u\in S,\label{eq:passB}\\
\hat s_N(u)&=P_\psi\big(u\mid\varnothing\big),\label{eq:passN}
\end{align}
each with the discrepancy $d_\pi(u)=\tfrac1{64}\|\hat s_\pi(u)-s(u)\|^2$, $\pi\in\{A,B,N\}$ ($d_B$ on $S$ only). Pass A is a blind-spot test of every cell against distant context (\ref{hyp:context}). A support head $S_{\rm wm}=\{u:\sigma(h_\eta([s;\log(1{+}d_A)])(u))>\tfrac12\}$ proposes the region; optionally it is united with the localizer's own prediction, $S=S_{\rm wm}\cup S_{\rm base}$ with $S_{\rm base}=\{u:\max_{p\in u}\ell_{\rm base}(p)>0\}$. Pass B hides $S$ and regenerates it from the rest: $\hat t_0:=\hat s_B$ is the model's estimate of the region's \emph{pre-edit} trace state, and $d_B$ measures how far the observation is from it. Pass N sees nothing; $\hat s_N$ depends on position and registers only and is therefore a learned prior over authentic camera traces, under which a fully generated image is an edit of the whole frame.

\smallskip
\noindent
{\bf Authentic-only targets.} Targets come from an EMA copy $E_\xi$ (decay 0.999) of the trace-state encoder~\cite{grill2020byol} with a stop-gradient $\sg$: $t=\sg\,E_\xi(I)$ and, for paired examples, $t_0=\sg\,E_\xi(I^-)$, both pooled like $s$. The target of cell $u$ is
\begin{equation}
\tau(u)=\begin{cases}t(u) & u\notin M,\\ t_0(u) & u\in M\text{ and }I^-\text{ exists},\\ \text{undefined} & \text{otherwise},\end{cases}
\label{eq:target}
\end{equation}
and the predictor losses are
\begin{equation}
\mathcal L_\pi=\frac{1}{|\mathcal D_\pi|}\sum_{u\in\mathcal D_\pi}\big\|\hat s_\pi(u)-\tau(u)\big\|^2,\qquad \pi\in\{A,B,N\},
\label{eq:predloss}
\end{equation}
where $\mathcal D_A$ and $\mathcal D_B$ are the cells (of $\U$ and $S$) with a defined target, and $\mathcal D_N$ contains all cells of authentic images. No target is ever an edited state, and content is never a target, so nothing has to be hallucinated (\ref{hyp:transfer}). During training $S$ in pass B is drawn from the true mask, the proposal and random blobs; a hinge term $\mathcal L_{\rm h}$ asks $d_A$ inside edits to exceed $d_A$ outside, and the support head is trained with BCE ($\mathcal L_{\rm sup}$). As implemented, the proposal $S_{\rm wm}$ thresholds the support logit before a full-synthesis term that its training target includes, so at inference it covers the whole crop in almost every case (at least 99.9\% of the crop in 790 of 792 checked crop--run pairs; always for RWM$_{\rm FA}$) and pass B then coincides with pass N. The evidence that reaches the localizer at test time is therefore $d_A$, the support logit, $d_N$ and the hidden states of passes A and N (the latter independent of the image); region-specific regeneration acts in training and in the pre-edit analysis of Sec.~\ref{sec:rwm}, which supplies the true support (App.~\ref{app:impl}). All reported numbers use this inference path.

\subsection{Residual integration}
\label{sec:residual}
In the residual world model (RWM), the trained localizer $(E_\theta,D)$ is frozen and kept in evaluation mode. An evidence network $g_\omega$ reads the four maps $[\log(1{+}d_A),\log(1{+}d_B)\mathbf 1_S,\ \ell_S/5,\ \log(1{+}d_N)]$, with $\ell_S$ the support-head logit, and projections of the predictor's hidden states in passes A and B, producing $\phi\in\R^{64\times h\times w}$. It enters the localizer in two places,
\begin{equation}
\ell=D\big(z+\mathcal U(W_{\rm inj}\phi)\big)+\gamma\,\mathcal U(w^\top\phi),
\label{eq:residual}
\end{equation}
where $\mathcal U$ is bilinear upsampling, and the injection $W_{\rm inj}$ and gate $\gamma$ are initialized at zero; a third scalar gate $\gamma_g$, also zero, adds pooled $d_A,d_N$ statistics to the global head.
\begin{proposition}\label{prop:exact}
At initialization the combined model's outputs equal the localizer's for every input, and throughout training $E_\theta$ and $D$ are unchanged.
\end{proposition}
\noindent The proof is immediate from Eq.~\eqref{eq:residual} with $W_{\rm inj}{=}0$, $\gamma{=}\gamma_g{=}0$ and the frozen trunk. The proposition has two practical consequences: the world model starts from the localizer's operating point rather than from a perturbed copy of it, and any change in accuracy is caused by the trained world-model branch, since nothing else trains (\ref{hyp:noninterf}). Only about 3.2M parameters are trained, and the frozen trunk runs without gradients.

\smallskip
\noindent
{\bf Authentic-image objective.} With the base frozen, only the world model can change false alarms. RWM$_{\rm FA}$ adds
\begin{equation}
\mathcal L_{\rm FA}=\mathbb E_{I:\,M\equiv0}\Big[\operatorname{softplus}\Big(\tfrac1{|T_I|}\textstyle\sum_{p\in T_I}\ell(p)\Big)\Big],
\label{eq:fa}
\end{equation}
where $T_I$ is the top 1\% of pixels of $\ell$ on authentic image $I$, and unites each training support with $S_{\rm base}$, so that in training the world model also regenerates the regions the localizer flags. Only the world model is trained, \ie the projection to $z_w$, $\psi$, $\eta$, $\omega$, $W_{\rm inj}$, $w$, $\gamma$ and $\gamma_g$, on
\begin{equation}
\begin{split}
\mathcal L={}&\mathcal L_{\rm mask}(\ell)+\lambda_{\rm aux}\mathcal L_{\rm mask}(\ell_{\rm aux})\\
&+\textstyle\sum_\pi\lambda_\pi\mathcal L_\pi+\lambda_{\rm sup}\mathcal L_{\rm sup}+\lambda_{\rm h}\mathcal L_{\rm h}+\lambda_{\rm FA}\mathcal L_{\rm FA},
\end{split}
\label{eq:total}
\end{equation}
where $\mathcal L_{\rm mask}$ is BCE+Dice against $M$, and $\ell_{\rm aux}$ an auxiliary mask head on $\phi$ alone; $\lambda_A{=}\lambda_B{=}1$, $\lambda_N{=}\lambda_{\rm sup}{=}\lambda_{\rm aux}{=}0.5$, $\lambda_{\rm h}{=}0.1$, and $\lambda_{\rm FA}{=}0.5$ for RWM$_{\rm FA}$, $0$ otherwise. The global-head losses of the localizer also apply and reach only $\gamma_g$.
\section{Experiments}
\label{sec:results}
\subsection{Experimental setup}
\label{sec:protocol}
\smallskip
\noindent
{\bf Training data.} We recover the originals of tampCOCO, DEFACTO, DIS25K, CASIA v2 and Fantastic Reality~\cite{kwon2022catnet,mahfoudi2019defacto,tahir2024dis,dong2013casia,kniaz2019fantasticreality}, add 35,996 Stable-Diffusion inpainting pairs with exact originals~\cite{rombach2022ldm,podell2024sdxl}, RAISE photographs~\cite{dangnguyen2015raise}, So-Fake-Set~\cite{huang2025sofake} (real, locally edited and fully generated) and the training splits of two scene-text tampering corpora, {1{,}036{,}140}{} rows in total (per corpus in \supp); online synthetic pairs are generated from authentic rows. DL-g$^{+}$ is DL-g fine-tuned for four further epochs with 55,974 additional SD-1.5/SDXL inpainting pairs whose originals come from domains that lack real pairs, and with 2,009 real manual edits and 373 originals from IMD2020~\cite{novozamsky2020imd2020}, sampled at 25\% of each epoch. IMD2020 is in no test split; a perceptual-hash search over the general-manipulation test corpora found 53 of 12,090 MIML images that share a source photograph with it, and excluding them changes MIML $F_1$ by 0.1.

\smallskip
\noindent
{\bf Format balance.} In So-Fake-OOD, 95\% of real images are JPEG while every locally edited image and 60\% of fully generated ones are PNG, so compression alone separates the classes. During training we re-save non-JPEG files with a per-class probability chosen so that P(JPEG) and P(quantization table known) are equal for real, edited and generated images; at test time we additionally report AUROC within JPEG-only and PNG-only subsets.

\smallskip
\noindent
{\bf Test corpora and exposure.} Test-standard has 186,010 images from 13 corpora, test-OOD contains CocoGlide, RTM, So-Fake-OOD and TFR~\cite{guillaro2023trufor,luo2024rtm,huang2025sofake,qu2026textshield}, and test-robust contains Korus and CoMoFoD under six attacks~\cite{korus2016evaluation,tralic2013comofod}. The external benchmarks are COVERAGE~\cite{wen2016coverage}, Columbia~\cite{hsu2006columbia}, NIST16~\cite{guan2021mfc} and AutoSplice~\cite{jia2023autosplice} (7,575 images). Because every method is trained on different data, we group corpora by training exposure and compare methods primarily on the eight test corpora that none of them trains on: CASIA v1, CocoGlide, DocTamper, DIS100K, RTM, CoMoFoD, Korus and MIML~\cite{dong2013casia,qu2023doctamper,tahir2024dis,qu2024miml}, plus the four external benchmarks.

\smallskip
\noindent
{\bf Selection and metrics.} Checkpoints are selected on an in-distribution validation split and on a shifted validation split of 3,992 images held out from DIS100K, DocTamper, MIML, OSTF and SD-inpaint, none of which appears in any training or test split (three of these corpora are also unseen test corpora, so our models, unlike the baselines, are selected on their distribution); thresholds are chosen on validation, and test labels are never used. For cross-method comparison we follow the TruFor and CAT-Net protocol: per-image pixel $F_1$ at threshold 0.5, averaged over images and then corpora. For internal comparisons we report corpus-macro $F_1$ at the validation threshold, $F_1$ on fully generated images, and the false-alarm rate (FA), the share of authentic test-OOD images with \emph{any} positive pixel at the validation threshold (at 0.5 in Tab.~\ref{tab:thrfree}), a deliberately strict measure. TruFor, Mesorch and IML-ViT run with their released weights on exactly our records. Results are means over the $n$ seeds given in each table.

\begin{table*}[t]
\centering\small
\caption{Comparison with the state of the art: pixel $F_1$ (\%) at threshold 0.5 on the eight test corpora that none of the compared methods trains on, and on four external benchmarks. $n$: seeds. Shaded: means. Bold: best per column. $^\dagger$Released weights, evaluated on our records. DL-g$^{+}$: DL-g with generated pairs and real manual edits; RWM: residual world model on the frozen localizer (on DL-g it also trains on the generated pairs of DL-g$^{+}$); RWM$_{\rm FA}$: with the authentic-image objective. Residual models are trained on each seed of their frozen localizer.}
\label{tab:sota}
\setlength{\tabcolsep}{3.2pt}
\begin{adjustbox}{max width=\textwidth}
\begin{tabular}{lc*{9}{c}|*{5}{c}}\toprule
& & \multicolumn{9}{c|}{Corpora unseen by all methods} & \multicolumn{5}{c}{External benchmarks}\\\cmidrule(lr){3-11}\cmidrule(lr){12-16}
Method & $n$ & CASIA v1 & CocoGlide & DocTamper & DIS100K & RTM & CoMoFoD & Korus & MIML & mean & COVERAGE & Columbia & NIST16 & AutoSplice & mean\\\midrule
TruFor~\cite{guillaro2023trufor}$^\dagger$ & 1 & 69.1 & 35.8 & 21.9 & 62.9 & 7.1 & 23.2 & 30.5 & 69.1 & \cellcolor{gray!12}40.0 & 54.8 & 79.5 & 39.8 & 30.2 & \cellcolor{gray!12}51.1 \\
Mesorch~\cite{zhu2025mesorch}$^\dagger$ & 1 & 84.0 & 45.5 & 10.7 & 75.7 & 1.6 & 25.8 & 18.4 & 66.6 & \cellcolor{gray!12}41.0 & 62.0 & 88.1 & 39.6 & 23.5 & \cellcolor{gray!12}53.3 \\
IML-ViT~\cite{ma2023imlvit}$^\dagger$ & 1 & 81.1 & 31.6 & 16.4 & 75.6 & 5.3 & \textbf{33.9} & 31.4 & 72.5 & \cellcolor{gray!12}43.5 & 68.0 & \textbf{94.2} & 48.9 & 23.9 & \cellcolor{gray!12}58.7 \\
\midrule
DL-B & 3 & 78.9 & 47.7 & 36.4 & 58.3 & 5.9 & 8.0 & 13.8 & 44.3 & \cellcolor{gray!12}36.6 & 39.1 & 87.4 & 23.4 & 68.7 & \cellcolor{gray!12}54.7 \\
DL-g & 3 & 88.2 & 66.0 & 39.3 & 66.3 & 8.9 & 20.3 & 22.6 & 45.9 & \cellcolor{gray!12}44.7 & 65.6 & 86.6 & 38.2 & 78.5 & \cellcolor{gray!12}67.2 \\
DL-g + RWM & 3 & 88.4 & 66.9 & 41.1 & 68.8 & 9.8 & 22.6 & 27.1 & 49.2 & \cellcolor{gray!12}46.7 & 68.8 & 87.2 & 43.0 & 78.9 & \cellcolor{gray!12}69.4 \\
DL-g$^{+}$ & 3 & \textbf{90.7} & \textbf{76.9} & \textbf{44.9} & \textbf{81.2} & \textbf{13.7} & 31.1 & \textbf{45.6} & 75.1 & \cellcolor{gray!12}\textbf{57.4} & \textbf{80.3} & 89.4 & \textbf{59.2} & \textbf{83.8} & \cellcolor{gray!12}\textbf{78.2} \\
DL-g$^{+}$ + RWM & 3 & 90.6 & 75.5 & 44.7 & 81.0 & \textbf{13.7} & 30.9 & 44.7 & \textbf{75.3} & \cellcolor{gray!12}57.1 & 79.4 & 89.4 & 58.6 & 83.7 & \cellcolor{gray!12}77.8 \\
DL-g$^{+}$ + RWM$_{\rm FA}$ & 3 & 88.8 & 67.8 & 39.4 & 78.2 & 10.5 & 23.6 & 30.3 & 72.7 & \cellcolor{gray!12}51.4 & 72.3 & 89.2 & 48.6 & 80.1 & \cellcolor{gray!12}72.6 \\%
\bottomrule
\end{tabular}\end{adjustbox}
\end{table*}

\subsection{Comparison with the state of the art}
\label{sec:sota}
Table~\ref{tab:sota} compares \method{} with TruFor, Mesorch and IML-ViT on the twelve corpora that none of the methods trains on. The strongest baseline, IML-ViT, reaches {43.5}\% on the eight unseen corpora and {58.7}\% on the external benchmarks. DL-g alone already surpasses every baseline on both means ({44.7}\% and {67.2}\%), the residual world model raises it to {46.7}\% and {69.4}\%, and DL-g$^{+}$ reaches {57.4}\% and {78.2}\%, margins of {+13.9}{} and {+19.5}{} points. DL-g$^{+}$ outperforms every baseline on {10}{} of the {12}{} corpora. The margins are largest on generative edits and document text: AutoSplice ({83.8}{} vs.\ {30.2}\% for TruFor, the best baseline there), CocoGlide ({76.9}{} vs.\ {45.5}\% for Mesorch) and DocTamper ({44.9}{} vs.\ {21.9}\% for TruFor). IML-ViT stays ahead only on Columbia and CoMoFoD, uncompressed splicing and classic copy-move, which plausibly favour its high-resolution input. On the three corpora that every method trains on, all methods except DL-B lie within {78.4}--{85.2}\% (see \supp), so these gains reflect generalization, not in-domain fitting. Figure~\ref{fig:qual} shows qualitative examples.

\begin{table}[t]
\centering\small
\caption{Beyond one threshold, on the corpora of Tab.~\ref{tab:sota}. Mean pixel AUC on the eight unseen corpora (U) and the four external benchmarks (E); image-level detection AUC on the unseen (CASIA v1, RTM, CoMoFoD, Korus) and external corpora that contain authentic images; on the 48,914 authentic test-OOD images at threshold 0.5, FA: \% of images with any positive pixel, Area: mean \% of pixels flagged. Image score: TruFor's and our detection heads; map maximum for Mesorch and IML-ViT, which have none. Bold: best.}
\label{tab:thrfree}
\setlength{\tabcolsep}{2.4pt}
\begin{adjustbox}{max width=\linewidth}
\begin{tabular}{lccccccc}\toprule
& & \multicolumn{2}{c}{Pixel AUC} & \multicolumn{2}{c}{Image AUC} & \multicolumn{2}{c}{Authentic, @0.5}\\\cmidrule(lr){3-4}\cmidrule(lr){5-6}\cmidrule(lr){7-8}
Method & $n$ & U & E & U & E & FA$\downarrow$ & Area$\downarrow$\\\midrule
TruFor~\cite{guillaro2023trufor}$^\dagger$ & 1 & 84.7 & 87.5 & 69.7 & 78.4 & 98.2 & 7.36 \\
Mesorch~\cite{zhu2025mesorch}$^\dagger$ & 1 & 84.6 & 89.6 & 67.8 & 76.7 & 48.7 & 1.68 \\
IML-ViT~\cite{ma2023imlvit}$^\dagger$ & 1 & 84.4 & 90.4 & 68.4 & 79.0 & 99.7 & 4.39 \\
\midrule
DL-g & 3 & 85.8 & 92.8 & 77.3 & 93.5 & 50.6 & 1.35 \\
DL-g + RWM & 3 & 86.3 & 92.9 & 78.2 & 93.8 & 63.2 & 1.84 \\
DL-g$^{+}$ & 3 & \textbf{91.0} & \textbf{95.4} & \textbf{80.4} & \textbf{94.9} & 87.6 & 1.77 \\
DL-g$^{+}$ + RWM$_{\rm FA}$ & 3 & 89.6 & 95.3 & 80.0 & 94.5 & \textbf{32.4} & \textbf{1.15} \\%
\bottomrule
\end{tabular}\end{adjustbox}
\end{table}

\smallskip
\noindent
{\bf The localization ranking does not depend on the threshold.} Because $F_1$ at 0.5 rewards calibration as well as localization, Tab.~\ref{tab:thrfree} adds threshold-free and authentic-image measures on the same corpora. DL-g$^{+}$ raises mean pixel AUC from {84.7}{} (best baseline) to {91.0}{} on unseen corpora and from {90.4}{} to {95.4}{} on external ones, and the margin widens at image level, where it separates manipulated from authentic images with AUC {80.4}{} vs.\ {69.7}{} and {94.9}{} vs.\ {79.0}{}. DL-g already leads on all four measures, and RWM improves it on all four, although at 0.5 it also raises DL-g's false alarms ({50.6}\% to {63.2}\%); RWM$_{\rm FA}$ lowers all four AUCs of DL-g$^{+}$ slightly, so it moves the operating point rather than improving separation. On authentic images, TruFor and IML-ViT flag pixels in {98.2}\% and {99.7}\% of images and Mesorch in {48.7}\%, whereas RWM$_{\rm FA}$ attains both the lowest rate ({32.4}\%) and the smallest flagged area ({1.15}\% of pixels vs.\ {1.68}\% for the best baseline).

\begin{figure*}[t]
\centering
\csname figtenpt\endcsname\setlength{\tabcolsep}{0.8pt}\renewcommand{\arraystretch}{0}\footnotesize
\newcommand{\qL}[1]{\rotatebox{90}{\makebox[0.098\textwidth][c]{\scriptsize #1}}}
\begin{tabular}{@{}ccccccc@{}}
\rule{0pt}{2.4ex}& Input & Ground truth & TruFor & DL-g & DL-g + RWM & DL-g$^{+}$\\[3pt]
\qL{Korus} & \includegraphics[width=0.157\textwidth,height=0.098\textwidth,keepaspectratio]{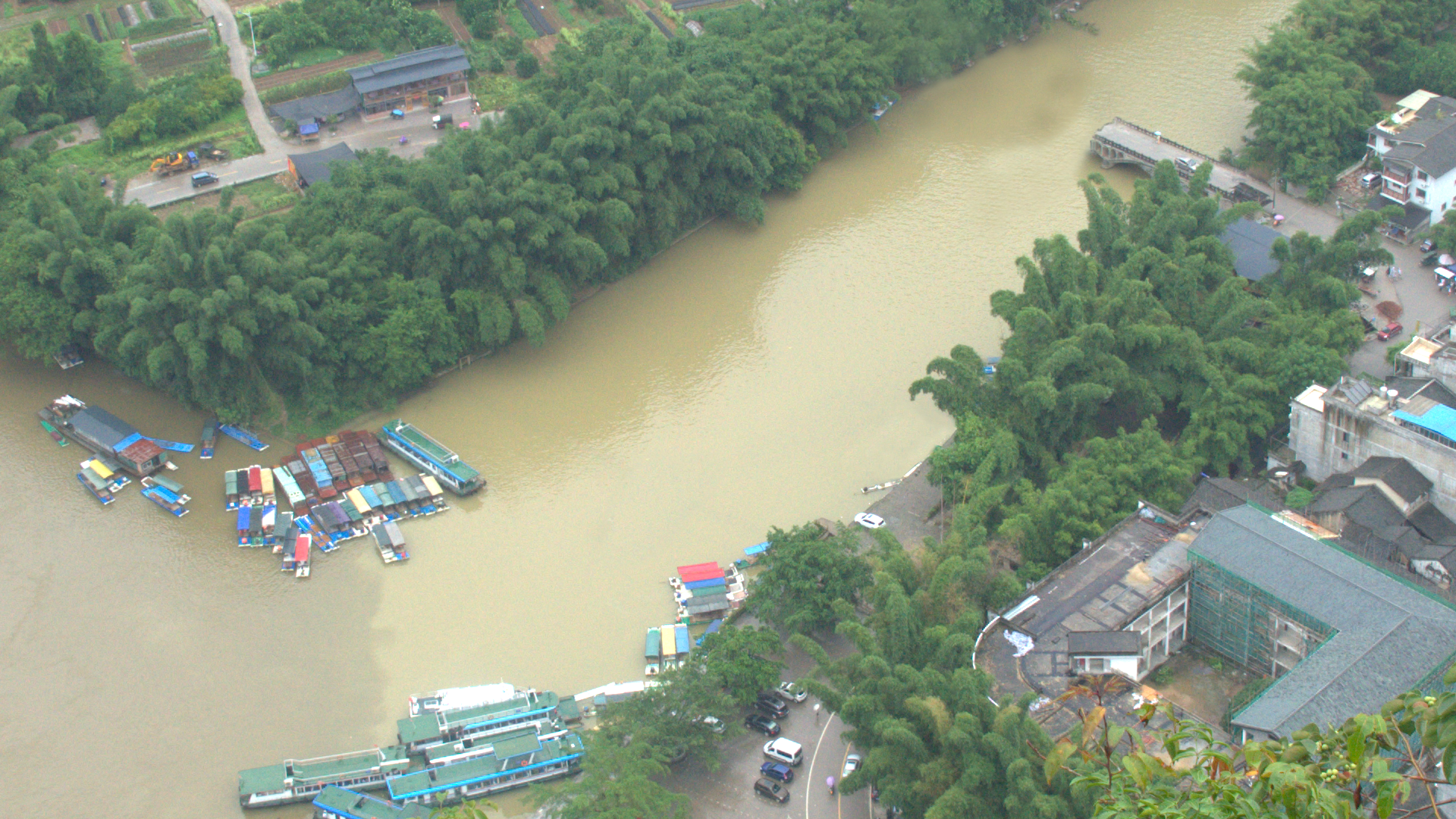} & \includegraphics[width=0.157\textwidth,height=0.098\textwidth,keepaspectratio]{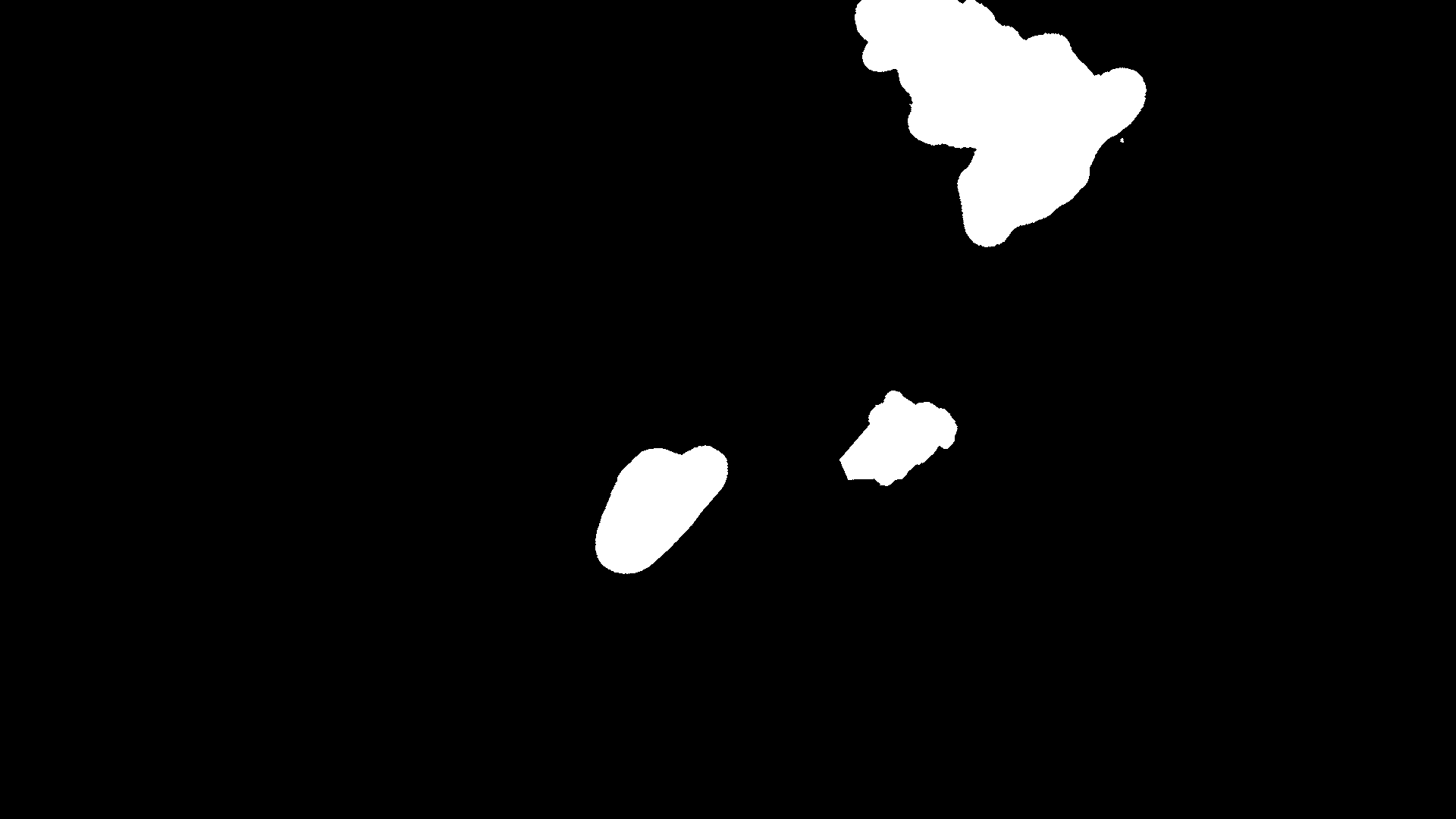} & \includegraphics[width=0.157\textwidth,height=0.098\textwidth,keepaspectratio]{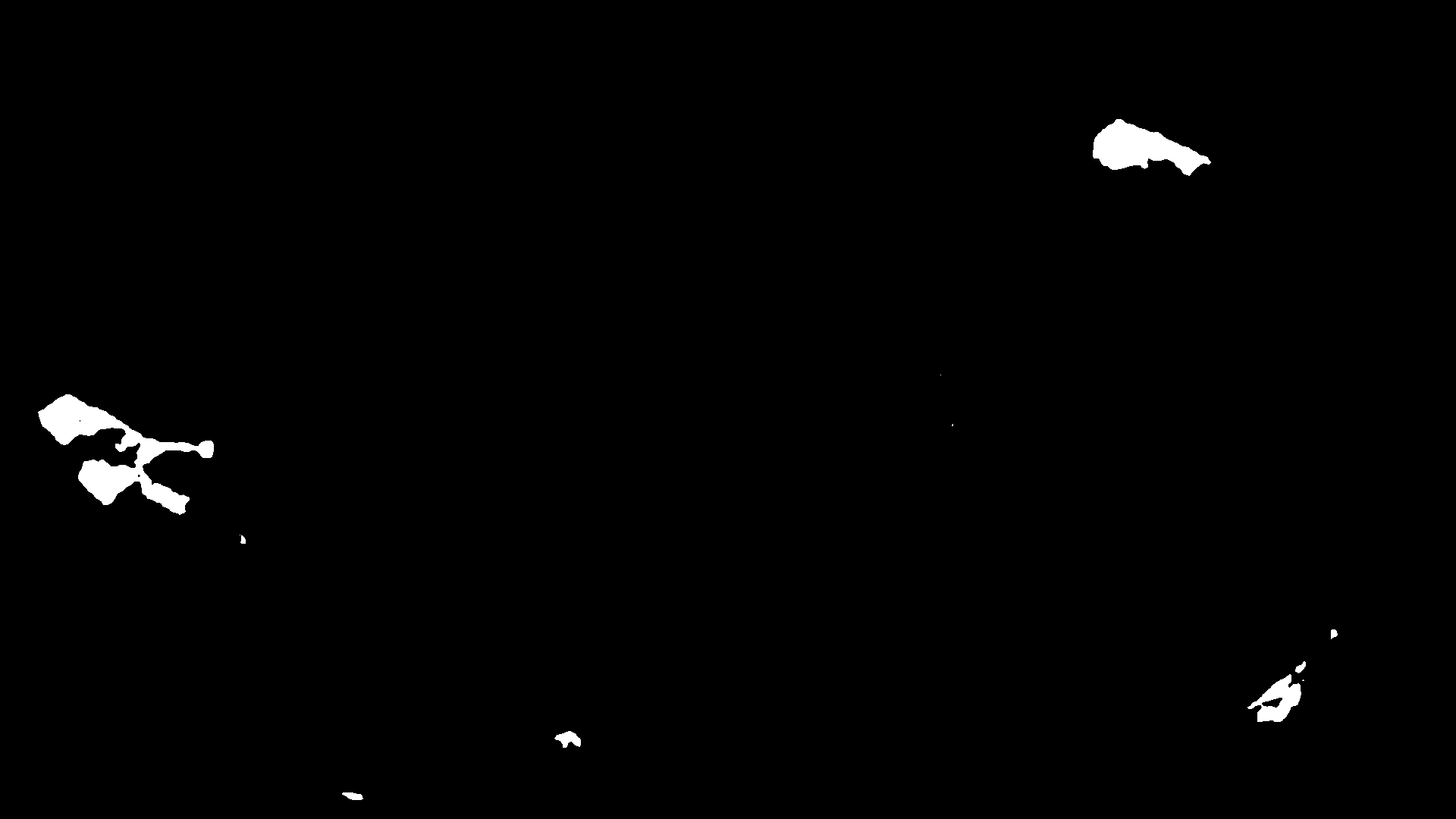} & \includegraphics[width=0.157\textwidth,height=0.098\textwidth,keepaspectratio]{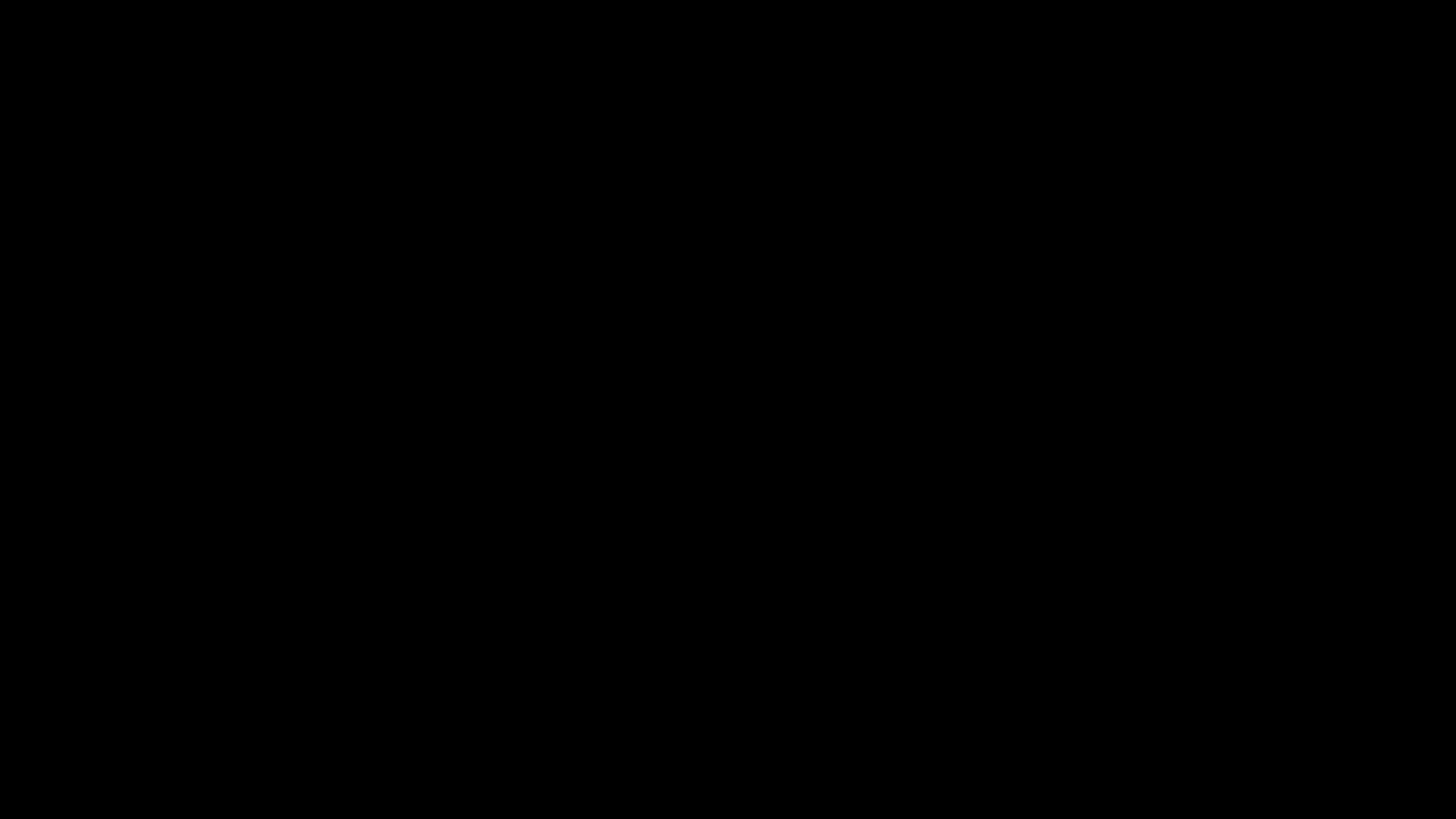} & \includegraphics[width=0.157\textwidth,height=0.098\textwidth,keepaspectratio]{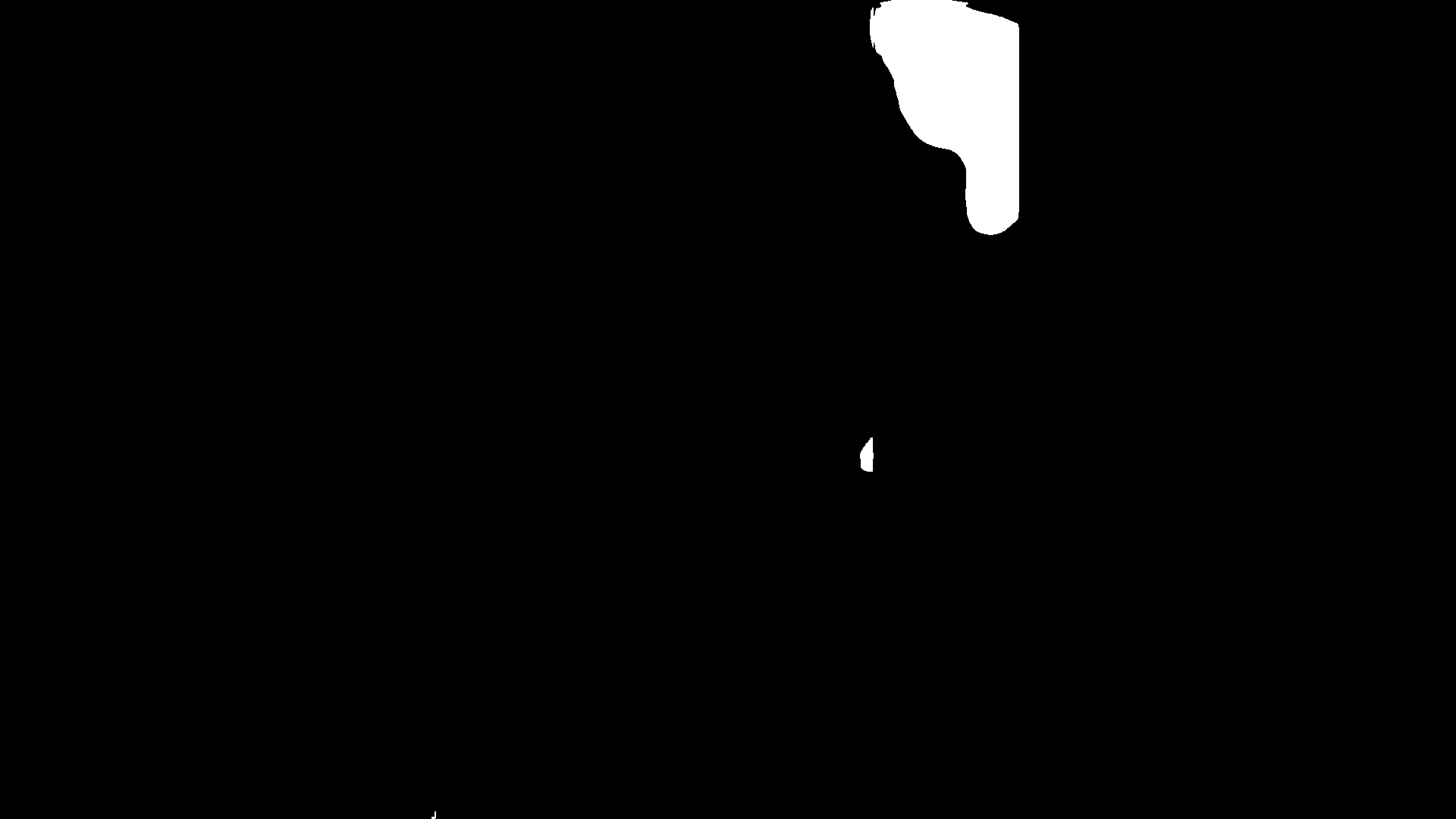} & \includegraphics[width=0.157\textwidth,height=0.098\textwidth,keepaspectratio]{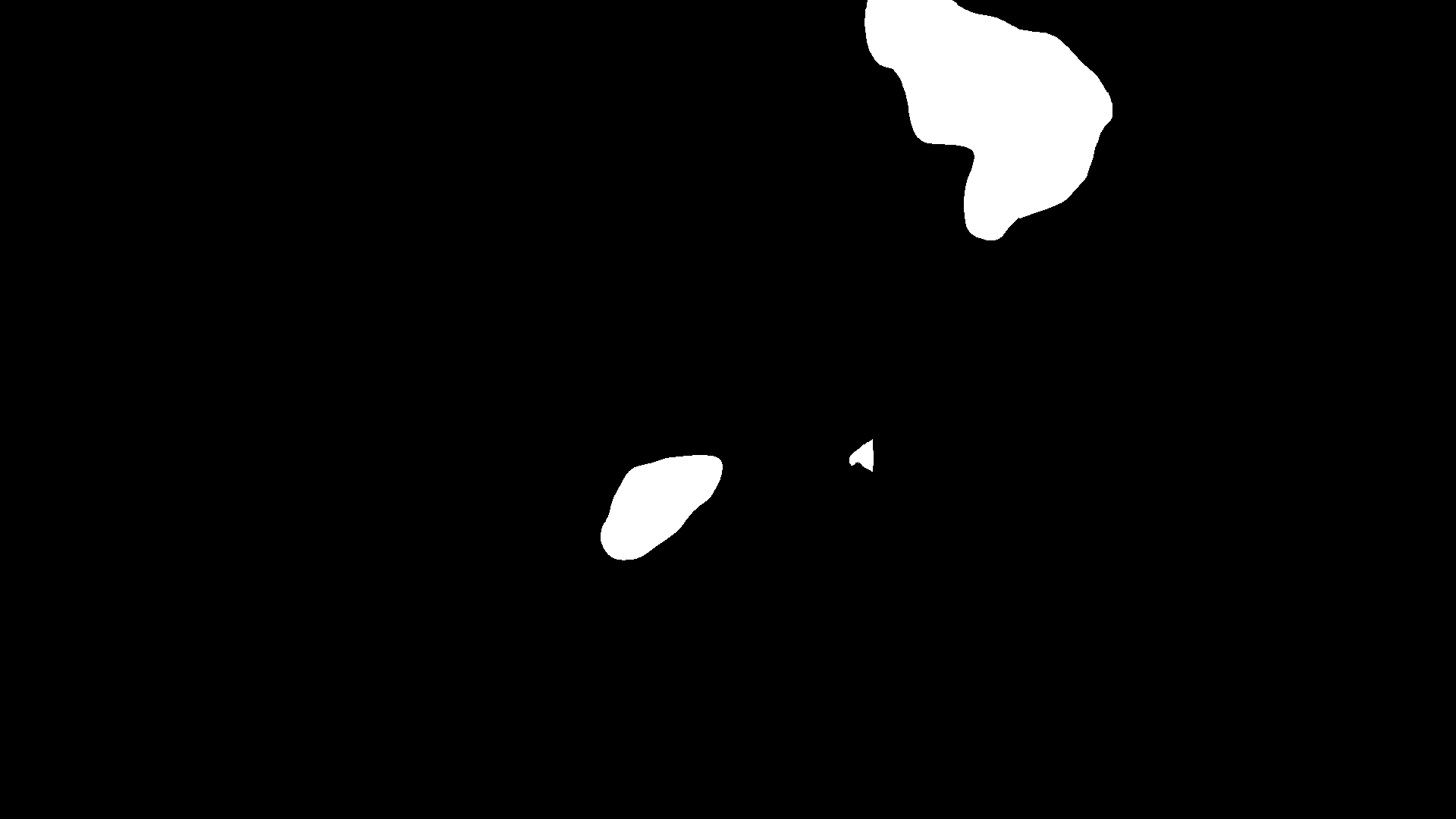}\\[\ifdefined\figtenpt 3pt\else 0.8pt\fi]
\qL{DocTamper} & \includegraphics[width=0.157\textwidth,height=0.098\textwidth,keepaspectratio]{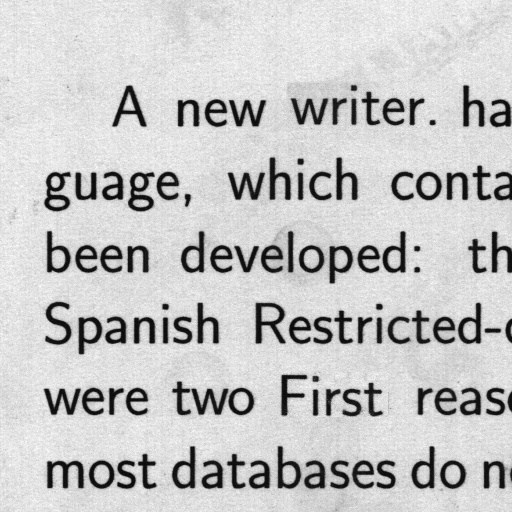} & \includegraphics[width=0.157\textwidth,height=0.098\textwidth,keepaspectratio]{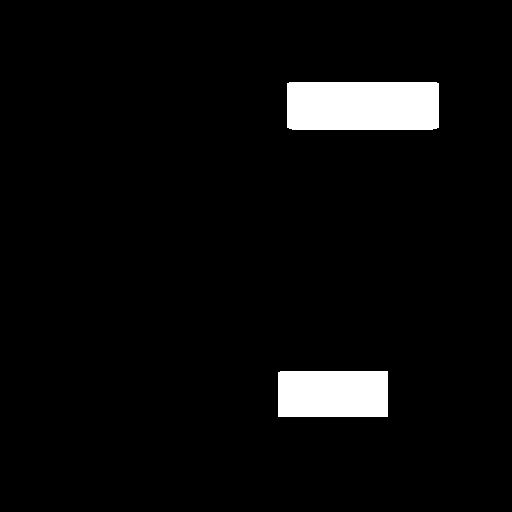} & \includegraphics[width=0.157\textwidth,height=0.098\textwidth,keepaspectratio]{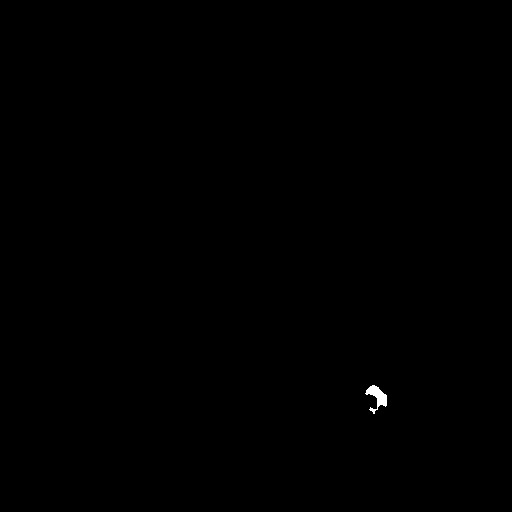} & \includegraphics[width=0.157\textwidth,height=0.098\textwidth,keepaspectratio]{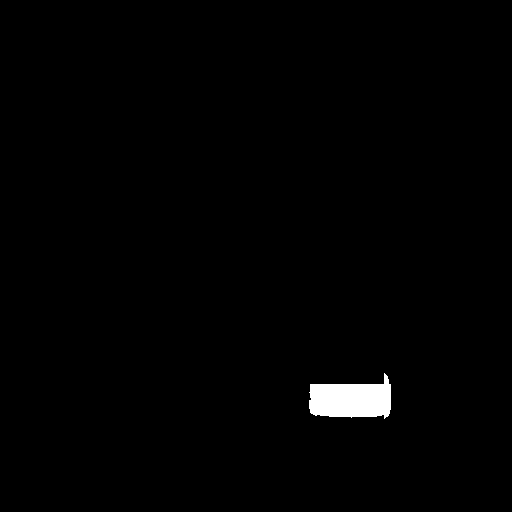} & \includegraphics[width=0.157\textwidth,height=0.098\textwidth,keepaspectratio]{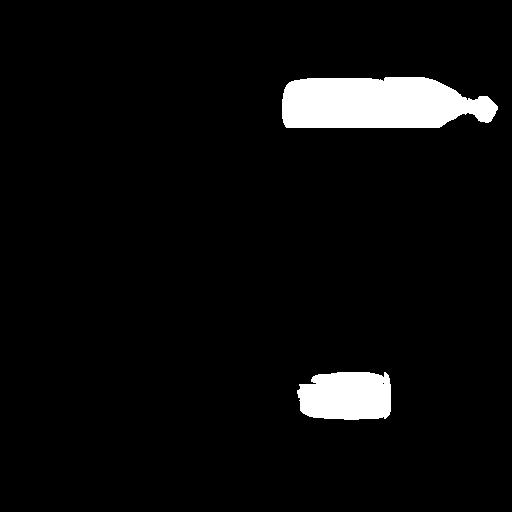} & \includegraphics[width=0.157\textwidth,height=0.098\textwidth,keepaspectratio]{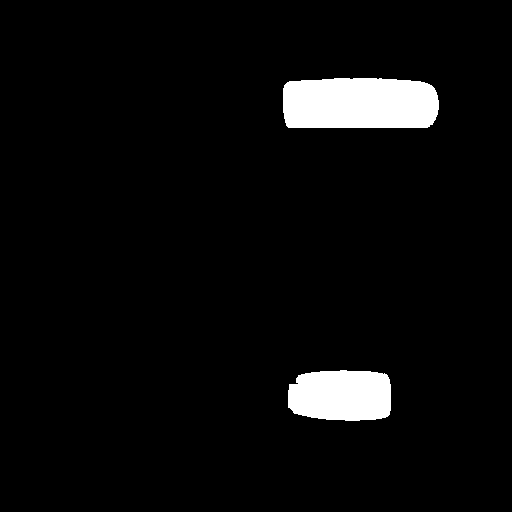}\\[\ifdefined\figtenpt 3pt\else 0.8pt\fi]
\qL{SD inpainting} & \includegraphics[width=0.157\textwidth,height=0.098\textwidth,keepaspectratio]{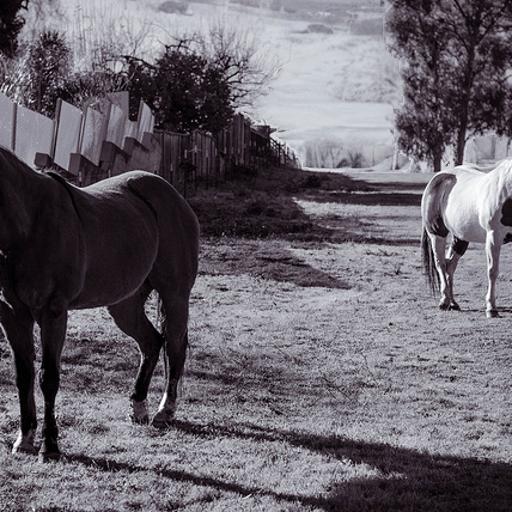} & \includegraphics[width=0.157\textwidth,height=0.098\textwidth,keepaspectratio]{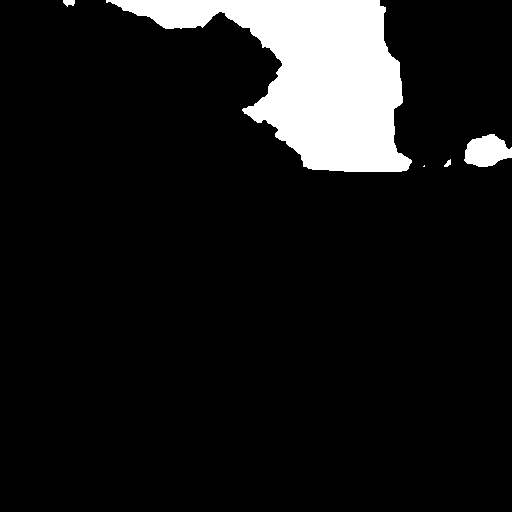} & \includegraphics[width=0.157\textwidth,height=0.098\textwidth,keepaspectratio]{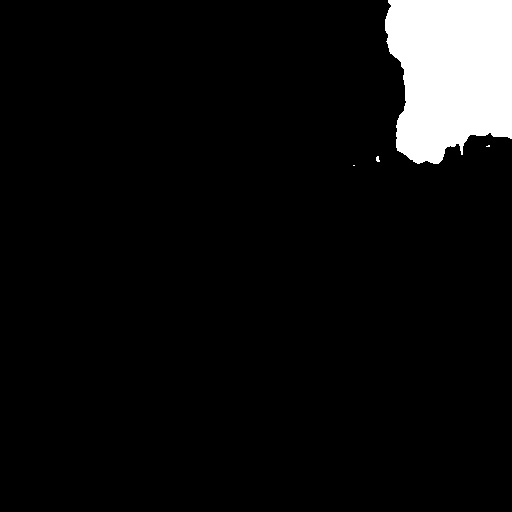} & \includegraphics[width=0.157\textwidth,height=0.098\textwidth,keepaspectratio]{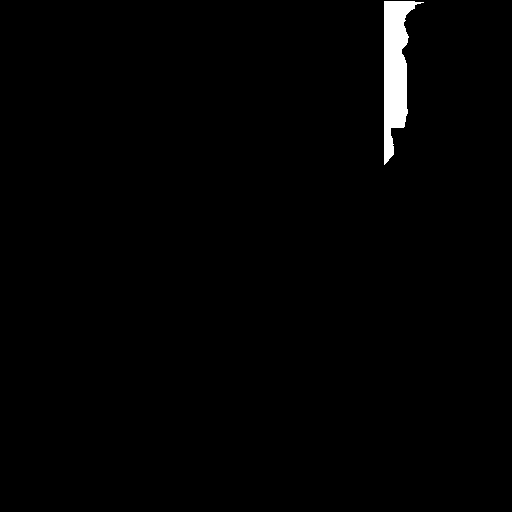} & \includegraphics[width=0.157\textwidth,height=0.098\textwidth,keepaspectratio]{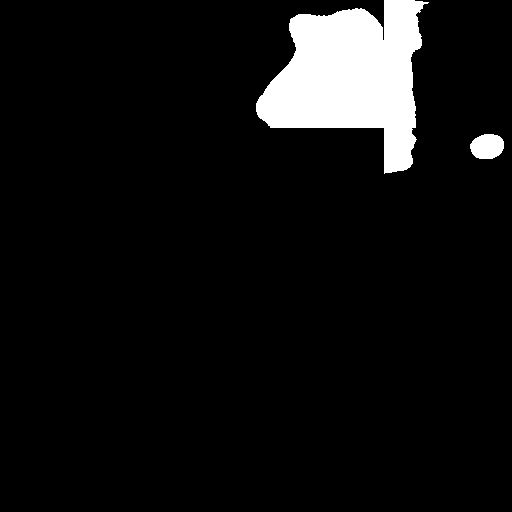} & \includegraphics[width=0.157\textwidth,height=0.098\textwidth,keepaspectratio]{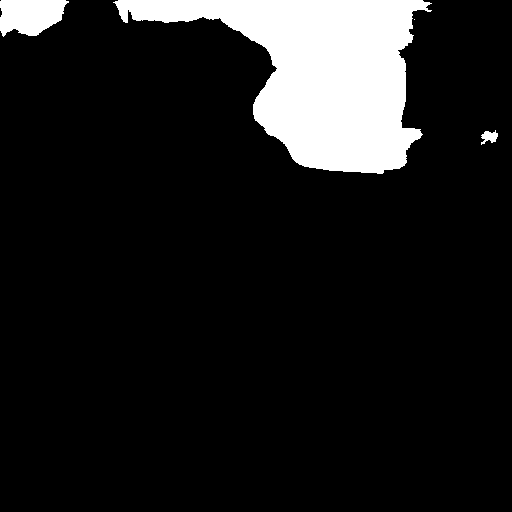}\\[\ifdefined\figtenpt 3pt\else 0.8pt\fi]
\qL{CocoGlide} & \includegraphics[width=0.157\textwidth,height=0.098\textwidth,keepaspectratio]{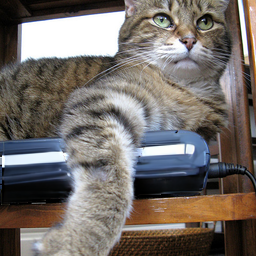} & \includegraphics[width=0.157\textwidth,height=0.098\textwidth,keepaspectratio]{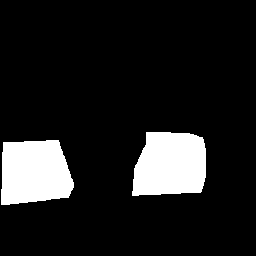} & \includegraphics[width=0.157\textwidth,height=0.098\textwidth,keepaspectratio]{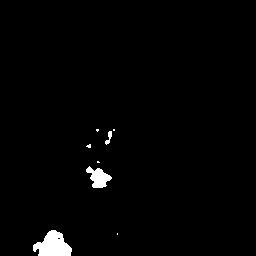} & \includegraphics[width=0.157\textwidth,height=0.098\textwidth,keepaspectratio]{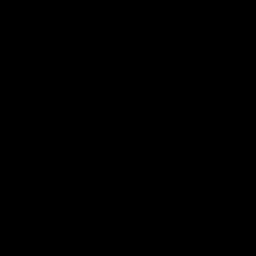} & \includegraphics[width=0.157\textwidth,height=0.098\textwidth,keepaspectratio]{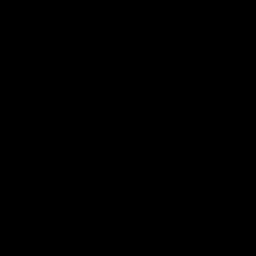} & \includegraphics[width=0.157\textwidth,height=0.098\textwidth,keepaspectratio]{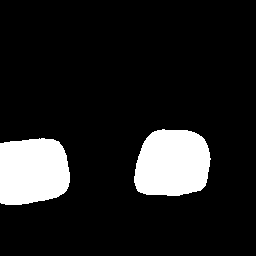}\\[\ifdefined\figtenpt 3pt\else 0.8pt\fi]
\qL{MIML} & \includegraphics[width=0.157\textwidth,height=0.098\textwidth,keepaspectratio]{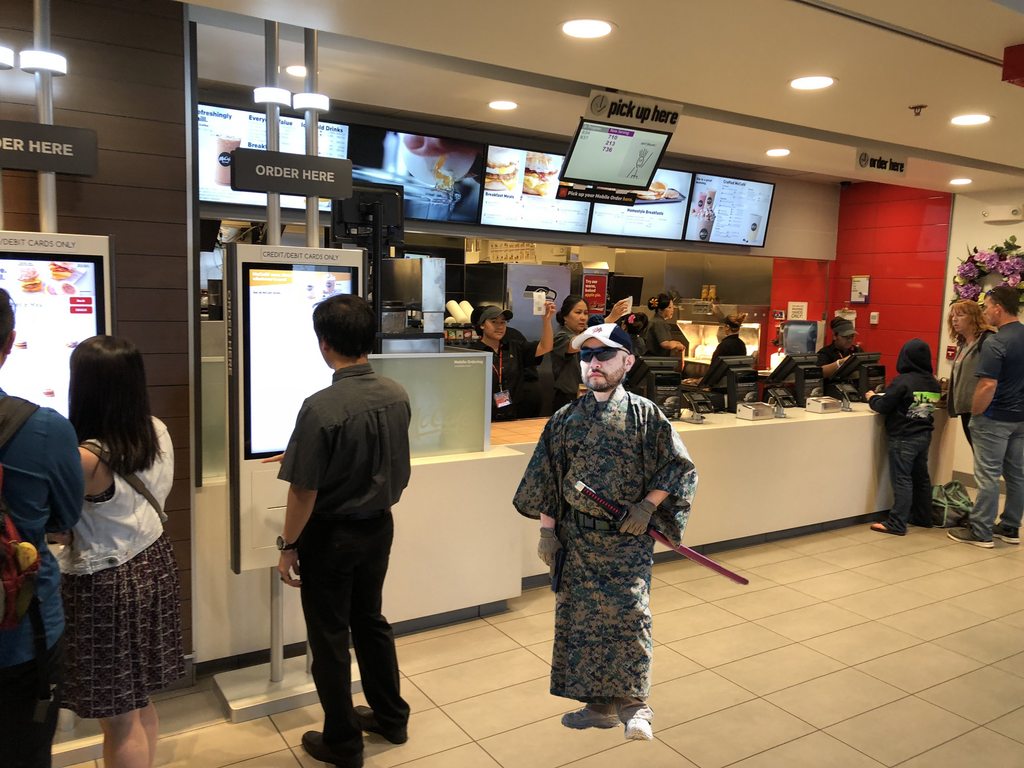} & \includegraphics[width=0.157\textwidth,height=0.098\textwidth,keepaspectratio]{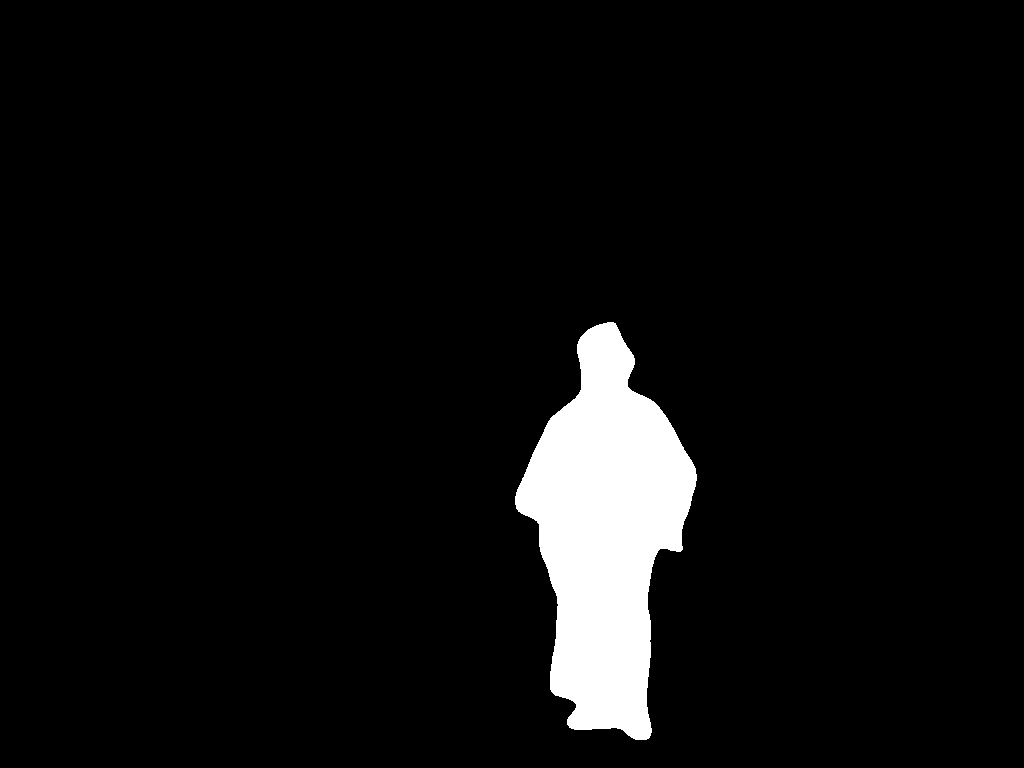} & \includegraphics[width=0.157\textwidth,height=0.098\textwidth,keepaspectratio]{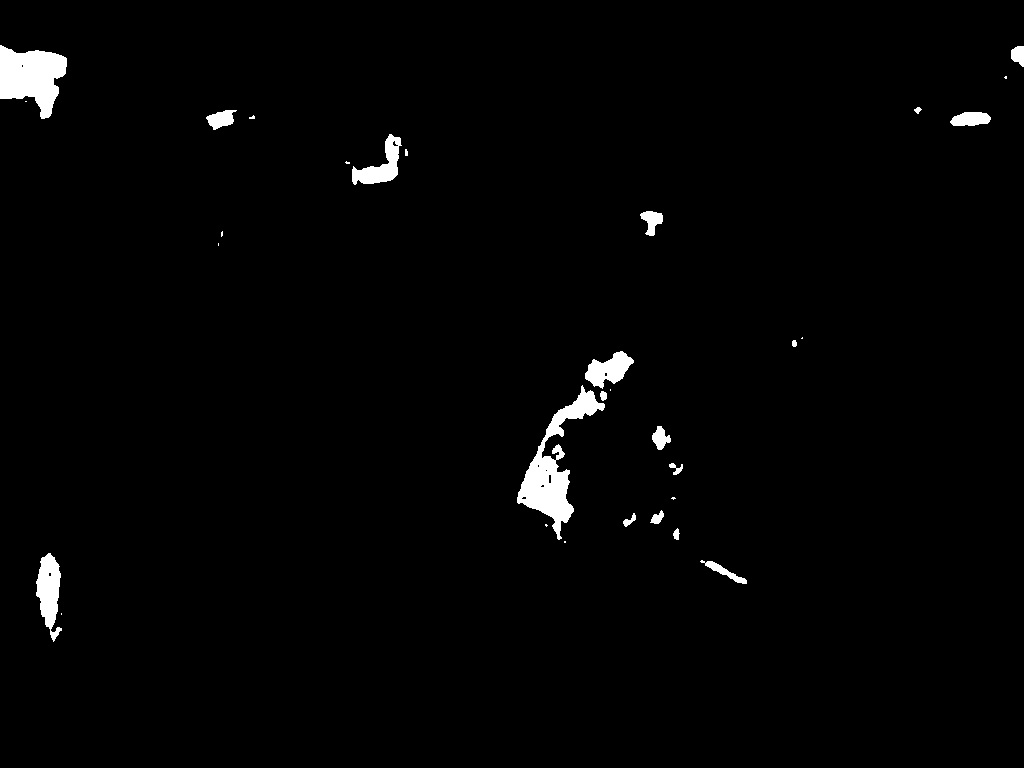} & \includegraphics[width=0.157\textwidth,height=0.098\textwidth,keepaspectratio]{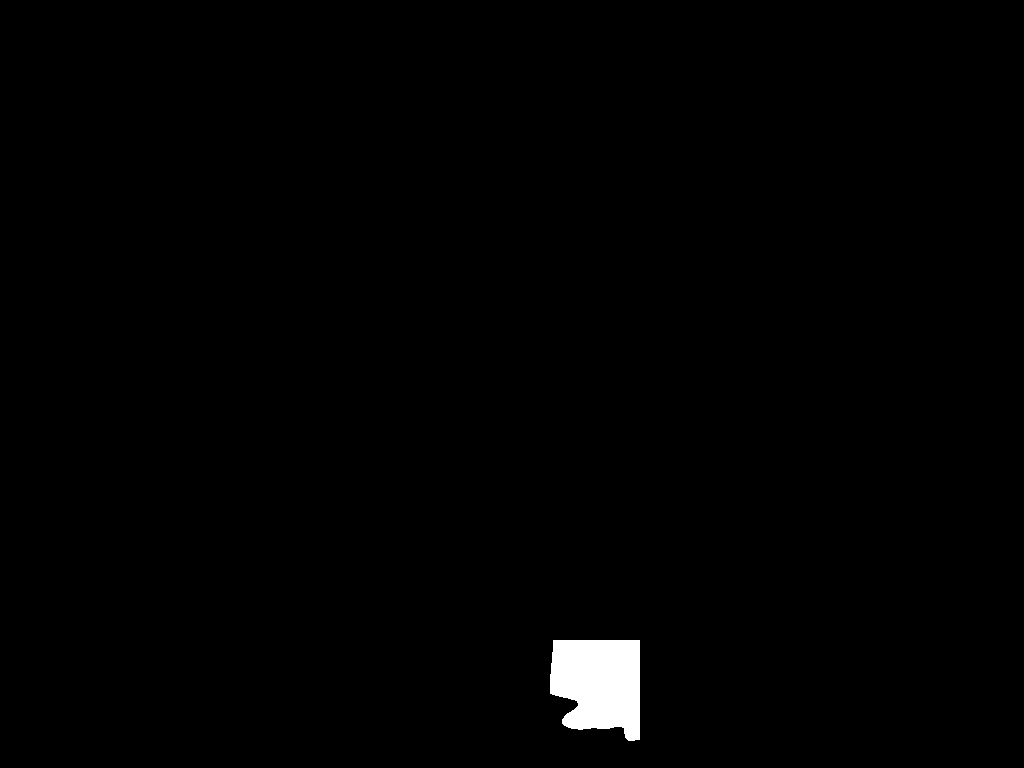} & \includegraphics[width=0.157\textwidth,height=0.098\textwidth,keepaspectratio]{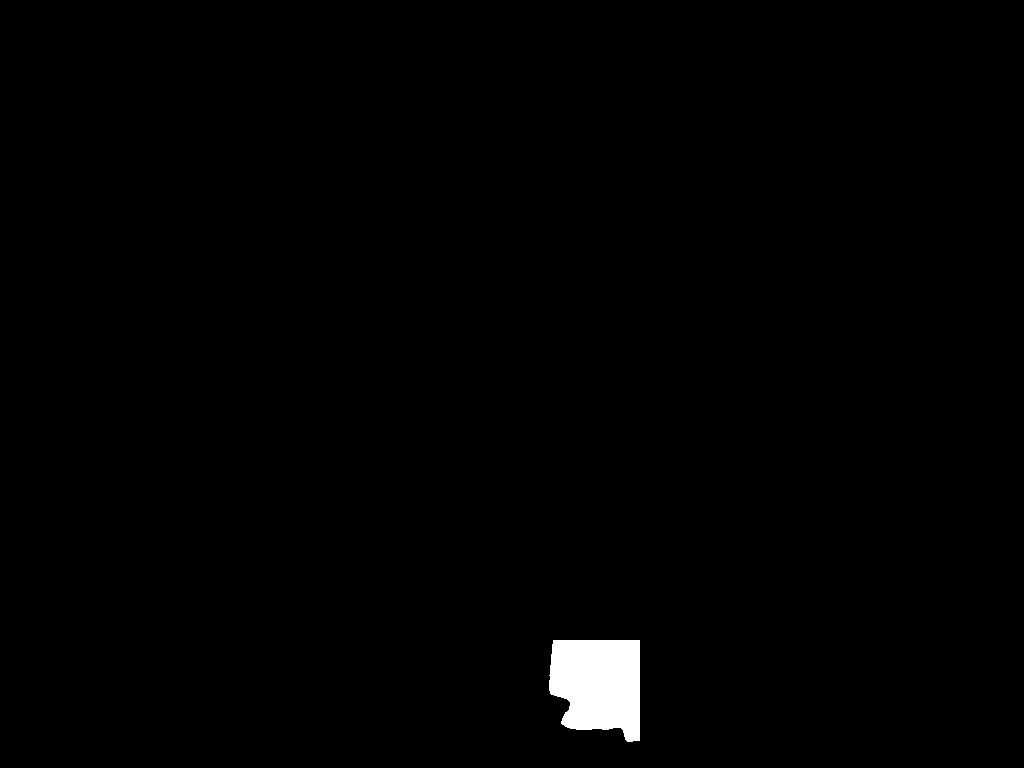} & \includegraphics[width=0.157\textwidth,height=0.098\textwidth,keepaspectratio]{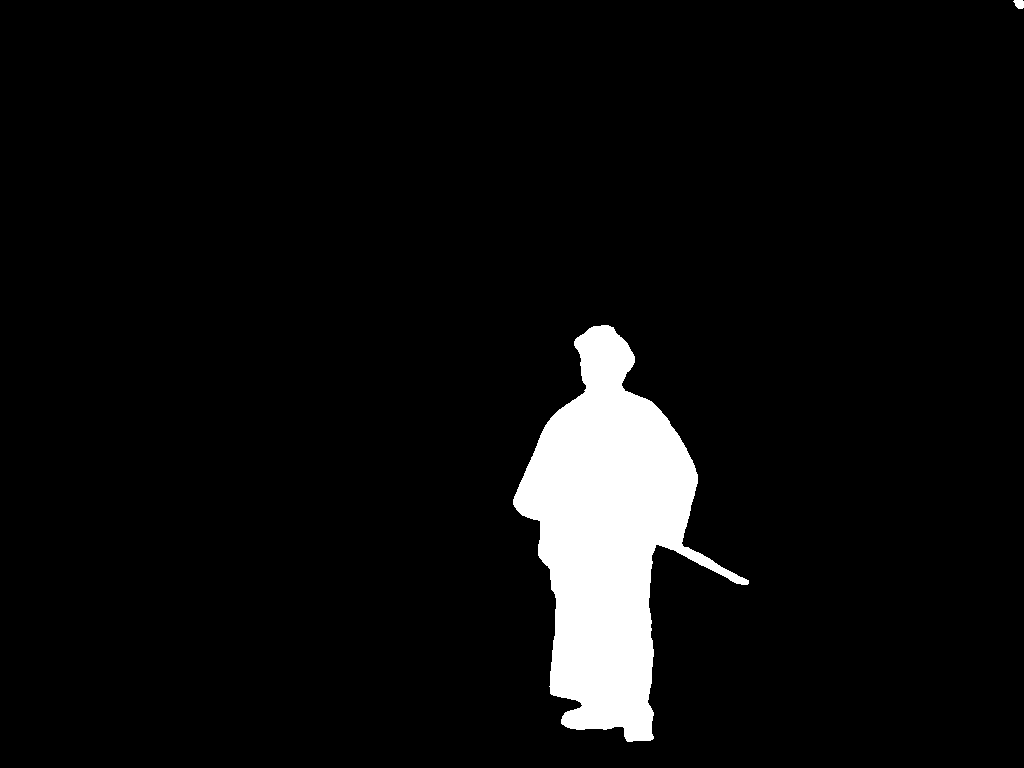}\\[\ifdefined\figtenpt 3pt\else 0.8pt\fi]
\end{tabular}
\caption{Qualitative results: binary masks at threshold 0.5. Per-image pixel $F_1$ of TruFor / DL-g / DL-g + RWM / DL-g$^{+}$, by row: Korus 0.01 / 0.00 / 0.55 / 0.86; DocTamper 0.04 / 0.34 / 0.84 / 0.92; SD inpainting 0.00 / 0.10 / 0.66 / 0.87; CocoGlide 0.00 / 0.00 / 0.00 / 0.95; MIML 0.19 / 0.29 / 0.29 / 0.97 (all but SD inpainting are unseen by every model). Rows 1--3: RWM recovers edits its frozen base misses; rows 4--5: the added data of DL-g$^{+}$ finds generative and composited edits. Selected best cases (largest $F_1$ margin of a model over TruFor and DL-g); average behaviour is in Tabs.~\ref{tab:sota} and~\ref{tab:ladder}, and failure cases are in \supp.}
\label{fig:qual}
\end{figure*}

\begin{table}[t]
\centering\small
\caption{What drives the gains: corpus-macro $F_1$ (\%) at the validation threshold on test-standard (all and unseen corpora), test-OOD, fully generated images (Gen.), test-robust and the external benchmarks (Ext.); FA: \% of authentic test-OOD images with any positive pixel (validation threshold). Mean over $n$ seeds (standard deviations in \supp). RWM rows train only the world model on the frozen localizer above (on DL-g with the generated pairs; same data: Tab.~\ref{tab:integ}). RWM rows under DL-g$^{+}$ are trained on each of its seeds; ft.\ localizer: seed 0 of DL-g$^{+}$ (FA {66.3}) fine-tuned six more epochs, without or with $\mathcal L_{\rm FA}$.}
\label{tab:ladder}
\setlength{\tabcolsep}{2pt}
\begin{adjustbox}{max width=\linewidth}
\begin{tabular}{lcccccccc}\toprule
Model & $n$ & Std & Unseen & OOD & Gen. & Robust & Ext. & FA$\downarrow$\\\midrule
DL-B & 3 & 64.7 & 53.0 & 27.1 & 72.3 & 8.3 & 54.7 & 55.9 \\
DL-g & 3 & 73.0 & 62.7 & 35.0 & 78.5 & 18.3 & 66.7 & 48.3 \\
\quad + RWM & 3 & 73.7 & 64.1 & 35.5 & 79.6 & 20.0 & 68.2 & 55.2 \\
\midrule
DL-g, 4 more epochs & 1 & 75.1 & 65.9 & 38.1 & 82.2 & 22.9 & 69.3 & 60.0 \\
\quad + generated pairs & 1 & 75.0 & 66.8 & 37.0 & 78.7 & 21.8 & 68.5 & 68.3 \\
\quad + real edits (DL-g$^{+}$) & 3 & 78.6 & 74.0 & 37.2 & 73.2 & 25.8 & 74.6 & 62.0 \\
\quad\quad + RWM & 3 & 78.6 & 74.1 & 37.3 & 75.1 & 26.3 & 75.0 & 68.5 \\
\quad\quad + RWM$_{\rm FA}$ & 3 & 77.0 & 71.5 & 36.7 & 77.9 & 23.3 & 73.7 & 38.4 \\
\quad\quad ft.\ localizer & 1 & 78.7 & 74.5 & 38.0 & 76.3 & 23.0 & 73.5 & 70.7 \\
\quad\quad ft.\ localizer, $\mathcal L_{\rm FA}$ & 1 & 76.9 & 72.0 & 37.1 & 76.5 & 17.1 & 69.5 & 53.6 \\%
\bottomrule
\end{tabular}\end{adjustbox}
\end{table}

\subsection{What drives the gains}
\label{sec:ladder}
Table~\ref{tab:ladder} decomposes the improvement. Replacing ViT-B by ViT-g, both LoRA-adapted and fused with the same trace streams, adds {+8.3}{} test-standard, {+9.7}{} unseen-corpus, {+7.8}{} OOD and {+12.1}{} external points and changes the false-alarm rate by {\mbox{-7.5}}{} points. Real manual edits are the most data-efficient addition: 2,009 IMD2020 edits add {+7.2}{} unseen-corpus and {+6.1}{} external points on top of the generated pairs (intermediate rows: one seed), at $-5.5$ points on fully generated images, and the complete recipe adds {+11.3}{} and {+7.9}{} over DL-g. Fine-tuning without the authentic-image term of DL-g (Sec.~\ref{sec:localizer}) raises false alarms (from {48.3}\% to {62.0}\% for DL-g$^{+}$); RWM$_{\rm FA}$ removes this increase (Sec.~\ref{sec:rwm}).

\subsection{The residual world model}
\label{sec:rwm}

\smallskip
\noindent
{\bf Consistent gains, largest on unseen data.} On DL-g, RWM improves every $F_1$ metric of Tab.~\ref{tab:ladder}: {+0.7}{} test-standard, {+1.4}{} unseen, {+0.6}{} OOD, {+1.6}{} test-robust and {+1.5}{} external points; only FA rises ({+6.9}). Each gain is positive on all {3}{} seeds, measured against the seed's own frozen base; the smallest per-seed gains are {+0.8}{} unseen, {+1.2}{} test-robust and {+1.4}{} external. The gain on unseen corpora is twice that on test-standard as a whole, consistent with \ref{hyp:transfer}, although the test-OOD gain is not larger; attributing it to the authentic-only targets would require ablating them. Part of the gain remains without the generated pairs these models also see: trained on DL-g's own data (one seed), the residual still improves unseen, OOD, test-robust and external $F_1$ ({+0.5}{} unseen, {+0.8}{} OOD, {+1.1}{} test-robust, {+0.5}{} external; Tab.~\ref{tab:integ}), but not test-standard ({\mbox{-0.2}}).

\smallskip
\noindent
{\bf A false-alarm verifier.} On DL-g$^{+}$, whose localization is already strong, the world model's main value is verification. We train it on each of the {3}{} seeds of DL-g$^{+}$ and compare every run with its own frozen base. The plain residual preserves localization ({0.0}{} test-standard, {+0.4}{} external). With the authentic-image objective, RWM$_{\rm FA}$ lowers the false-alarm rate from {62.0}\% to {38.4}\% ({38}\% relative); its seeds ({26.6}--{46.9}\%) all lie below every seed of DL-g$^{+}$ ({56.7}--{66.3}\%), at {\mbox{-1.6}}{} test-standard, {\mbox{-2.5}}{} unseen and {\mbox{-2.5}}{} test-robust points, and it remains {+7.9}{} and {+13.9}{} points ahead of the strongest baseline (Tab.~\ref{tab:sota}). Because the localizer is frozen, this change comes from the world-model branch alone (Prop.~\ref{prop:exact}), and in a matched single-seed control the residual is the better way to obtain it: fine-tuning seed 0 of DL-g$^{+}$ itself for six more epochs under the same objective lowers the false-alarm rate only from {66.3}\% to {53.6}\% and erodes generalization; against this matched control, RWM$_{\rm FA}$ on the same seed has fewer false alarms ({46.9}\% vs.\ {53.6}\%) and {+6.0}{} test-robust, {+6.1}{} external and {+2.2}{} OOD points more, with similar test-standard and equal unseen-corpus $F_1$ ({+0.4}{} and {+0.0}).

\smallskip
\noindent
{\bf Edits are less predictable from context.} To test \ref{hyp:context} directly, we take 2,113 locally edited images from the stratified test-OOD and test-robust subsets and the external benchmarks, run one $384{\times}384$ crop centred on the edit through RWM on DL-g, and compare the blind-spot discrepancy $d_A$ of edited and authentic cells. $d_A$ separates them with a mean per-image AUROC of 0.71 (0.71, 0.71 and 0.71 for the three seeds; above 0.5 in 84\% of images), against 0.67 for the distance from the image-independent prior, $d_N$. It is above chance on every corpus except So-Fake-OOD (0.51), whose generative edits replace the subject, and is weakest on Columbia (0.55; App.~\ref{app:results}, Tab.~\ref{tab:h1}).

\smallskip
\noindent
{\bf The localizer relies on the evidence.} Zeroing all world-model maps of RWM at inference lowers $F_1$ on every seed (seed means: {\mbox{-2.1}}{} points on the shifted validation split, {\mbox{-1.1}}{} on test-OOD, {\mbox{-2.8}}{} on test-robust). Among single inputs, the pass-B maps and hidden states, which at inference equal those of the camera-prior pass N (Sec.~\ref{sec:wm}), have the largest effect ({\mbox{-1.6}}{} test-robust, on 2 of 3 seeds; the pass-N hidden states do not depend on the image, so part of this effect is a shift of the evidence network's input rather than removed evidence), followed by the support logit ({\mbox{-0.7}}); no single map is indispensable (App.~\ref{app:results}).

\smallskip
\noindent
{\bf The world model recovers the pre-edit state.} On {1{,}393}{} paired test-standard edits, the pass-B prediction with the true support is closer to the trace state of the real original than the edited image's own state is in {92}\% of images (skill $1-\mathrm{MSE}/\mathrm{MSE}_{\rm identity}={+0.70}$, against {+0.53}{} for the image-independent camera prior; measured on the gated variant of the module, on test edits of training corpora). The world model thus estimates the pre-edit trace state of an edited region, and context improves on the prior; a direct localizer has no such output. This estimate needs a support that isolates the edit; at inference the residual models' support covers almost the whole crop (Sec.~\ref{sec:wm}), so the localization gains above come from the other evidence.

\begin{table}[t]
\centering\small
\caption{Integration matters. World model minus its matched direct localizer (same encoder, decoder and schedule; same data except that RWM also trains on the generated pairs), in $F_1$ points at the validation threshold; FA in points (negative is better). Bold: improvement. ``Same data'': residual trained on the base's own data (one seed).}
\label{tab:integ}
\setlength{\tabcolsep}{3pt}
\begin{adjustbox}{max width=\linewidth}
\begin{tabular}{lccccccc}\toprule
Integration & $n$ & $\Delta$Std & $\Delta$Unseen & $\Delta$OOD & $\Delta$Robust & $\Delta$Ext. & $\Delta$FA\\\midrule
joint (MS-WM) & 3 & \mbox{-1.6} & \mbox{-1.8} & \mbox{-4.8} & \mbox{-1.7} & \mbox{-1.1} & \textbf{\mbox{-4.9}} \\
gated (GWM) & 3 & \mbox{-3.7} & \mbox{-3.6} & \mbox{-2.4} & \mbox{-1.6} & \mbox{-1.0} & \textbf{\mbox{-12.6}} \\
residual, same data & 1 & \mbox{-0.2} & \textbf{+0.5} & \textbf{+0.8} & \textbf{+1.1} & \textbf{+0.5} & +4.9 \\
residual (RWM) & 3 & \textbf{+0.7} & \textbf{+1.4} & \textbf{+0.6} & \textbf{+1.6} & \textbf{+1.5} & +6.9 \\%
\bottomrule
\end{tabular}\end{adjustbox}
\end{table}

\subsection{Integration makes the world model useful}
\label{sec:integration}
We test \ref{hyp:noninterf} by integrating the same masked-state design in three ways (the joint model differs in its trace state and keys; \supp), each against a direct localizer matched in encoder, decoder and seeds, and for the joint and gated models also in data and schedule; the residual model is compared with its frozen base (Tab.~\ref{tab:integ}). Trained \emph{jointly}, with its evidence entering the decoder directly (masked-state world model, MS-WM), the world model is used heavily by the decoder, yet the combined model trails its control: the evidence substitutes for, rather than adds to, what the shared trunk would otherwise learn. With \emph{gates} initialized at zero (gated world model, GWM), so that both arms coincide at the first step, training shrinks the mask gate ($|\gamma|$ of 0.031--0.044 after the first epoch, 0.013--0.023 at the end): the world-model losses compete with localization for the shared trunk. Only the \emph{residual} formulation, in which the trunk cannot move, improves on its control, and it does so on unseen-corpus, OOD, test-robust and external $F_1$ even when trained on the base's own data. Earlier edit-dynamics formulations behave like the joint model (see \supp).

\begin{table}[t]
\centering\small
\caption{Fully generated vs.\ real images on So-Fake-OOD: AUROC and AP of the image score, and AUROC within JPEG-only and PNG-only subsets. Mean over $n$ seeds. Without generated training data and format balance, generated PNGs look \emph{more} authentic than recompressed real JPEGs.}
\label{tab:fullsynth}
\setlength{\tabcolsep}{2.5pt}
\begin{adjustbox}{max width=\linewidth}
\begin{tabular}{lccccc}\toprule
Model & $n$ & AUROC & AP & JPEG & PNG\\\midrule
TruFor$^\dagger$ & 1 & 0.644 & 0.609 & 0.671 & 0.559 \\
ViT-B DL, no generated data, no format balance & 3 & 0.319 & 0.396 & 0.470 & 0.196 \\
ViT-B DL, + generated data and format balance & 3 & 0.930 & 0.934 & 0.895 & 0.950 \\
DL-g & 3 & 0.970 & 0.979 & 0.958 & 0.969 \\
DL-g$^{+}$ & 3 & 0.967 & 0.976 & 0.967 & 0.958 \\%
\bottomrule
\end{tabular}\end{adjustbox}
\end{table}

\subsection{Fully generated images and the format shortcut}
\label{sec:fullsynth}
A localizer trained without generated images scores fully generated So-Fake-OOD images as \emph{more} authentic than real ones (AUROC {0.32}{}; Tab.~\ref{tab:fullsynth}): the inversion holds even within a single format (AUROC {0.20}{} on PNG and {0.47}{} on JPEG images). Conversely, file format alone separates the classes: scoring an image by whether it is a PNG gives AUROC 0.98 for locally edited vs.\ real and 0.78 for fully generated vs.\ real images. With generated training data and format-balanced re-saving, the direct localizer reaches {0.93}{} overall and {0.90}{} / {0.95}{} within the JPEG-only / PNG-only subsets, so its decision does not rest on the format; DL-g$^{+}$ reaches {0.97}{} ({0.97}{} / {0.96}), against {0.64}{} for TruFor. We recommend reporting within-format AUROC on any benchmark whose classes differ in compression.

\begin{table}[t]
\centering\small
\caption{Scene-text (OSTF, TFR) and document (DocTamper) tampering: pixel $F_1$ (\%) at 0.5 and mean per-image pixel AUC. OSTF and TFR test splits are held out from their training splits; no model trains on DocTamper. $^\dagger$Released weights, our records.}
\label{tab:text}
\setlength{\tabcolsep}{2.5pt}
\begin{adjustbox}{max width=\linewidth}
\begin{tabular}{lccccccc}\toprule
& & \multicolumn{2}{c}{OSTF} & \multicolumn{2}{c}{TFR} & \multicolumn{2}{c}{DocTamper}\\\cmidrule(lr){3-4}\cmidrule(lr){5-6}\cmidrule(lr){7-8}
Model & $n$ & $F_1^{.5}$ & pxAUC & $F_1^{.5}$ & pxAUC & $F_1^{.5}$ & pxAUC\\\midrule
TruFor$^\dagger$ & 1 & 43.7 & 92.0 & 20.1 & 81.3 & 21.9 & 81.7 \\
Mesorch$^\dagger$ & 1 & 11.1 & 85.1 & 11.5 & 83.2 & 10.7 & 73.6 \\
IML-ViT$^\dagger$ & 1 & 31.5 & 89.0 & 21.2 & 81.3 & 16.4 & 74.1 \\
\midrule
DL-B & 3 & 75.6 & 97.8 & 43.3 & 90.7 & 36.4 & 83.4 \\
DL-g & 3 & 83.7 & 99.4 & 49.6 & 94.3 & 39.3 & 87.3 \\
DL-g$^{+}$ & 3 & 82.7 & 99.7 & 47.7 & 95.2 & 44.9 & 92.4 \\
DL-g$^{+}$ + RWM$_{\rm FA}$ & 3 & 84.1 & 99.6 & 49.7 & 94.0 & 39.4 & 89.3 \\%
\bottomrule
\end{tabular}\end{adjustbox}
\end{table}

\subsection{Scene text and documents}
\label{sec:text}
\begin{figure}[!t]
\centering
\setlength{\tabcolsep}{0.5pt}\renewcommand{\arraystretch}{0}\tiny
\newcommand{\qL}[1]{\rotatebox{90}{\makebox[0.098\linewidth][c]{#1}}}
\begin{tabular}{@{}ccccccc@{}}
\rule{0pt}{2.2ex}& Input & GT & TruFor & DL-g & +RWM & DL-g$^{+}$\\[2pt]
\qL{OSTF} & \includegraphics[width=0.157\linewidth,height=0.098\linewidth]{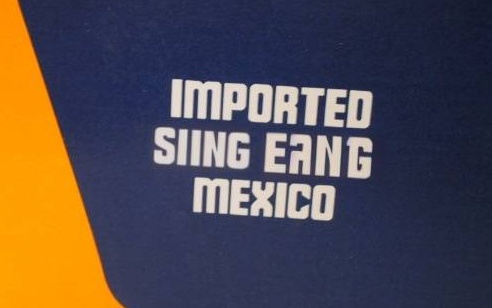} & \includegraphics[width=0.157\linewidth,height=0.098\linewidth]{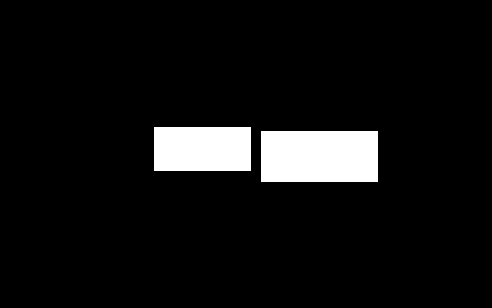} & \includegraphics[width=0.157\linewidth,height=0.098\linewidth]{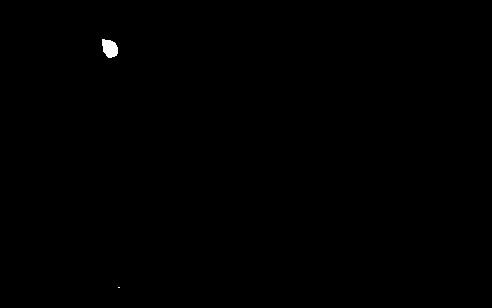} & \includegraphics[width=0.157\linewidth,height=0.098\linewidth]{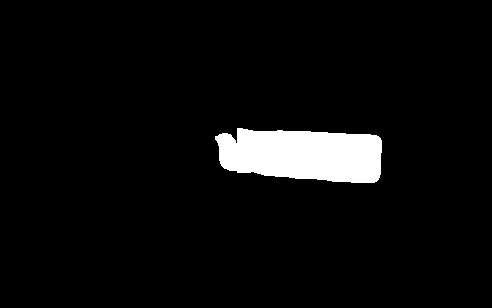} & \includegraphics[width=0.157\linewidth,height=0.098\linewidth]{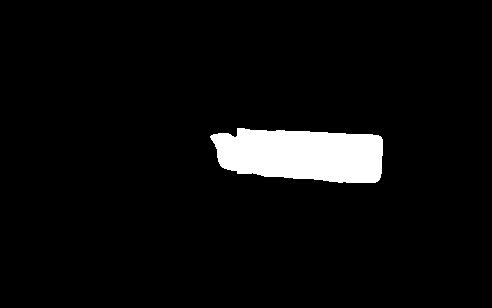} & \includegraphics[width=0.157\linewidth,height=0.098\linewidth]{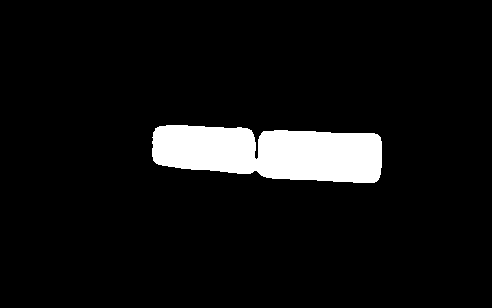}\\[1.2pt]
\qL{OSTF} & \includegraphics[width=0.157\linewidth,height=0.098\linewidth]{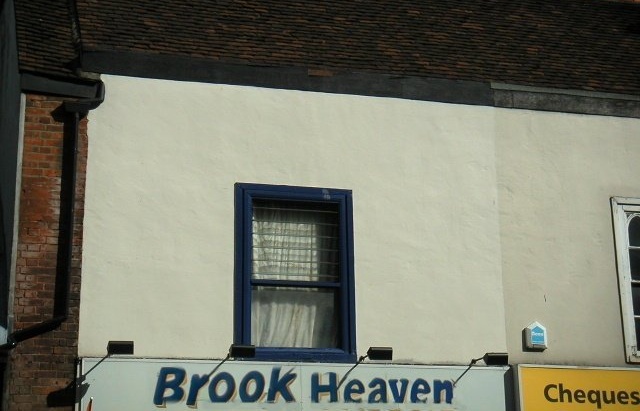} & \includegraphics[width=0.157\linewidth,height=0.098\linewidth]{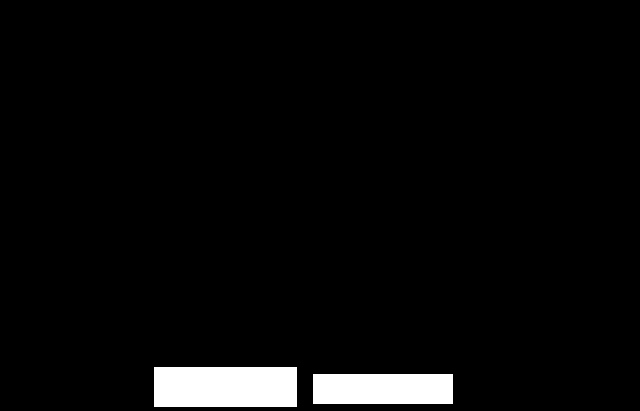} & \includegraphics[width=0.157\linewidth,height=0.098\linewidth]{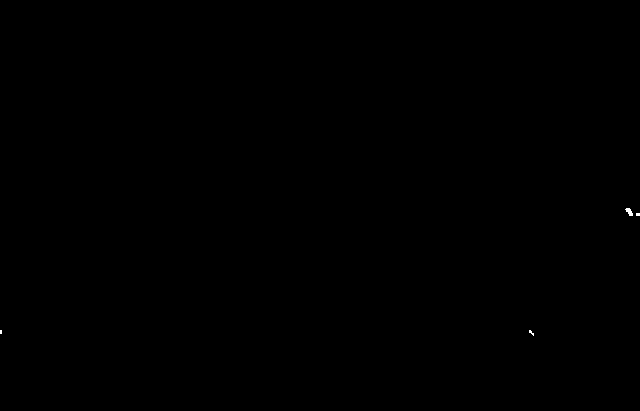} & \includegraphics[width=0.157\linewidth,height=0.098\linewidth]{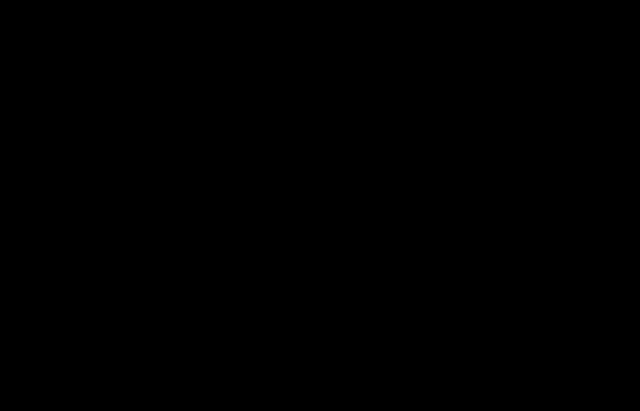} & \includegraphics[width=0.157\linewidth,height=0.098\linewidth]{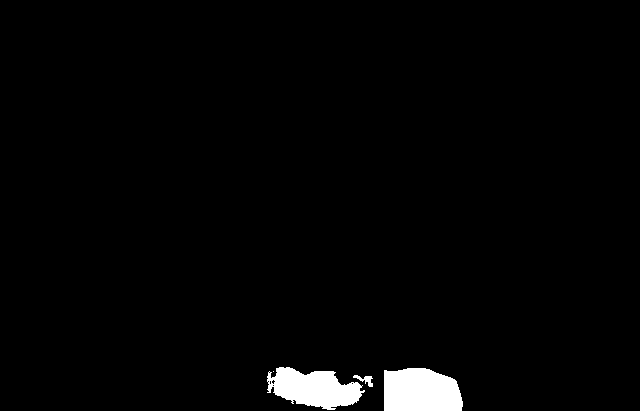} & \includegraphics[width=0.157\linewidth,height=0.098\linewidth]{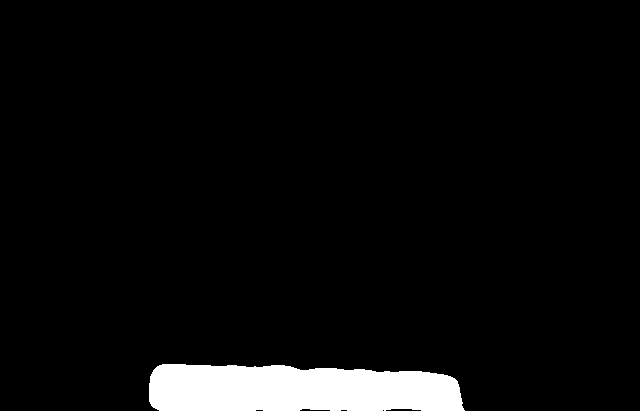}\\[1.2pt]
\qL{TFR} & \includegraphics[width=0.157\linewidth,height=0.098\linewidth]{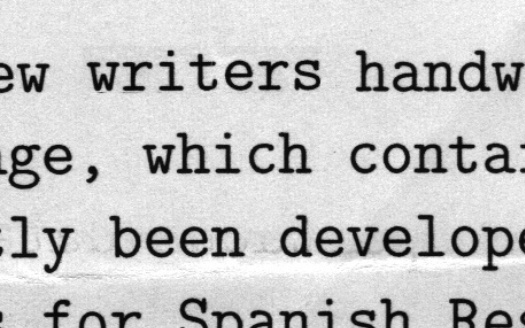} & \includegraphics[width=0.157\linewidth,height=0.098\linewidth]{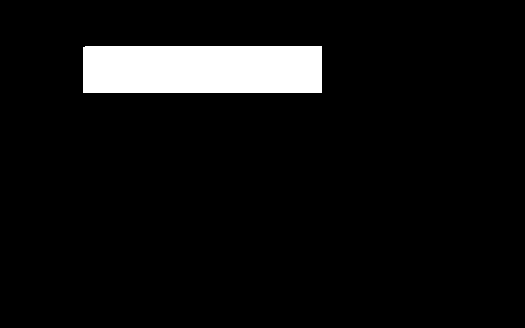} & \includegraphics[width=0.157\linewidth,height=0.098\linewidth]{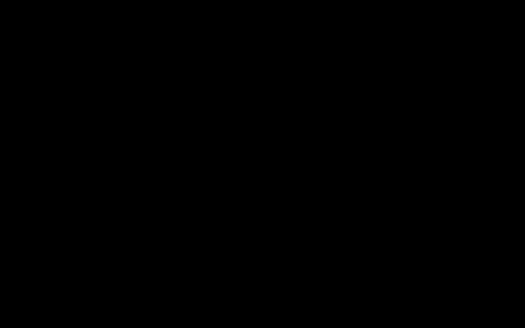} & \includegraphics[width=0.157\linewidth,height=0.098\linewidth]{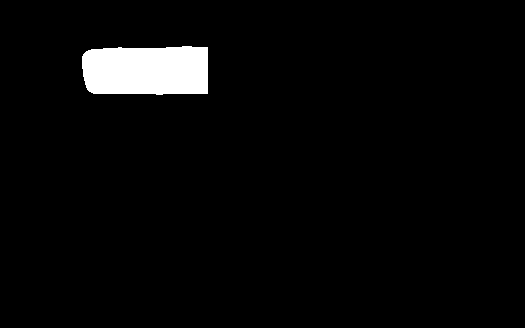} & \includegraphics[width=0.157\linewidth,height=0.098\linewidth]{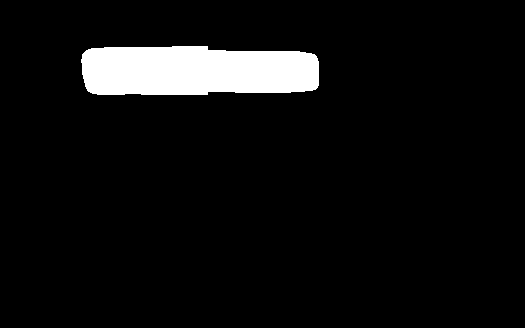} & \includegraphics[width=0.157\linewidth,height=0.098\linewidth]{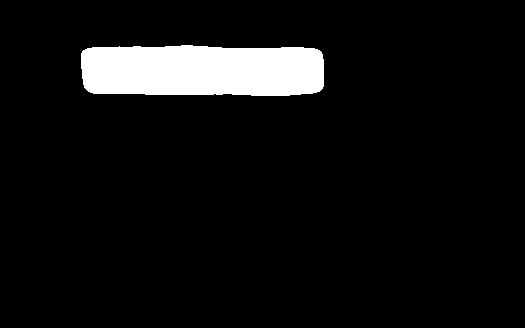}\\[1.2pt]
\qL{DocTamper} & \includegraphics[width=0.157\linewidth,height=0.098\linewidth]{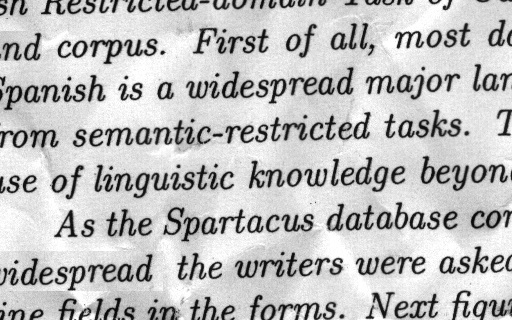} & \includegraphics[width=0.157\linewidth,height=0.098\linewidth]{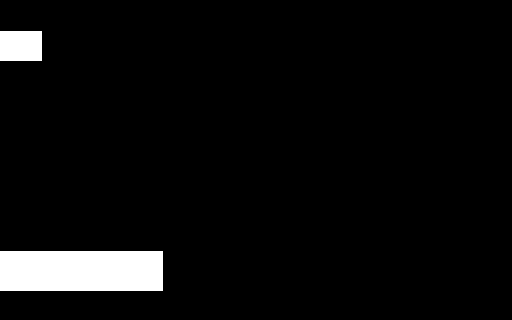} & \includegraphics[width=0.157\linewidth,height=0.098\linewidth]{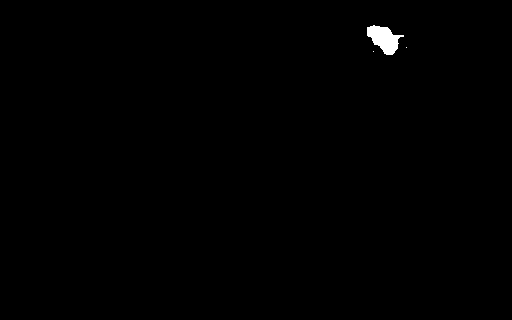} & \includegraphics[width=0.157\linewidth,height=0.098\linewidth]{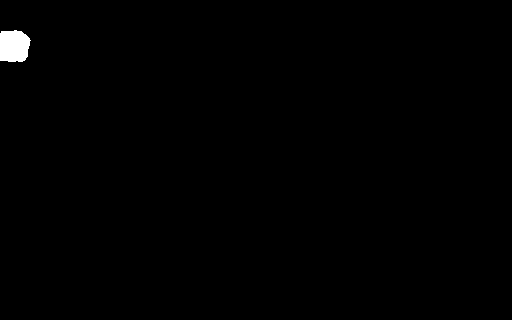} & \includegraphics[width=0.157\linewidth,height=0.098\linewidth]{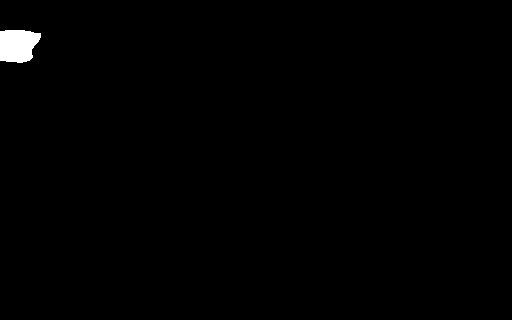} & \includegraphics[width=0.157\linewidth,height=0.098\linewidth]{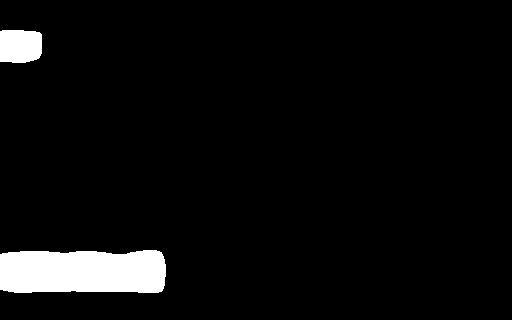}\\[1.2pt]
\end{tabular}
\caption{Tampered text, cropped around the edited words; masks at 0.5. Pixel $F_1$ of TruFor / DL-g / DL-g + RWM / DL-g$^{+}$, by row: 0.00 / 0.77 / 0.77 / 0.94; 0.00 / 0.00 / 0.52 / 0.86; 0.00 / 0.66 / 0.94 / 0.95; 0.00 / 0.19 / 0.24 / 0.97 (DocTamper is unseen by every model). Selected best cases (largest margin of our models over TruFor); averages in Tab.~\ref{tab:text}.}
\label{fig:qualtext}
\end{figure}

Tampered text is a growing threat that general localizers handle poorly (Tab.~\ref{tab:text}): the best baseline reaches only {43.7}, {21.2}{} and {21.9}\% $F_1$ on OSTF~\cite{qu2025ostf}, TFR and DocTamper. With the text-heatmap stream and the OSTF/TFR training splits, DL-g reaches {83.7}, {49.6}{} and {39.3}\%. DocTamper, on which no model trains, isolates generalization: DL-g$^{+}$ reaches {44.9}\%, more than twice the {21.9}\% of the best baseline. Figure~\ref{fig:qualtext} shows our models delineating individual edited words that TruFor misses, and the residual world model recovering an edit its frozen base misses (second row).

\section{Discussion and Limitations}
\label{sec:discussion}\label{sec:limits}

\smallskip
\noindent
{\bf What the world model adds.} Its evidence matters most where a direct localizer's learned edit statistics stop applying: on unseen corpora, where its gain on DL-g is twice that on test-standard as a whole ({+1.4}{} vs.\ {+0.7}), and on authentic images, where RWM$_{\rm FA}$ lowers false alarms at a smaller cost in test-robust and external $F_1$ than fine-tuning the localizer (one seed). The direct localizer remains the main source of accuracy; the world model is a complementary verifier built from a blind-spot context test ($d_A$, through the support logit) and the distance of each cell's traces from a learned authentic prior ($d_N$). This matters in deployments where most inspected images are authentic: at threshold 0.5, RWM$_{\rm FA}$ flags pixels in {32.4}\% of authentic images, against {48.7}\% for Mesorch and {98.2}\% for TruFor (Tab.~\ref{tab:thrfree}). In principle it can be attached, without retraining, to other localizers that expose local trace features and a decoder input; we have not tested this.

\smallskip
\noindent
{\bf Why the residual works.} A world-model objective trained into the localizer competes with localization for the shared trunk: joint training substitutes world-model evidence for features the trunk would otherwise learn, and learned gates shrink towards zero (Sec.~\ref{sec:integration}). Freezing the trunk removes the competition, and zero-initialized paths make every change attributable to the world-model branch (Prop.~\ref{prop:exact}). The authentic-image objective follows the same pattern: as a residual it lowers false alarms at a moderate $F_1$ cost; trained into the localizer (one seed) it removes fewer and costs more test-robust and external $F_1$ (Sec.~\ref{sec:rwm}).

\smallskip
\noindent
{\bf Failure modes.} The lowest scores are on real text manipulations (RTM, {13.7}\%) and classic copy-move (CoMoFoD, {31.1}\%), followed by DocTamper ({44.9}\%) and small edits in high-resolution camera images (Korus, {45.6}\%; examples in \supp). A copied region carries the traces of the same camera pipeline as the rest of the image, so little trace-consistency signal is expected; $d_A$ nevertheless separates copied cells (AUROC 0.75, App.~\ref{app:results}), so the bottleneck is turning this cell-level evidence into accurate masks. An edit spanning a few $8{\times}8$ cells of a large image leaves little context-violating evidence.

\smallskip
\noindent
{\bf Limitations.} The localization gains are established on DL-g and the false-alarm reduction on DL-g$^{+}$, each across three seeds; the fine-tuned-localizer controls use one seed. RWM$_{\rm FA}$ lowers the scores of weak positive regions, so at threshold 0.5 it also loses true positives ({\mbox{-5.9}}{} $F_1$ points on average over the twelve corpora of Tab.~\ref{tab:sota}, most on Korus, NIST16, CocoGlide and COVERAGE); less than half of this is calibration ({\mbox{-3.3}}{} at the per-corpus best threshold, see \supp). The plain residual adds no localization gain on DL-g$^{+}$. Composites without a dominant source pipeline violate (A3), and there the world model's evidence is uninformative. The Nikon images of Korus are crops of RAISE photographs, which appear in our training data as authentic images. MIML, DIS100K and DocTamper contribute held-out images to checkpoint selection, so for them ``unseen'' means unseen in training. Finally, $\hat t_0$ is a trace state, not an image.
\section{Conclusion}
\label{sec:conclusion}
\method{} recasts manipulation localization as a question about authentic imaging: which regions are explained by the rest of the image, and what they should look like if they are not. A masked-state predictor that regresses only authentic targets answers both in training and analysis. As a residual on a frozen localizer it improves the localization of DL-g on every seed and, with an authentic-image objective, verifies the detections of DL-g$^{+}$, lowering its false-alarm rate from {62.0}\% to {38.4}\% on average at a modest $F_1$ cost, more than fine-tuning the localizer itself in a matched single-seed control; the localizer surpasses TruFor, Mesorch and IML-ViT by {+13.9}{} and {+19.5}{} $F_1$ points on corpora that none of them was trained on. Our results suggest that structured models be compared with capacity- and data-matched direct controls, and that residual integration on a frozen trunk is worth testing beyond forensics. Next steps are rendering $\hat t_0$ as pixels to make the counterfactual inspectable, attaching the residual to other localizers, and extending the spatial world model to video.

\clearpage
\appendix
\section{Implementation Details}
\label{app:impl}

\subsection{Forensic localizer}

\smallskip
\noindent
{\bf Streams.} Table~\ref{tab:streams} lists the inputs of the encoder $E_\theta$. Each forensic residual passes through a stream block: $3\times3$ convolution ($C\to32$), GroupNorm, GELU; dilated $3\times3$ convolution ($32\to32$), GroupNorm, GELU; concatenation with its local mean and standard deviation over a $15\times15$ window; $1\times1$ convolution to 64 channels and GroupNorm. The window statistics give every stream an explicit local noise level. Frozen networks (Noiseprint++, DBNet) are loaded from disk and never written to checkpoints.

\begin{table}[t]\centering\small
\caption{Inputs of the forensic localizer. ``WM'': part of the world model's trace state $s$ (local receptive field only).}
\label{tab:streams}
\setlength{\tabcolsep}{3pt}
\begin{adjustbox}{max width=\linewidth}
\begin{tabular}{@{}lp{.62\linewidth}c@{}}\toprule
Stream & Raw input and encoder & WM\\\midrule
Semantic & DINOv2 ViT-B/14 or ViT-g/14~\cite{oquab2024dinov2}, LoRA $r{=}16$, $\alpha{=}32$ on the qkv, projection and MLP layers of every block~\cite{hu2022lora}, $1\times1$ convolution to 128 channels, bilinear upsampling & \\
SRM & 9 fixed rich-model residuals~\cite{fridrich2012richmodels} & \checkmark\\
Bayar & 8 constrained convolutions~\cite{bayar2018constrained} & \checkmark\\
Noiseprint++ & frozen 17-layer DnCNN of TruFor~\cite{guillaro2023trufor} & \checkmark\\
JPEG-DCT & $8\times8$ luma DCT on the file's grid divided by its quantization table: rounded level, distance to the integer lattice, $\log q$; absent when the table is unknown & \checkmark\\
Self-correlation & top-3 cosine similarities of each DINOv2 token to tokens more than one cell away & \\
Scene text & frozen DBNet~\cite{liao2020dbnet} text probability & \\
Trace maps & recompression error at qualities 50--95 and on the $(4,4)$-shifted grid, coefficient-lattice periodicity (steps 2--12), boundary blockiness, resampling (Kirchner p-map spectral peaks), median-filter residual, grey-world / grey-edge chromaticity; each made image-relative (median / MAD) & \\
Noise level & Immerkaer estimate at 16 and 32\,px and per channel, image-relative & \\\bottomrule
\end{tabular}\end{adjustbox}
\end{table}

\smallskip
\noindent
{\bf Fusion and decoder.} Streams are resized to the input grid and concatenated; a $1\times1$ convolution maps them to 256 channels, a learned \emph{absent} vector is added for every stream missing for a sample (no JPEG table, dropped or ablated), and GroupNorm gives $z$. Modality dropout marks the semantic stream absent with probability 0.3 and every other stream with 0.1. Two transformer layers over $z$ at $1/16$ resolution (zero-initialized residual) precede a U-Net decoder (widths 128, 256, 512) that outputs mask and image logits. A global head on per-channel means and standard deviations of $z$ and of the forensic state outputs the full-synthesis logit and six generator-family logits.

\subsection{World model}

\smallskip
\noindent
{\bf Trace state and targets.} $z_w\in\R^{64\times H\times W}$ is a $1\times1$ projection (with GroupNorm) of the four streams marked in Tab.~\ref{tab:streams}, at the resolution $H\times W$ of the input crop or tile, so the state grid has $h{=}H/8$, $w{=}W/8$ cells of $8\times8$ pixels. The state is $s=\mathrm{AvgPool}_8(z_w)/c$ with $c=\mathrm{sg}\,\mathrm{rms}(\mathrm{AvgPool}_8(z_w))$, the RMS of the pooled state of each sample, without gradient (Sec.~\mref{sec:wm}{3.3} abbreviates this as $\mathrm{rms}(z_w)$). The EMA encoder has decay 0.999; the targets $t$ and $t_0$ are pooled identically and divided by the same $c$, so that predictions and targets share units. The discrepancies $d_\pi$ of Sec.~\mref{sec:wm}{3.3} compare each prediction with the online state $s$, the quantity observed at test time; $d_\pi$ averages over the 64 channels, and Fig.~\mref{fig:pipeline}{1} omits this constant factor.

\smallskip
\noindent
{\bf Context predictor.} Keys: $\mathrm{Linear}(64\to192)$ of every visible token plus a fixed 2-D sine--cosine position embedding, a residual per-token MLP and four learned register keys that carry no image content. Queries: a learned NULL vector plus the position embedding. Four cross-attention blocks (6 heads, pre-LayerNorm, MLP ratio 4) update only the queries. In the passes without a blind spot (B and N), visible keys additionally exchange information through self-attention, which is safe because a hidden token is never a key; in pass A the keys do not interact. Blind radius $r{=}3$ cells (Chebyshev). A unit test perturbs one cell and checks that neither its own prediction nor those of its blind-spot neighbours change.

\smallskip
\noindent
{\bf What the passes estimate.} Because Eq.~(\mref{eq:predloss}{5}) is a squared error, each pass is trained towards the conditional mean of its target given what it sees. Pass A estimates the trace state of a cell from the context outside its blind spot. Pass B estimates the mean pre-edit state of the hidden support $S$ given the rest of the image, so $\hat t_0$ is an estimate of the pre-edit traces, not a reconstruction of the removed content. Pass N sees only the cell position and the four content-free registers, so its output does not depend on the image: $\hat s_N(u)$ is the learned mean authentic trace state at position $u$, and $d_N(u)$ is the squared deviation of the observed state from it. This is the precise sense of ``camera prior'' in Sec.~\mref{sec:wm}{3.3}. For fully generated images its role is indirect: pooled $d_N$ statistics reach the global head that makes the full-synthesis decision through the gate $\gamma_g$ (Sec.~\mref{sec:residual}{3.4}).

\smallskip
\noindent
{\bf Support at inference.} The support head is supervised on its logit after the full-synthesis term $\gamma_S\,\ell_{\rm full}$ is added ($\gamma_S\approx0.46$; this term lets a fully generated image propose the whole frame), whereas $S_{\rm wm}$ thresholds the logit before that term. Because $\ell_{\rm full}$ is strongly negative on images that are not fully generated, the raw logit is positive on (almost) every cell, and $S_{\rm wm}$, and with it the union $S_{\rm wm}\cup S_{\rm base}$ of RWM$_{\rm FA}$, covers (almost) the whole crop at inference ($\gamma_S=0.45$--$0.49$ across runs). Pass B then sees no visible cell and coincides with pass N ($d_B=d_N$, with equal hidden states). We checked this on the 88 crops of Fig.~\ref{fig:evidence} and its candidate pool for all nine residual runs (three seeds each of RWM on DL-g, RWM on DL-g$^{+}$ and RWM$_{\rm FA}$ on DL-g$^{+}$): $S$ covers at least 99.9\% of the crop in 790 of the 792 cases, and exactly the whole crop for every seed of RWM$_{\rm FA}$; the exceptions are two crops of one seed of RWM on DL-g$^{+}$, one of which keeps 22\% of the crop visible. Region-specific regeneration is therefore active in training, where 75\% of edited samples use the true mask or a random blob as $S$, and in the pre-edit analysis of Sec.~\ref{app:results}, which uses the true support; at inference the evidence that reaches the localizer is $d_A$, the support logit after the full-synthesis term (which is region specific, Fig.~\ref{fig:evidence}), the camera-prior discrepancy $d_N$ and the hidden states of passes A and N. All reported numbers are measured with this inference path.

\smallskip
\noindent
{\bf Support head and evidence network.} The support head is a $3\times3$ convolution ($65\to64$), GroupNorm, GELU, a dilated $3\times3$ convolution and a $1\times1$ convolution to one logit, on $[s;\log(1{+}d_A)]$. The evidence network reads the four maps of Sec.~\mref{sec:residual}{3.4} and the predictor's hidden states of passes A and B projected to 32 channels each (68 channels), and applies a $3\times3$ convolution to 96 channels, a dilated $3\times3$ convolution, and a $3\times3$ convolution to the 64-channel $\phi$, each with GroupNorm and GELU. During training, the support of pass B is the true mask (probability 0.5), the support head's proposal (0.25) or a random blob (0.25) for edited samples, a blob or the proposal for authentic samples, and the whole frame for fully generated samples; RWM$_{\rm FA}$ unites each of them with the frozen localizer's own mask.

\smallskip
\noindent
{\bf Localizer losses.} DL-B and DL-g: positive-weighted BCE+Dice on the mask, BCE on the image label (weight 1.0), the full-synthesis and generator-family heads (1.0, 0.1), a contrastive term on $z$ (0.1), a calibration term (0.05), the authentic-image term of Eq.~(\mref{eq:fa}{7}) (0.5), and a trace-consistency term (0.2) that asks trace-state cells outside an edit to agree with the image's own prototype and cells inside it not to:
\begin{equation}
\begin{split}
\mathcal L_{\rm tc}={}&\tfrac{1}{|U\setminus M|}\textstyle\sum_{u\notin M}\big[0.5-\cos(\bar s(u),p)\big]_+\\
&+\tfrac{1}{|M|}\textstyle\sum_{u\in M}\big[\cos(\bar s(u),p)\big]_+,
\end{split}
\end{equation}
where $\bar s$ is the localizer's trace state, $p$ the mean of its unit-normalized cells outside $M$ (renormalized), $[\cdot]_+=\max(\cdot,0)$, and the second sum runs over locally edited images only; fully generated images, which have no camera pipeline, are skipped. The fine-tuning runs (four more epochs, + generated pairs, DL-g$^{+}$) set the last two weights to 0. The two matched controls for RWM$_{\rm FA}$ (``ft.\ localizer'' in Tab.~\mref{tab:ladder}{3}) keep the trace-consistency weight at 0 and set the authentic-image weight to 0 or to 0.5, the weight RWM$_{\rm FA}$ uses.

\smallskip
\noindent
{\bf World-model losses.} $\mathcal L_A,\mathcal L_B,\mathcal L_N$ of Eq.~(\mref{eq:predloss}{5}) with weights 1, 1 and 0.5; the soft hinge $\mathcal L_{\rm h}=\operatorname{softplus}\big(1-(\overline{\log d_A}_{\rm in}-\overline{\log d_A}_{\rm out})\big)$ on locally edited samples with weight 0.1, where $\overline{\log d_A}_{\rm in}$ and $\overline{\log d_A}_{\rm out}$ are the means of $\log d_A$ over the cells inside and outside $M$ of the same image, so the hinge asks edits to be at least one log unit (a factor $e$) less predictable than the authentic rest; positive-weighted BCE of the support logit against the pooled mask ($\mathcal L_{\rm sup}$) with weight 0.5; the auxiliary mask head with weight 0.5; the false-alarm loss of Eq.~(\mref{eq:fa}{7}) with weight 0.5 for RWM$_{\rm FA}$.

\subsection{Training}
\begin{table}[t]
\centering\small
\setlength{\tabcolsep}{4pt}
\caption{Training data (rows). Online synthetic pairs are generated from authentic rows during training; DL-g$^{+}$ adds 55,974 generated pairs and 2,382 IMD2020 rows.}
\label{tab:data}
\begin{tabular}{lrrr}\toprule
Corpus & edited & authentic & fully gen.\\\midrule
tampCOCO & 415{,}819 & 67{,}152 & 0 \\
DEFACTO & 93{,}452 & 24{,}809 & 0 \\
DIS25K & 15{,}639 & 501 & 0 \\
CASIA v2 & 4{,}003 & 6{,}734 & 0 \\
Fantastic Reality & 2{,}083 & 14{,}660 & 0 \\
RAISE & 0 & 19{,}627 & 0 \\
Diffusion inpainting (ours) & 35{,}996 & 0 & 0 \\
So-Fake-Set & 100{,}701 & 56{,}258 & 102{,}910 \\
OSTF (train, $\times4$) & 3{,}880 & 4{,}492 & 0 \\
TFR non-doc.\ (train, $\times4$) & 33{,}952 & 33{,}472 & 0 \\
\midrule
Total (1{,}036{,}140 rows) & 705{,}525 & 227{,}705 & 102{,}910 \\%
\bottomrule
\end{tabular}
\end{table}
\begin{table}[t]\centering\small
\caption{Training configurations. All runs use AdamW (weight decay 0.01), cosine decay, gradient clipping at 1.0, bf16 autocast and a global batch of 64 images (8 per GPU on eight H100, 16 per GPU on four B200).}
\label{tab:hparams}
\setlength{\tabcolsep}{3pt}
\begin{adjustbox}{max width=\linewidth}
\begin{tabular}{@{}lp{.7\linewidth}@{}}\toprule
DL-B, DL-g & 20 epochs $\times$ 200{,}000 random samples, lr $10^{\mbox{-4}}$, 500 warm-up steps; checkpoint selected among every second epoch from the fifth and the last\\
DL-g$^{+}$ & from DL-g: 4 epochs $\times$ 200{,}000, lr $3\cdot10^{\mbox{-5}}$, 200 warm-up steps; generated pairs and IMD2020 rows drawn for 25\% of each epoch, so every new row is seen by the second epoch\\
RWM, RWM$_{\rm FA}$ & frozen localizer in evaluation mode; 6 epochs $\times$ 200{,}000, lr $10^{\mbox{-4}}$, 300 warm-up steps; checkpoint selected among all epochs\\
ft.\ localizer & matched controls for RWM$_{\rm FA}$: from DL-g$^{+}$ (seed 0), 6 epochs $\times$ 200{,}000 on the data and sampling of DL-g$^{+}$, lr $3\cdot10^{\mbox{-5}}$, 200 warm-up steps; whole localizer trained; checkpoint selected among all epochs\\
Crops & $384\times384$ at native resolution (long side capped at 1280), mask-centred with probability 0.5, snapped to the file's JPEG grid\\
Augmentation & horizontal flip 0.5; rescale 0.25 (factor 0.5--1); brightness/contrast $\pm0.1$; JPEG 0.5 (quality 40--98); post-processing of the edited image only with probability 0.3 (re-JPEG, resize, blur, noise, gamma)\\
Online pairs & authentic image $\to$ exact pair with probability 0.5: copy-move .25, splice .25, blur .1, colour .1, fill .15, text .15\\
Format balance & per class (authentic, local, fully generated), JPEG probability of non-JPEG files chosen so that P(JPEG) and P(quantization table known) are equal\\\bottomrule
\end{tabular}\end{adjustbox}
\end{table}
Table~\ref{tab:data} lists the training rows per corpus and Tab.~\ref{tab:hparams} the schedules. The 55,974 generated pairs of DL-g$^{+}$ are SD-1.5 (about 40k) and SDXL (about 16k) inpaintings whose originals are authentic training images from the domains with few or no recovered pairs (So-Fake-Set real, TFR, OSTF, RAISE, and Fantastic Reality and CASIA v2, whose recovered pairs number only 2,083 and 4,003), with text prompts for the text domains. IMD2020 contributes its 2,009 manual edits with masks, of which 908 have a same-size original used as $I^-$, and 373 originals as authentic images.

\subsection{Inference, selection and evaluation}

\smallskip
\noindent
{\bf Inference.} The whole image (long side $\le1280$) is padded to the $8\times8$ JPEG grid and tiled with $384^2$ windows at stride 256; each tile carries its image's quantization table. Mask logits are averaged over overlapping tiles; the image score is the maximum of the image head over tiles, and the full-synthesis score the mean of its probability.

\smallskip
\noindent
{\bf Test splits.} Test-standard (186,010 images) holds the test portions of 13 corpora: CASIA v1, CASIA v2, DEFACTO, DIS25K, DIS100K, DocTamper, Fantastic Reality, MIML, OSTF, SD-inpaint, tampCOCO, the in-distribution subsets of TFR, and 2,451 authentic RAISE images that enter only false-alarm measures. Table~\ref{tab:sota_full} lists eleven of them: RAISE has no edits, and its TFR row is the test-OOD subset defined next. Test-OOD holds CocoGlide, RTM, So-Fake-OOD and the cross-domain and cross-lingual subsets of TFR; ``TFR'' in Tabs.~\mref{tab:text}{6} and~\ref{tab:sota_full} denotes these test-OOD subsets.

\smallskip
\noindent
{\bf Selection and thresholds.} Checkpoints are selected by the mean corpus-macro $F_1$ at 0.5 of the validation and shifted-validation splits; the threshold on the grid $0.05,\dots,0.95$ that maximizes local-edit $F_1$ on validation is fixed for all test splits. No test label is used.

\smallskip
\noindent
{\bf Metrics.} Per-image pixel $F_1$ over locally edited images (mask $<99\%$), per corpus and corpus-macro; macro over corpora absent from training; $F_1$ on fully generated images; mean per-image pixel AUC; image AUROC; AUROC of fully generated vs.\ real overall and within one file format; and FA, the share of authentic images with any positive pixel.

\smallskip
\noindent
{\bf Baselines.} TruFor, Mesorch and IML-ViT run with their released weights (IML-ViT: the CAT-Net-protocol checkpoint) on the same records, image size cap and metrics; maps are thresholded at 0.5. Their training corpora count as seen; according to their published training protocols, none of the twelve comparison corpora of Tab.~\mref{tab:sota}{1} is in their training sets.

\smallskip
\noindent
{\bf Compute.} Training ran on nodes with eight H100 (80\,GB) or four B200 GPUs. On one 8$\times$H100 node, DL-g trains at 0.93\,s per step (about 16\,h for 20 epochs), RWM at 0.67\,s per step (about 3.5\,h for 6 epochs, the frozen trunk running without gradients); the full evaluation of one checkpoint takes about 4.5\,h.
\section{Additional Results}
\label{app:results}

\begin{table*}[t]\centering\small
\caption{Tab.~\mref{tab:ladder}{3} with standard deviations over seeds (corpus-macro $F_1$ in \% at the validation threshold; FA in \%), and seed 0 of DL-g$^{+}$, the starting point of the two fine-tuned-localizer controls. FA of the three DL-g$^{+}$ seeds: 66.3, 56.7 and 63.1\%. Gains quoted in the text are means of per-seed differences and can differ by 0.1 from differences of the rounded means shown here.}
\label{tab:ladder_std}
\begin{adjustbox}{max width=\textwidth}
\begin{tabular}{lcccccccc}\toprule
Model & $n$ & Std & Unseen & OOD & Gen. & Robust & Ext. & FA$\downarrow$\\\midrule
DL-B & 3 & 64.7\,$\pm$\,0.5 & 53.0\,$\pm$\,0.7 & 27.1\,$\pm$\,0.1 & 72.3\,$\pm$\,1.8 & 8.3\,$\pm$\,2.0 & 54.7\,$\pm$\,0.4 & 55.9\,$\pm$\,5.9 \\
DL-g & 3 & 73.0\,$\pm$\,0.3 & 62.7\,$\pm$\,0.5 & 35.0\,$\pm$\,1.2 & 78.5\,$\pm$\,4.4 & 18.3\,$\pm$\,0.7 & 66.7\,$\pm$\,0.1 & 48.3\,$\pm$\,3.0 \\
\quad + RWM & 3 & 73.7\,$\pm$\,0.6 & 64.1\,$\pm$\,0.6 & 35.5\,$\pm$\,1.0 & 79.6\,$\pm$\,4.2 & 20.0\,$\pm$\,0.3 & 68.2\,$\pm$\,0.3 & 55.2\,$\pm$\,5.0 \\
\midrule
DL-g, 4 more epochs & 1 & 75.1 & 65.9 & 38.1 & 82.2 & 22.9 & 69.3 & 60.0 \\
\quad + generated pairs & 1 & 75.0 & 66.8 & 37.0 & 78.7 & 21.8 & 68.5 & 68.3 \\
\quad + real edits (DL-g$^{+}$) & 3 & 78.6\,$\pm$\,0.4 & 74.0\,$\pm$\,0.3 & 37.2\,$\pm$\,1.7 & 73.2\,$\pm$\,7.0 & 25.8\,$\pm$\,1.6 & 74.6\,$\pm$\,1.3 & 62.0\,$\pm$\,4.9 \\
\quad\quad + RWM & 3 & 78.6\,$\pm$\,0.4 & 74.1\,$\pm$\,0.1 & 37.3\,$\pm$\,1.9 & 75.1\,$\pm$\,7.8 & 26.3\,$\pm$\,1.0 & 75.0\,$\pm$\,1.0 & 68.5\,$\pm$\,7.3 \\
\quad\quad + RWM$_{\rm FA}$ & 3 & 77.0\,$\pm$\,0.6 & 71.5\,$\pm$\,1.1 & 36.7\,$\pm$\,3.1 & 77.9\,$\pm$\,7.9 & 23.3\,$\pm$\,1.5 & 73.7\,$\pm$\,2.1 & 38.4\,$\pm$\,10.5 \\
\quad\quad DL-g$^{+}$, seed 0 (base of the two rows below) & 1 & 78.2 & 73.9 & 38.9 & 79.5 & 24.6 & 75.7 & 66.3 \\
\quad\quad ft.\ localizer & 1 & 78.7 & 74.5 & 38.0 & 76.3 & 23.0 & 73.5 & 70.7 \\
\quad\quad ft.\ localizer, $\mathcal L_{\rm FA}$ & 1 & 76.9 & 72.0 & 37.1 & 76.5 & 17.1 & 69.5 & 53.6 \\%
\bottomrule
\end{tabular}\end{adjustbox}
\end{table*}

\begin{table*}[t]\centering\small
\caption{Pixel $F_1$ (\%) at threshold 0.5 on every test corpus, grouped by training exposure. ``Trained on by ours only'' includes SD-inpaint and So-Fake-OOD, whose generator families we train on, and the held-out test splits of OSTF and TFR. All rows of our models are means over three seeds; the authentic-only RAISE subset of test-standard enters only false-alarm measures. Bold: best per row. $^\dagger$Released weights, our records.}
\label{tab:sota_full}
\setlength{\tabcolsep}{4pt}
\begin{adjustbox}{max width=\textwidth}
\begin{tabular}{l*{9}{c}}\toprule
Corpus & TruFor$^\dagger$ & Mesorch$^\dagger$ & IML-ViT$^\dagger$ & DL-B & DL-g & DL-g + RWM & DL-g$^{+}$ & DL-g$^{+}$ + RWM & DL-g$^{+}$ + RWM$_{\rm FA}$ \\
\multicolumn{10}{l}{\emph{Unseen by all methods}}\\
CASIA v1 & 69.1 & 84.0 & 81.1 & 78.9 & 88.2 & 88.4 & \textbf{90.7} & 90.6 & 88.8 \\
CocoGlide & 35.8 & 45.5 & 31.6 & 47.7 & 66.0 & 66.9 & \textbf{76.9} & 75.5 & 67.8 \\
DocTamper & 21.9 & 10.7 & 16.4 & 36.4 & 39.3 & 41.1 & \textbf{44.9} & 44.7 & 39.4 \\
DIS100K & 62.9 & 75.7 & 75.6 & 58.3 & 66.3 & 68.8 & \textbf{81.2} & 81.0 & 78.2 \\
RTM & 7.1 & 1.6 & 5.3 & 5.9 & 8.9 & 9.8 & \textbf{13.7} & \textbf{13.7} & 10.5 \\
CoMoFoD & 23.2 & 25.8 & \textbf{33.9} & 8.0 & 20.3 & 22.6 & 31.1 & 30.9 & 23.6 \\
Korus & 30.5 & 18.4 & 31.4 & 13.8 & 22.6 & 27.1 & \textbf{45.6} & 44.7 & 30.3 \\
MIML & 69.1 & 66.6 & 72.5 & 44.3 & 45.9 & 49.2 & 75.1 & \textbf{75.3} & 72.7 \\
\emph{mean} & 40.0 & 41.0 & 43.5 & 36.6 & 44.7 & 46.7 & \textbf{57.4} & 57.1 & 51.4 \\\midrule
\multicolumn{10}{l}{\emph{External benchmarks}}\\
COVERAGE & 54.8 & 62.0 & 68.0 & 39.1 & 65.6 & 68.8 & \textbf{80.3} & 79.4 & 72.3 \\
Columbia & 79.5 & 88.1 & \textbf{94.2} & 87.4 & 86.6 & 87.2 & 89.4 & 89.4 & 89.2 \\
NIST16 & 39.8 & 39.6 & 48.9 & 23.4 & 38.2 & 43.0 & \textbf{59.2} & 58.6 & 48.6 \\
AutoSplice & 30.2 & 23.5 & 23.9 & 68.7 & 78.5 & 78.9 & \textbf{83.8} & 83.7 & 80.1 \\
\emph{mean} & 51.1 & 53.3 & 58.7 & 54.7 & 67.2 & 69.4 & \textbf{78.2} & 77.8 & 72.6 \\\midrule
\multicolumn{10}{l}{\emph{Trained on by ours only}}\\
DEFACTO & 58.0 & 29.5 & 26.8 & 79.8 & 84.2 & 84.3 & \textbf{85.1} & 84.9 & 83.9 \\
DIS25K & 73.6 & 82.1 & 82.4 & 90.6 & 94.9 & \textbf{95.0} & 94.8 & 94.8 & 94.7 \\
SD-inpaint & 19.2 & 11.0 & 13.6 & 47.1 & 76.1 & 77.7 & \textbf{82.3} & 81.8 & 75.0 \\
So-Fake-OOD & 7.3 & 3.2 & 8.6 & 11.8 & 17.0 & \textbf{18.7} & 17.1 & 17.4 & 15.8 \\
OSTF & 43.7 & 11.1 & 31.5 & 75.6 & 83.7 & 83.2 & 82.7 & 83.0 & \textbf{84.1} \\
TFR & 20.1 & 11.5 & 21.2 & 43.3 & 49.6 & 49.6 & 47.7 & 47.9 & \textbf{49.7} \\
\emph{mean} & 37.0 & 24.7 & 30.7 & 58.0 & 67.6 & 68.1 & \textbf{68.3} & \textbf{68.3} & 67.2 \\\midrule
\multicolumn{10}{l}{\emph{Trained on by all methods}}\\
CASIA v2 & 74.7 & \textbf{78.5} & 75.4 & 50.8 & 66.3 & 67.5 & 72.1 & 71.8 & 68.1 \\
Fantastic Reality & 82.5 & 87.1 & 70.1 & 84.1 & 91.4 & 91.6 & 90.2 & 90.5 & \textbf{92.2} \\
tampCOCO & 85.6 & 86.7 & 89.8 & 92.0 & \textbf{93.7} & 93.6 & 93.3 & 93.3 & 93.6 \\
\emph{mean} & 80.9 & 84.1 & 78.4 & 75.6 & 83.8 & 84.2 & \textbf{85.2} & \textbf{85.2} & 84.6 \\%
\bottomrule
\end{tabular}\end{adjustbox}
\end{table*}

\smallskip
\noindent
{\bf Every corpus.} Table~\ref{tab:sota_full} extends Tab.~\mref{tab:sota}{1} to all test corpora. On the three corpora that every method trains on, our models built on DL-g$^{+}$ have the best means ({84.6}--{85.2}\% against {84.1}\% for Mesorch and {80.9}\% for TruFor), while all three baselines remain ahead on CASIA v2 (the upper end of this range, reached by DL-g$^{+}$ and DL-g$^{+}$ + RWM, is the value quoted in Sec.~\mref{sec:sota}{4.2}). On the corpora that only we train on, the margins ({68.3}\% vs.\ {37.0}\% for TruFor) mostly measure training data rather than architecture, and we do not use them for the main comparison.

\begin{table}[t]\centering\small
\caption{Residual world models per seed: change against the seed's own frozen base ($F_1$ points at the validation threshold; $\Delta$FA in points, lower is better) and the resulting false-alarm rate (FA, \%).}
\label{tab:seeds}
\setlength{\tabcolsep}{3pt}
\begin{tabular}{lccccccc}\toprule
 & Std & Unseen & OOD & Robust & Ext. & $\Delta$FA & FA\\\midrule
\multicolumn{8}{l}{\emph{RWM on DL-g}}\\
\quad seed 0 & +0.4 & +0.8 & +0.3 & +1.2 & +1.4 & +0.2 & 51.9 \\
\quad seed 1 & +0.8 & +1.7 & +0.6 & +2.0 & +1.4 & +5.5 & 52.8 \\
\quad seed 2 & +0.9 & +1.8 & +0.8 & +1.7 & +1.7 & +14.9 & 60.9 \\
\midrule
\multicolumn{8}{l}{\emph{RWM on DL-g$^{+}$}}\\
\quad seed 0 & \mbox{-0.1} & +0.1 & +0.2 & +0.7 & +0.4 & +10.3 & 76.6 \\
\quad seed 1 & +0.1 & +0.5 & +0.3 & +1.2 & +0.9 & +9.6 & 66.3 \\
\quad seed 2 & \mbox{-0.1} & \mbox{-0.2} & \mbox{-0.1} & \mbox{-0.3} & \mbox{-0.1} & \mbox{-0.6} & 62.5 \\
\midrule
\multicolumn{8}{l}{\emph{RWM$_{\rm FA}$ on DL-g$^{+}$}}\\
\quad seed 0 & \mbox{-1.0} & \mbox{-1.9} & +0.3 & \mbox{-1.4} & \mbox{-0.1} & \mbox{-19.4} & 46.9 \\
\quad seed 1 & \mbox{-1.0} & \mbox{-1.5} & +0.6 & \mbox{-0.2} & +0.8 & \mbox{-15.1} & 41.6 \\
\quad seed 2 & \mbox{-2.8} & \mbox{-4.1} & \mbox{-2.3} & \mbox{-5.8} & \mbox{-3.5} & \mbox{-36.5} & 26.6 \\%
\bottomrule
\end{tabular}
\end{table}

\begin{table*}[t]\centering\small
\caption{Reliance of RWM (on DL-g) on its evidence: change in corpus-macro $F_1$ when a world-model input is zeroed at inference, mean over three seeds (in parentheses: seeds with a drop). Zeroing acts on the evidence network's input only: the support $S$ and pass B are still computed from the unzeroed $d_A$, and pooled $d_A$, $d_N$ still reach the global head. Splits: in-distribution validation, shifted validation, and stratified test-OOD and test-robust subsets.}
\label{tab:rwm_abl}
\setlength{\tabcolsep}{2.5pt}
\begin{adjustbox}{max width=.8\textwidth}
\begin{tabular}{lcccc}\toprule
Zeroed input & Val. & Shifted val. & OOD & Robust\\\midrule
unperturbed $F_1$ & 88.0 & 61.1 & 35.4 & 20.1 \\\midrule
all world-model maps & -0.4\,(3/3) & -2.1\,(3/3) & -1.1\,(3/3) & -2.8\,(3/3) \\
pass-B discrepancy $d_B$ and hidden states ($\approx$ pass N at inference) & -0.4\,(2/3) & -0.6\,(2/3) & -0.9\,(2/3) & -1.6\,(2/3) \\
support logit (evidence-network input) & -0.0\,(3/3) & -0.4\,(3/3) & -0.2\,(3/3) & -0.7\,(3/3) \\
blind-spot discrepancy $d_A$ (with pass-A hidden states) & +0.1\,(0/3) & +0.6\,(0/3) & +0.7\,(0/3) & +0.5\,(0/3) \\
camera-prior discrepancy $d_N$ & -0.1\,(1/3) & +0.7\,(0/3) & +0.2\,(1/3) & +0.5\,(0/3) \\%
\bottomrule
\end{tabular}\end{adjustbox}
\end{table*}

\smallskip
\noindent
{\bf Seed consistency and reliance.} Table~\ref{tab:seeds} lists the residual models seed by seed. On DL-g, every seed improves on test-standard, unseen corpora, OOD, test-robust and the external benchmarks, while false alarms rise (by 0.2--14.9 points). On DL-g$^{+}$, the plain residual changes no column of Tab.~\ref{tab:seeds} by more than 1.2 points (it gains 1.0--2.6 points on fully generated images) and raises false alarms on two of three seeds: on a localizer this strong it adds little local-edit signal at the validation threshold. RWM$_{\rm FA}$ lowers false alarms on every seed, to {26.6}--{46.9}\% against {56.7}--{66.3}\% for the three seeds of DL-g$^{+}$. Seeds 0 and 1 cost at most 1.9 points on any column of Tab.~\ref{tab:seeds} and gain on OOD; every seed gains on fully generated images (+3.3 to +6.8 points); seed 2 removes the most false alarms (36.5 points) at the largest cost (5.8 test-robust and 3.5 external points). The objective trades false alarms against recall, and the seeds settle at different points of that trade-off. Table~\ref{tab:rwm_abl} shows that RWM on DL-g relies on the world-model evidence: zeroing all world-model maps at inference costs $F_1$ on every seed and every split ($-0.4$ to $-2.8$ points), so the frozen-trunk model relies on what the world model computes. Among single inputs, the pass-B maps and hidden states have the largest effect ($-1.6$ test-robust, $-0.9$ test-OOD) and zeroing the support logit lowers $F_1$ on every seed and split (by up to 0.7 points). Zeroing $d_A$ (with the pass-A hidden states) or $d_N$ changes $F_1$ by $-0.1$ to $+0.7$ on average, with no consistent drop, and the inference path explains why (Sec.~\ref{app:impl}): $d_A$ also reaches the decoder through the support logit, which is computed from it, and at inference the $d_B$ map is a copy of $d_N$, so zeroing either one leaves the other. The evidence is therefore used jointly: removing all world-model maps, the support logit, or the pass-B maps and hidden states lowers $F_1$ on average, while no single map is indispensable. Because the pass-N hidden states do not depend on the image, part of the pass-B effect is a shift of the evidence network's input rather than removed evidence.

\begin{table}[t]\centering\small
\caption{Direct test of \ref{hyp:context}: per-image AUROC of edited vs.\ authentic $8{\times}8$ cells for the blind-spot discrepancy $d_A$, the prior distance $d_N$ and the support logit of RWM on DL-g, on one $384{\times}384$ crop centred on the edit (cells $\geq$50\% inside the mask vs.\ cells outside it; padding excluded). Means over images, then over three seeds ($\pm$ std over seeds); ``$>$0.5'': \% of images with $d_A$ AUROC above 0.5. Up to 150 locally edited images per corpus from the stratified subsets of Tab.~\ref{tab:rwm_abl} and the external benchmarks.}
\label{tab:h1}
\setlength{\tabcolsep}{3pt}
\begin{adjustbox}{max width=\linewidth}
\begin{tabular}{llccccc}\toprule
Split & Corpus & $n$ & $d_A$ & $>$0.5 & $d_N$ & support\\\midrule
test-OOD & CocoGlide & 148 & 0.72\,$\pm$\,0.00 & 91 & 0.64 & 0.86 \\
test-OOD & RTM & 100 & 0.65\,$\pm$\,0.01 & 76 & 0.64 & 0.67 \\
test-OOD & So-Fake-OOD & 59 & 0.51\,$\pm$\,0.00 & 55 & 0.51 & 0.51 \\
test-OOD & TFR & 83 & 0.81\,$\pm$\,0.00 & 92 & 0.78 & 0.86 \\
test-robust & CoMoFoD (7 versions) & 1044 & 0.75\,$\pm$\,0.01 & 89 & 0.70 & 0.77 \\
test-robust & Korus & 146 & 0.65\,$\pm$\,0.00 & 76 & 0.64 & 0.72 \\
external & AutoSplice & 150 & 0.77\,$\pm$\,0.00 & 91 & 0.73 & 0.88 \\
external & Columbia & 149 & 0.55\,$\pm$\,0.01 & 63 & 0.47 & 0.52 \\
external & COVERAGE & 94 & 0.68\,$\pm$\,0.00 & 89 & 0.61 & 0.79 \\
external & NIST16 & 140 & 0.69\,$\pm$\,0.02 & 80 & 0.72 & 0.75 \\
\midrule
\multicolumn{2}{l}{all images} & 2113 & 0.71\,$\pm$\,0.00 & 84 & 0.67 & 0.75 \\%
\bottomrule
\end{tabular}\end{adjustbox}
\end{table}

\smallskip
\noindent
{\bf Context predictability.} Table~\ref{tab:h1} tests \ref{hyp:context} directly. On every corpus except So-Fake-OOD, whose large generative edits replace the subject, the blind-spot discrepancy is larger inside edits than outside (AUROC 0.55--0.81), and it exceeds the context-free prior distance $d_N$ on every corpus except NIST16. Copy-move edits (CoMoFoD) are separated well (0.75) although the copied region comes from the same camera pipeline; resampling and boundary traces make it less predictable from distant context. The support logit, which reads $d_A$ together with the trace state, separates the cells best (0.75 overall). That zeroing $d_A$ alone does not lower $F_1$ (Tab.~\ref{tab:rwm_abl}) is therefore not evidence against \ref{hyp:context}: its information reaches the decoder through the support logit.

\smallskip
\noindent
{\bf Is the false-alarm reduction specific to the world model?} The last two rows of Tab.~\ref{tab:ladder_std} are matched controls for RWM$_{\rm FA}$. They start from seed 0 of DL-g$^{+}$, the seed of the RWM$_{\rm FA}$ run they are compared with, train for the same six epochs on the same data, and differ from RWM$_{\rm FA}$ mainly in what is trained (at the fine-tuning learning rate of Tab.~\ref{tab:hparams}): the whole localizer instead of the world model alone. Further training without the authentic-image term does not lower false alarms ({66.3}\% $\to$ {70.7}\%) and changes $F_1$ by {+0.5}{} test-standard, {\mbox{-1.6}}{} test-robust and {\mbox{-2.2}}{} external points. With the term at the weight RWM$_{\rm FA}$ uses, the localizer reaches {53.6}\% false alarms, but its test-robust, external and fully generated $F_1$ change by {\mbox{-7.4}}{}, {\mbox{-6.2}}{} and {\mbox{-3.0}}{} points against its starting point. RWM$_{\rm FA}$ on the same seed removes more false alarms (to {46.9}\%) at a much smaller cost ({\mbox{-1.4}}{} test-robust, {\mbox{-0.1}}{} external points) and gains {+4.2}{} on fully generated images. Relative to the control it is ahead or tied on every column ({+0.4}{} test-standard, {+0.0}{} unseen, {+2.2}{} OOD, {+7.2}{} fully generated, {+6.0}{} test-robust, {+6.1}{} external, {\mbox{-6.7}}{} FA). This is the pattern of the integration study (Sec.~\ref{app:integ}): an objective that reaches the trunk competes with localization, whereas the same objective attached as a residual to a frozen trunk competes far less. The two controls use one seed; across all three seeds RWM$_{\rm FA}$ changes test-robust and external $F_1$ by {\mbox{-2.5}}{} and {\mbox{-0.9}}{} points (Tab.~\ref{tab:seeds}).

\begin{table}[t]\centering\small
\caption{What the authentic-image objective costs, per corpus: DL-g$^{+}$ and the change of RWM$_{\rm FA}$ (means over three seeds) in pixel $F_1$ at threshold 0.5, $F_1$ at the per-corpus best threshold, and pixel AUC (all \%). Corpora unseen by all methods and external benchmarks.}
\label{tab:facost}
\setlength{\tabcolsep}{2.5pt}
\begin{adjustbox}{max width=\linewidth}
\begin{tabular}{lcccccc}\toprule
& \multicolumn{2}{c}{$F_1$@0.5} & \multicolumn{2}{c}{best-thr.\ $F_1$} & \multicolumn{2}{c}{pixel AUC}\\\cmidrule(lr){2-3}\cmidrule(lr){4-5}\cmidrule(lr){6-7}
Corpus & DL-g$^{+}$ & $\Delta$ & DL-g$^{+}$ & $\Delta$ & DL-g$^{+}$ & $\Delta$\\\midrule
CASIA v1 & 90.7 & \mbox{-1.9} & 90.7 & \mbox{-0.9} & 99.2 & \mbox{-0.1} \\
CocoGlide & 76.9 & \mbox{-9.1} & 79.8 & \mbox{-3.8} & 97.3 & \mbox{-0.5} \\
DocTamper & 44.9 & \mbox{-5.5} & 44.9 & \mbox{-3.5} & 92.4 & \mbox{-3.0} \\
DIS100K & 81.2 & \mbox{-3.0} & 82.8 & \mbox{-3.7} & 98.1 & \mbox{-0.9} \\
RTM & 13.7 & \mbox{-3.2} & 13.9 & \mbox{-1.5} & 70.4 & \mbox{-3.8} \\
CoMoFoD & 31.1 & \mbox{-7.5} & 37.2 & \mbox{-5.7} & 81.4 & \mbox{-1.0} \\
Korus & 45.6 & \mbox{-15.3} & 58.9 & \mbox{-10.8} & 92.9 & \mbox{-1.4} \\
MIML & 75.1 & \mbox{-2.5} & 75.6 & \mbox{-1.4} & 96.2 & \mbox{-0.4} \\
COVERAGE & 80.3 & \mbox{-8.0} & 83.3 & \mbox{-3.5} & 98.4 & \mbox{-0.2} \\
Columbia & 89.4 & \mbox{-0.2} & 90.2 & \mbox{-0.1} & 95.1 & +0.2 \\
NIST16 & 59.2 & \mbox{-10.6} & 64.0 & \mbox{-2.5} & 92.3 & \mbox{-0.7} \\
AutoSplice & 83.8 & \mbox{-3.7} & 83.8 & \mbox{-2.0} & 95.8 & +0.0 \\
\midrule
\emph{mean change} & & \mbox{-5.9} & & \mbox{-3.3} & & \mbox{-1.0} \\%
\bottomrule
\end{tabular}\end{adjustbox}
\end{table}

\smallskip
\noindent
{\bf What the authentic-image objective costs.} At the fixed threshold of 0.5, RWM$_{\rm FA}$ changes $F_1$ by {\mbox{-5.9}}{} points on average against DL-g$^{+}$ on the twelve corpora of Tab.~\mref{tab:sota}{1} (Tab.~\ref{tab:facost}). The loss is concentrated where edits are small or subtle: Korus ({45.6}\% $\to$ {30.3}\%), NIST16 ({59.2}\% $\to$ {48.6}\%), CocoGlide ({76.9}\% $\to$ {67.8}\%) and COVERAGE ({80.3}\% $\to$ {72.3}\%), while Columbia, CASIA v1 and MIML change little. Part of it is calibration rather than lost ranking: at each corpus's best threshold the mean change shrinks to {\mbox{-3.3}}{} points, and pixel AUC changes by {\mbox{-1.0}}{} on average (most on RTM and DocTamper). The objective lowers the scores of weak positive regions, which removes isolated false positives on authentic images and also the faint true positives of small edits; the validation threshold of RWM$_{\rm FA}$ is correspondingly lower than that of DL-g$^{+}$ on every seed. Checkpoint selection is consistent with this: RWM$_{\rm FA}$ is selected at its first epoch on every seed, and its shifted-validation $F_1$ changes by {\mbox{-1.5}}{} points from the first to the sixth epoch. A deployment that needs high recall on small edits should therefore use DL-g$^{+}$ alone or a lower threshold; one that inspects mostly authentic images benefits from the verifier.

\begin{table*}[t]\centering\small
\caption{Fully generated vs.\ real (So-Fake-OOD), mean $\pm$ std over seeds: AUROC and AP of the image score, AUROC within JPEG-only and PNG-only subsets, and AUROC of locally edited vs.\ real images.}
\label{tab:fullsynth_std}
\setlength{\tabcolsep}{2pt}
\begin{adjustbox}{max width=.8\textwidth}
\begin{tabular}{lcccccc}\toprule
Model & $n$ & AUROC & AP & JPEG & PNG & local\\\midrule
TruFor$^\dagger$ & 1 & 0.644 & 0.609 & 0.671 & 0.559 & 0.363 \\
ViT-B DL, no generated data, no format balance & 3 & 0.319\,$\pm$\,0.037 & 0.396\,$\pm$\,0.017 & 0.470\,$\pm$\,0.032 & 0.196\,$\pm$\,0.027 & 0.439\,$\pm$\,0.036 \\
ViT-B DL, + generated data and format balance & 3 & 0.930\,$\pm$\,0.007 & 0.934\,$\pm$\,0.007 & 0.895\,$\pm$\,0.004 & 0.950\,$\pm$\,0.012 & 0.816\,$\pm$\,0.003 \\
DL-g & 3 & 0.970\,$\pm$\,0.008 & 0.979\,$\pm$\,0.005 & 0.958\,$\pm$\,0.005 & 0.969\,$\pm$\,0.014 & 0.796\,$\pm$\,0.052 \\
DL-g$^{+}$ & 3 & 0.967\,$\pm$\,0.017 & 0.976\,$\pm$\,0.011 & 0.967\,$\pm$\,0.008 & 0.958\,$\pm$\,0.033 & 0.761\,$\pm$\,0.093 \\%
\bottomrule
\end{tabular}\end{adjustbox}
\end{table*}

\smallskip
\noindent
{\bf Format and the locally edited class.} Table~\ref{tab:fullsynth_std} adds standard deviations to Tab.~\mref{tab:fullsynth}{5} and the AUROC of locally edited vs.\ real So-Fake-OOD images. On that task, scoring an image by whether it is a PNG reaches 0.98, because every edited image in the benchmark is a PNG and 95\% of real ones are JPEGs (Sec.~\mref{sec:fullsynth}{4.6}). Our format-balanced models are trained not to use this cue and reach 0.76--0.82, against 0.36 for TruFor; since every edited image is a PNG, only the PNG subset allows a within-format comparison for this task, and the 0.76--0.82 should be read as a check that the models do not rely on the format cue.

\smallskip
\noindent
{\bf Regenerated pre-edit state.} On {1{,}393}{} paired test-standard edits (CASIA v2, DEFACTO, DIS25K, Fantastic Reality, tampCOCO) we compare, for the gated world model (GWM, Sec.~\mref{sec:integration}{4.5}; the predictor is the same module as in RWM), the pass-B prediction inside the edit with the trace state of the real original and with the edited image's own state, the ``nothing changed'' guess, using skill $=1-\mathrm{MSE}_{\hat t_0}/\mathrm{MSE}_{\rm identity}$. With the true support the skill is {+0.70}{} and the prediction is better than the identity guess in {92}\% of images. Context is what turns this into a counterfactual of the specific image. The camera prior of pass N, which sees no part of the image, reaches {+0.53}{} (a typical authentic state is closer to the original than an edited one); conditioning on the rest of the image removes a further 36\% of the error that remains (residual error 0.30 instead of 0.47 of the identity guess, +0.17 skill). With the model's own support, which overlaps the edit with IoU {0.14}, the skill is still {+0.58}, above the prior. This analysis uses the support explicitly; at inference the residual models' support covers (almost) the whole crop (Sec.~\ref{app:impl}). The numbers are for GWM seed 0; seed 1 is similar. Skills are computed in the model's own trace state and are not comparable across model families.

\smallskip
\noindent
{\bf Leakage check for IMD2020.} We compared all 2,382 IMD2020 training images with the 36.7k test images of the general-manipulation corpora by perceptual hash, difference hash and thumbnail correlation. Only MIML overlaps: 53 of its 12,090 images share a Reddit source photograph with an IMD2020 image, with a different edit. Excluding them changes MIML $F_1$ of DL-g$^{+}$ by 0.1 points. No other corpus has a true match.
\section{The Integration Study in Detail}
\label{app:integ}
\begin{table*}[t]
\centering\small
\caption{Matched comparisons of every world-model formulation with its direct localizer (three seeds, mean $\pm$ std): $F_1$ (\%) on local edits at the validation threshold (test-standard pooled, corpus-macro and unseen-corpus macro; test-OOD corpus-macro and fully generated images; test-robust and external-benchmark corpus-macro; external $F_1$ was not evaluated for the ED models), image AUROC on test-standard, and FA, the share of authentic \emph{test-standard} images with any positive pixel (Tabs.~\mref{tab:ladder}{3} and~\mref{tab:integ}{4} measure FA on test-OOD, so FA differences here differ from Tab.~\mref{tab:integ}{4}). ED: edit-dynamics models; MS: masked-state pair (joint integration); GWM: gated, against DL-B; RWM: residual, against its frozen base, with the generated pairs of DL-g$^{+}$ as additional training data (same-data residual: Tab.~\mref{tab:integ}{4}).}
\label{tab:rounds}
\setlength{\tabcolsep}{4pt}
\begin{adjustbox}{max width=\textwidth}
\begin{tabular}{lcccccccccc}\toprule
& & \multicolumn{3}{c}{Test-standard $F_1$} & \multicolumn{2}{c}{Test-OOD $F_1$} & Robust & Ext. & & \\\cmidrule(lr){3-5}\cmidrule(lr){6-7}\cmidrule(lr){8-8}\cmidrule(lr){9-9}
Model & $n$ & pooled & macro & unseen & local & full gen. & macro & macro & AUROC & FA$\downarrow$\\\midrule
ED-base & 3 & 52.5\,$\pm$\,0.5 & 52.9\,$\pm$\,0.7 & 39.4\,$\pm$\,0.8 & 18.1\,$\pm$\,0.6 & 0.7\,$\pm$\,0.1 & 11.9\,$\pm$\,0.5 & \pend & 0.761\,$\pm$\,0.014 & 36.7\,$\pm$\,1.7 \\
ED-base direct & 3 & 52.1\,$\pm$\,1.1 & 52.3\,$\pm$\,1.4 & 39.5\,$\pm$\,1.4 & 19.8\,$\pm$\,1.1 & 0.7\,$\pm$\,0.3 & 11.2\,$\pm$\,1.3 & \pend & 0.760\,$\pm$\,0.015 & 38.1\,$\pm$\,3.4 \\
\quad\emph{difference} &  & +0.4 & +0.6 & \mbox{-0.1} & \mbox{-1.8} & +0.0 & +0.7 & \pend & +0.001 & \mbox{-1.4} \\
\midrule
ED-streams & 3 & 53.8\,$\pm$\,0.5 & 54.3\,$\pm$\,0.9 & 40.6\,$\pm$\,0.2 & 18.8\,$\pm$\,1.4 & 0.8\,$\pm$\,0.2 & 12.6\,$\pm$\,1.1 & \pend & 0.894\,$\pm$\,0.025 & 34.9\,$\pm$\,4.0 \\
ED-streams direct & 3 & 54.3\,$\pm$\,0.0 & 55.2\,$\pm$\,0.2 & 41.1\,$\pm$\,0.2 & 20.3\,$\pm$\,0.3 & 1.0\,$\pm$\,0.0 & 11.8\,$\pm$\,1.2 & \pend & 0.905\,$\pm$\,0.003 & 33.8\,$\pm$\,1.6 \\
\quad\emph{difference} &  & \mbox{-0.6} & \mbox{-0.9} & \mbox{-0.5} & \mbox{-1.4} & \mbox{-0.2} & +0.8 & \pend & \mbox{-0.011} & +1.1 \\
\midrule
ED-rank & 3 & 51.3\,$\pm$\,0.6 & 51.4\,$\pm$\,0.7 & 38.3\,$\pm$\,0.6 & 17.2\,$\pm$\,1.0 & 0.7\,$\pm$\,0.1 & 11.8\,$\pm$\,1.6 & \pend & 0.806\,$\pm$\,0.030 & 27.0\,$\pm$\,2.9 \\
ED-rank direct & 3 & 53.8\,$\pm$\,0.3 & 54.4\,$\pm$\,0.2 & 41.1\,$\pm$\,0.3 & 19.6\,$\pm$\,0.5 & 0.9\,$\pm$\,0.1 & 13.2\,$\pm$\,0.6 & \pend & 0.887\,$\pm$\,0.013 & 35.8\,$\pm$\,1.3 \\
\quad\emph{difference} &  & \mbox{-2.5} & \mbox{-3.1} & \mbox{-2.8} & \mbox{-2.4} & \mbox{-0.2} & \mbox{-1.4} & \pend & \mbox{-0.081} & \mbox{-8.7} \\
\midrule
MS-WM & 3 & 60.5\,$\pm$\,0.3 & 58.9\,$\pm$\,0.2 & 47.2\,$\pm$\,0.9 & 25.4\,$\pm$\,0.7 & 12.7\,$\pm$\,3.6 & 10.0\,$\pm$\,1.4 & 46.5\,$\pm$\,1.4 & 0.922\,$\pm$\,0.005 & 45.1\,$\pm$\,5.4 \\
MS-D & 3 & 62.1\,$\pm$\,0.3 & 60.4\,$\pm$\,0.2 & 49.0\,$\pm$\,0.6 & 30.2\,$\pm$\,0.0 & 67.7\,$\pm$\,5.3 & 11.6\,$\pm$\,0.1 & 47.5\,$\pm$\,1.6 & 0.922\,$\pm$\,0.006 & 47.3\,$\pm$\,1.3 \\
\quad\emph{difference} &  & \mbox{-1.6} & \mbox{-1.6} & \mbox{-1.8} & \mbox{-4.8} & \mbox{-55.1} & \mbox{-1.7} & \mbox{-1.1} & \mbox{-0.000} & \mbox{-2.2} \\
\midrule
GWM & 3 & 64.7\,$\pm$\,1.5 & 61.0\,$\pm$\,1.2 & 49.4\,$\pm$\,1.4 & 24.7\,$\pm$\,1.7 & 52.6\,$\pm$\,7.0 & 6.7\,$\pm$\,0.7 & 53.7\,$\pm$\,0.2 & 0.939\,$\pm$\,0.005 & 22.7\,$\pm$\,1.3 \\
DL-B & 3 & 68.6\,$\pm$\,0.7 & 64.7\,$\pm$\,0.5 & 53.0\,$\pm$\,0.7 & 27.1\,$\pm$\,0.1 & 72.3\,$\pm$\,1.8 & 8.3\,$\pm$\,2.0 & 54.7\,$\pm$\,0.4 & 0.947\,$\pm$\,0.007 & 33.1\,$\pm$\,5.1 \\
\quad\emph{difference} &  & \mbox{-3.9} & \mbox{-3.7} & \mbox{-3.6} & \mbox{-2.4} & \mbox{-19.7} & \mbox{-1.6} & \mbox{-1.0} & \mbox{-0.008} & \mbox{-10.4} \\
\midrule
RWM & 3 & 72.1\,$\pm$\,0.7 & 73.7\,$\pm$\,0.6 & 64.1\,$\pm$\,0.6 & 35.5\,$\pm$\,1.0 & 79.6\,$\pm$\,4.2 & 20.0\,$\pm$\,0.3 & 68.2\,$\pm$\,0.3 & 0.960\,$\pm$\,0.002 & 28.3\,$\pm$\,3.4 \\
DL-g (frozen base) & 3 & 71.4\,$\pm$\,0.5 & 73.0\,$\pm$\,0.3 & 62.7\,$\pm$\,0.5 & 35.0\,$\pm$\,1.2 & 78.5\,$\pm$\,4.4 & 18.3\,$\pm$\,0.7 & 66.7\,$\pm$\,0.1 & 0.955\,$\pm$\,0.003 & 25.8\,$\pm$\,3.2 \\
\quad\emph{difference} &  & +0.6 & +0.7 & +1.4 & +0.6 & +1.1 & +1.6 & +1.5 & +0.004 & +2.5 \\%
\bottomrule
\end{tabular}\end{adjustbox}
\end{table*}

Tab.~\mref{tab:integ}{4} summarizes how the integration of the world model decides whether it helps. This section gives the evidence for each formulation; Tab.~\ref{tab:rounds} lists all matched pairs. The gated and residual models use the same predictor module on the same four-stream trace state and differ in how the evidence reaches the localizer, each is measured against its own matched control, and the signs of these gaps test H3; the joint model shares the masked-state design but differs in two details of its trace state and keys (below). Each formulation is compared with a direct localizer matched to it, so the GWM and RWM gaps are measured on their own backbones (ViT-B and ViT-g).

\smallskip
\noindent
{\bf Joint integration (MS-WM).} The masked-state world model with its evidence entering the decoder directly is the first formulation whose decoder relies on the world model: zeroing the regenerated-region residual $d_B$ costs 12.4 test-OOD points and all world-model evidence 10.9, while the localizer trails its matched direct control (MS-D) on every split. The evidence replaces what the shared trunk would otherwise learn, because the decoder's direct path is dropped for 30\% of training samples and the support logit is added to the mask from the first step. The largest deficit is on fully generated images ($-55.1$ points), which the joint model rarely marks as a whole. Two further properties limited this model: its trace state included monocular-depth (Depth Anything V2) and self-correlation features, whose large receptive fields carry information about distant cells through the blind spot, and context keys never interacted. The gated and residual models build the state from the four local-trace streams only, and let visible keys interact in passes B and N (Sec.~\ref{app:impl}).

\smallskip
\noindent
{\bf Gated integration (GWM).} Zero-initialized gates make the gated model an exact copy of DL-B at the first step. It ends below DL-B on test-standard ({\mbox{-3.7}}), OOD ({\mbox{-2.4}}) and test-robust ({\mbox{-1.6}}), with fewer false alarms. Its mask gate has magnitude 0.031--0.044 at the end of the first epoch (with a peak of 0.046 within it for one seed) and ends at $-0.013$, $-0.018$ and $0.023$ for the three seeds: training shrinks the world model's contribution towards zero, and since the two arms start identical, the deficit comes from the world-model losses competing for the shared trunk. A gated model warm-started from a trained MS-D against a matched fine-tuning control ({\mbox{-1.7}}{} test-standard, {\mbox{-0.6}}{} OOD), and the masked-state pair continued to 50 epochs ({\mbox{-1.4}}, {\mbox{-4.4}}), show the same sign.

\smallskip
\noindent
{\bf Residual integration (RWM).} Freezing the localizer removes the competition by construction. A first residual model trained on its base's own data improved the selection score by 0.55 points, above a criterion of 0.5 fixed in advance, before any further runs were made; the three-seed RWM then improved every seed (Tab.~\ref{tab:seeds}) and, unlike the joint and gated models, also gains on fully generated images (+1.1, Tab.~\ref{tab:rounds}).

\smallskip
\noindent
{\bf Edit-dynamics formulations (ED).} Before the masked-state model we treated an edit as a transition between dense states: an inverse model proposed $K{=}4$ predecessors, supports and actions, and a forward model verified each by reconstruction (ED-base); ED-streams added per-stream encoders and the JPEG-DCT stream; ED-rank added an identity hypothesis, an authenticity energy and trained ranking. None beat its matched direct localizer on test-OOD (Tab.~\ref{tab:rounds}). Three diagnostics explain why, and shaped the masked-state design. (i) The hypotheses contained better explanations than the decoder used: on test-OOD the oracle best of four support heads reached 12.1\% $F_1$ against 7.5\% for the decoder (one seed, pixel $F_1$ at threshold 0.5), and the inverse action head called 89\% of edited images authentic. (ii) The inverse model, a convolution with a 20--60\,px receptive field, predicted the pre-edit state of a region from that region; for splices and inpaintings the removed content is unrecoverable, so it learned to reproduce the background. (iii) Nothing compared a region with the rest of the image, which is the reference that noise, JPEG and camera inconsistency require. The masked-state model therefore predicts traces rather than content, and from context rather than from the region itself. The encoder changes introduced along the way, per-stream encoders and the JPEG-DCT stream, raised the direct localizer from {52.3}{} to {55.2}\% test-standard macro $F_1$ and are part of every later model.
\section{Qualitative Results}
\label{app:qual}
Figures~\ref{fig:supp_general} and~\ref{fig:supp_text} show further cases and Fig.~\ref{fig:supp_fail} failure cases, with the columns of Fig.~\mref{fig:qual}{2}: the manipulated image, the ground truth, and binary masks at threshold 0.5 with per-image pixel $F_1$ of TruFor, DL-g, DL-g + RWM and DL-g$^{+}$ (seed 0 of each of our models). Figure~\ref{fig:evidence} shows the world model's own maps. No row repeats one of Figs.~\mref{fig:qual}{2} or~\mref{fig:qualtext}{3}, and the 53 MIML images that share a source with IMD2020 are excluded throughout. All rows are selected cases, chosen as stated in each caption; average behaviour is in Tabs.~\mref{tab:sota}{1}, \mref{tab:ladder}{3} and~\ref{tab:sota_full}.

\IfFileExists{figures/examples/showcase_general_p1.jpg}{%
\begin{figure*}[p]\centering
\includegraphics[width=\textwidth]{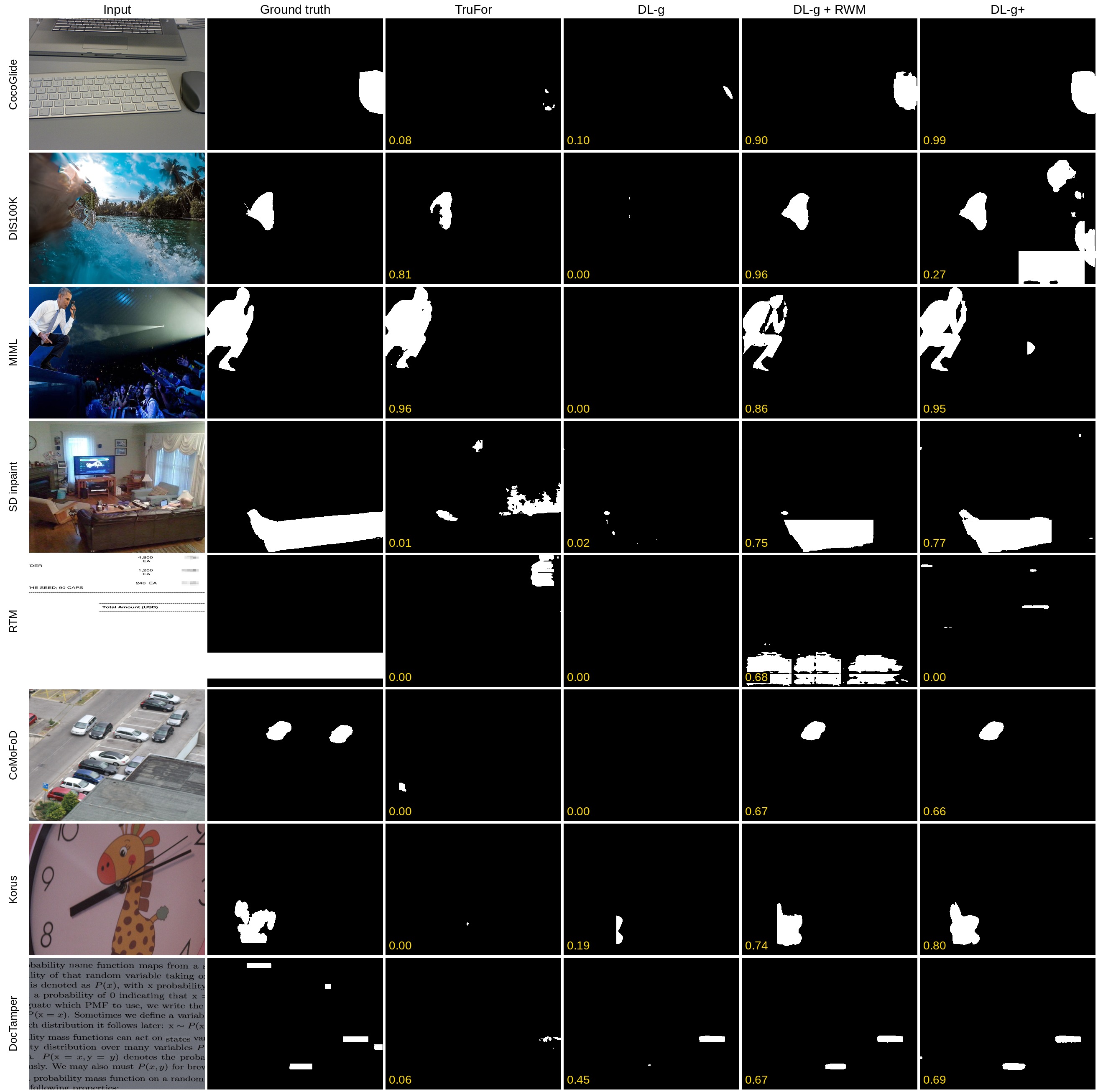}
\caption{The residual world model on corpora unseen by every model (CocoGlide, DIS100K, MIML, RTM, CoMoFoD, Korus, DocTamper) and on the held-out SD-inpaint test split. Masks at 0.5; per-image $F_1$ in the corner. Selection: among test edits covering 2--40\% of the image, per corpus the row with the largest $F_1$ margin of DL-g + RWM over its frozen base DL-g. In every row RWM recovers an edit that its base misses or only partly finds, with the same frozen localizer underneath (Prop.~1); DL-g$^{+}$, trained on more data, is shown for reference.}
\label{fig:supp_general}
\end{figure*}}{}
\IfFileExists{figures/examples/showcase_text_p1.jpg}{%
\begin{figure*}[p]\centering
\includegraphics[width=\textwidth]{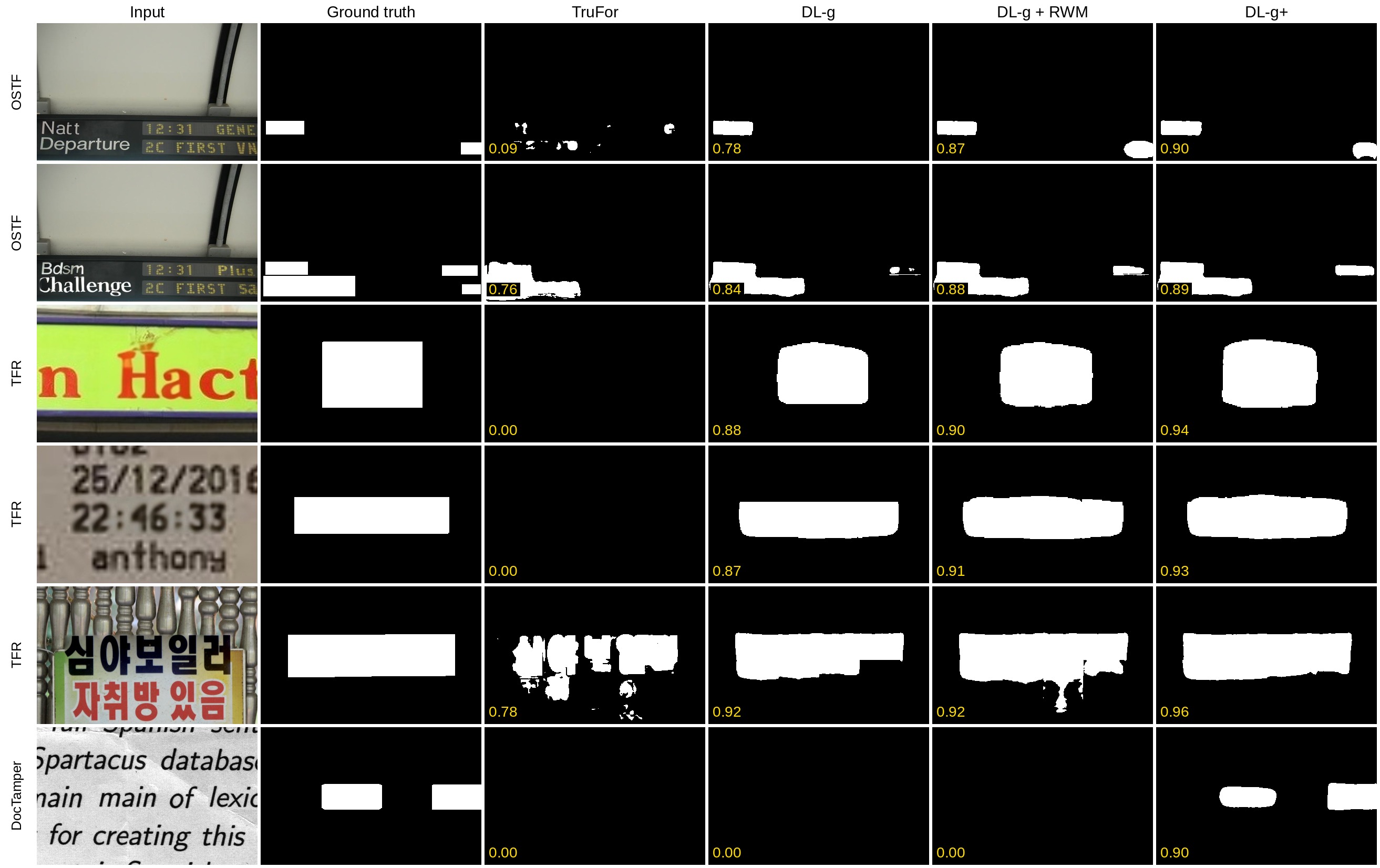}
\caption{Scene-text and document tampering, cropped around the edit: OSTF and TFR (held-out test splits of corpora whose training splits are in our mixture, not in TruFor's) and DocTamper (unseen by every model). Rows chosen by hand to cover the three corpora and the main outcomes: in rows 1--4, DL-g + RWM improves on its frozen base DL-g; in rows 5--6 it does not, and in row 6 only DL-g$^{+}$ finds the edit.}
\label{fig:supp_text}
\end{figure*}}{}
\IfFileExists{figures/examples/showcase_failures.jpg}{%
\begin{figure*}[p]\centering
\includegraphics[width=\textwidth]{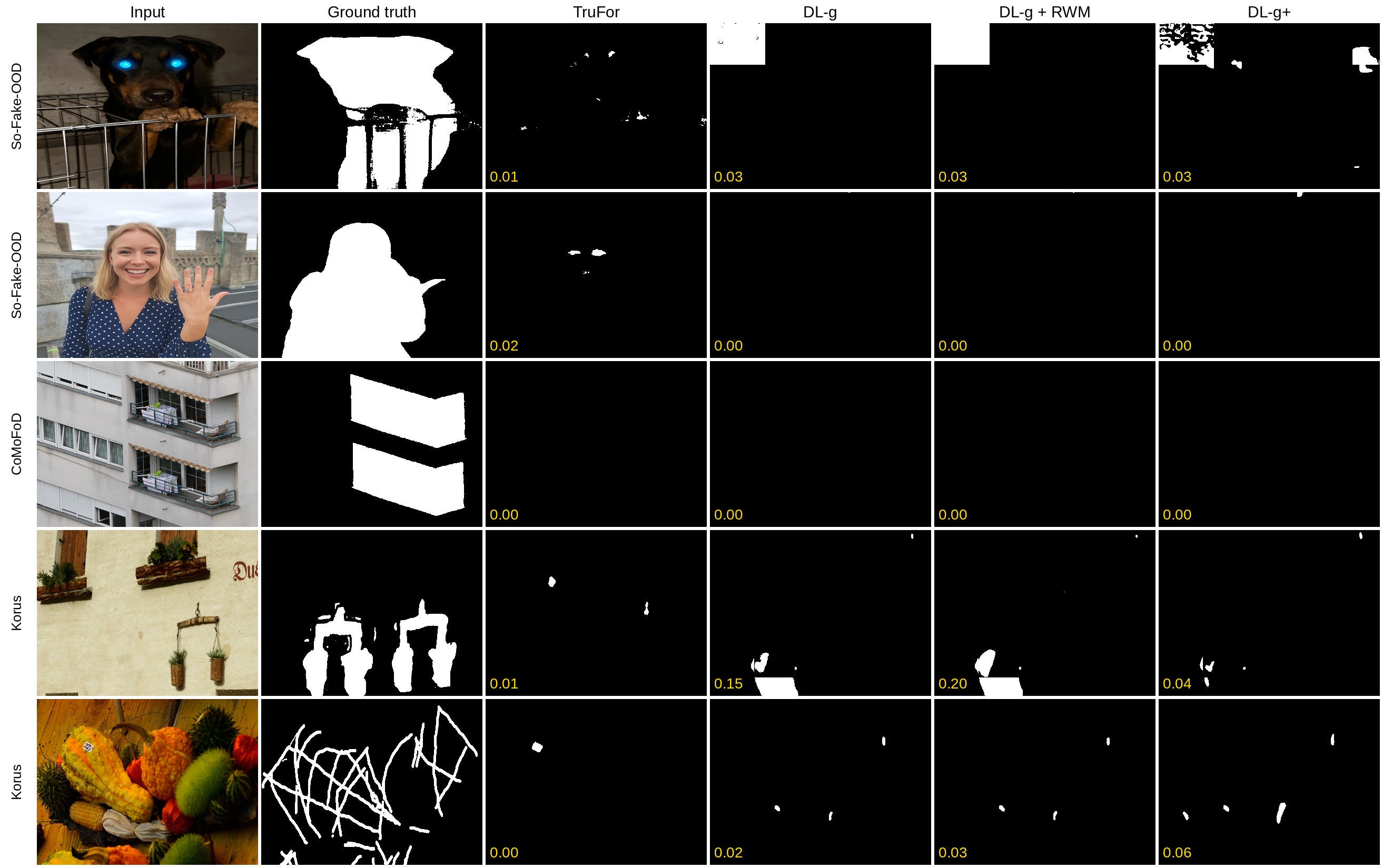}
\caption{Failure cases: test edits on which every model, TruFor included, reaches $F_1\le0.2$ (So-Fake-OOD, CoMoFoD, Korus). Large generative edits that replace the subject (So-Fake-OOD), self-similar copy-move, whose copied region carries the same camera traces as the rest of the image (CoMoFoD), and thin or small edits in high-resolution camera images (Korus) remain the hardest cases (Sec.~\mref{sec:discussion}{5}).}
\label{fig:supp_fail}
\end{figure*}}{}

\IfFileExists{figures/examples/evidence_maps.jpg}{%
\begin{figure*}[p]\centering
\includegraphics[width=.92\textwidth,height=.66\textheight,keepaspectratio]{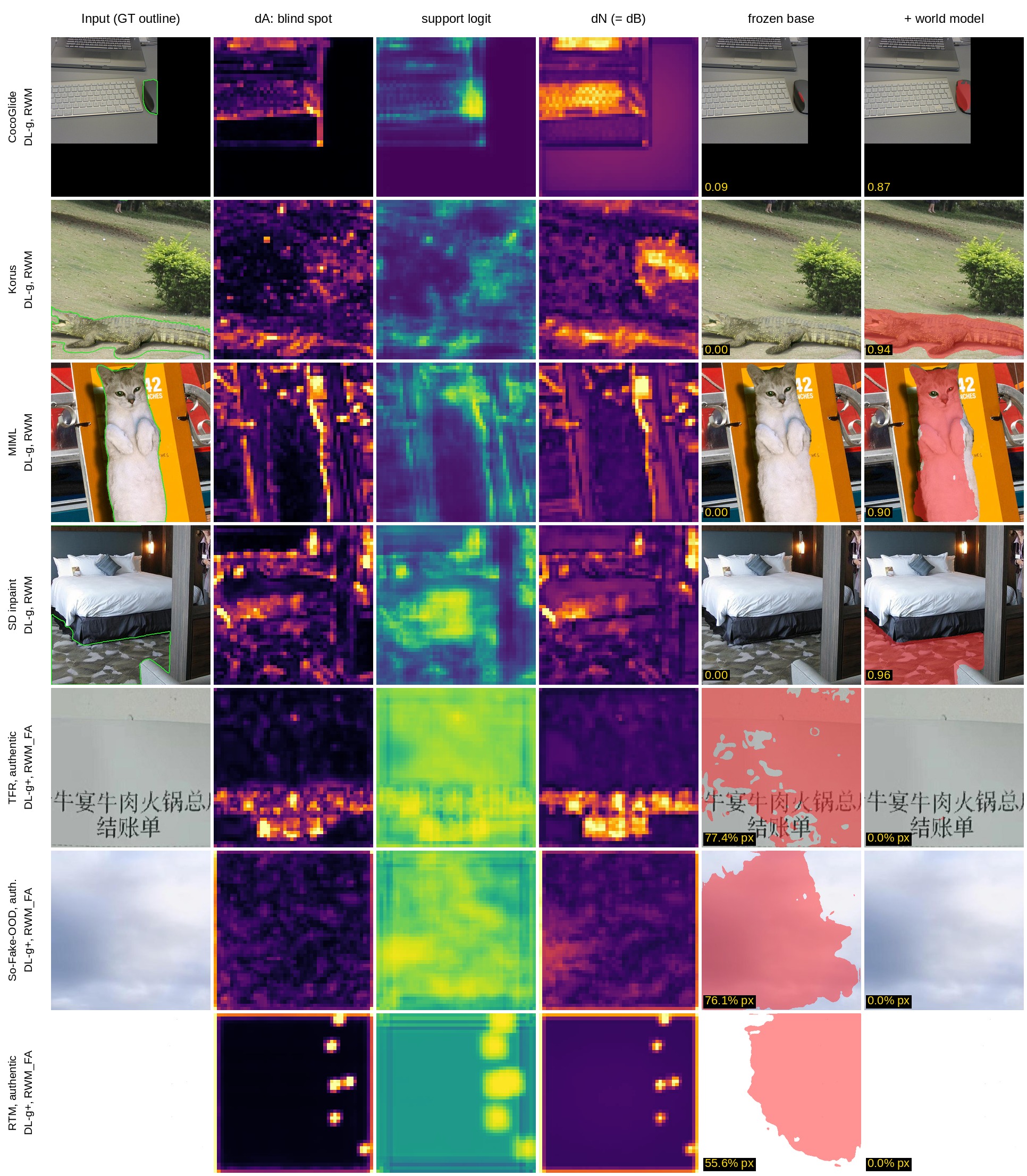}
\caption{World-model evidence. Each row is one $384\times384$ native-resolution crop (the training geometry; black: padding of images smaller than the crop). Columns: input with the ground-truth outline (green); blind-spot discrepancy $\log(1{+}d_A)$; sigmoid of the support logit, as the evidence network reads it; $\log(1{+}d_N)$, the distance from the learned camera prior; mask at 0.5 of the frozen localizer; mask of the same localizer with the world model attached. $d_A$ and $d_N$ share one colour scale per column across rows. Rows 1--4: RWM on DL-g (seed 0), local edits on which RWM recovers what its base misses (crop-level $F_1$ in the corner); the support logit is high on the edit (e.g.\ the inpainted mouse), while $d_A$ responds to parts of it (e.g.\ along the spliced crocodile) and also to strong image structure such as the keyboard. Rows 5--7: RWM$_{\rm FA}$ on DL-g$^{+}$ (seed 0), authentic test-OOD images (TFR, So-Fake-OOD, RTM) that DL-g$^{+}$ flags at 0.5 and RWM$_{\rm FA}$ does not (share of flagged pixels in the corner): the residual removes the false alarm without changing the frozen localizer. All rows are selected cases. At inference the regenerated-region discrepancy $d_B$ coincides with $d_N$ (Sec.~\ref{app:impl}), so it is not shown separately.}
\label{fig:evidence}
\end{figure*}}{}
\end{document}